\pdfoutput=1

\documentclass[10pt]{article} %
\usepackage[accepted]{tmlr}

\usepackage[utf8]{inputenc} %
\usepackage{hyperref}       %
\usepackage{url}            %

\usepackage{microtype}
\usepackage{graphicx}
\usepackage{subcaption}
\usepackage{booktabs} %
\usepackage{multirow}
\usepackage{float}
\usepackage{pifont}
\usepackage{wrapfig}
\usepackage{nicefrac}
\usepackage{xcolor}
\newcommand{\xmark}{\ding{55}} %
\newcommand{\cmark}{\ding{51}} %

\usepackage{amsmath}
\usepackage{amssymb}
\usepackage{mathtools}
\usepackage{amsthm}

\usepackage{algorithm}
\usepackage{algorithmic}

\usepackage[capitalize,noabbrev]{cleveref}

\theoremstyle{plain}
\newtheorem{theorem}{Theorem}[section]
\newtheorem{proposition}[theorem]{Proposition}
\newtheorem{lemma}[theorem]{Lemma}
\newtheorem{corollary}[theorem]{Corollary}
\theoremstyle{definition}

\newtheorem{assumption}[theorem]{Assumption}
\theoremstyle{remark}
\newtheorem{remark}[theorem]{Remark}

\usepackage[disable,textsize=tiny]{todonotes}

\newif\ifshowrev
\showrevfalse
\newcommand{\rev}[1]{\ifshowrev{\color{blue}#1}\else#1\fi}
\newenvironment{revblock}{\ifshowrev\color{blue}\fi}{\par}%

\title{Design-Space Analysis of Plug-and-Play Diffusion for \\ PDE-Constrained Inverse Problems}

\author{\name Seungjun Lee \email slee19@bnl.gov \\
      \addr Brookhaven National Laboratory
      \AND
      \name Namhoon Kim \email namhoon@gatech.edu \\
      \addr Georgia Institute of Technology
      \AND
      \name Shinjae Yoo \email sjyoo@bnl.gov \\
      \addr Brookhaven National Laboratory}

\def\month{12}  %
\def\year{2026} %
\def\openreview{\url{https://openreview.net/forum?id=roUGZHwgbb}} %

\begin{document}
\vspace{-1mm}
\maketitle
\let\AND\relax
\vspace{-1mm}
\begin{abstract}
Plug-and-play (PnP) diffusion has emerged as a powerful paradigm for solving inverse problems, with recent successes extending beyond general imaging tasks to scientific domains.
However, its practical deployment in PDE-constrained inverse problems remains underexplored, with the associated design choices not yet systematically studied.
We study three inference-time controls: the number of inner updates, the correction start time, and the PDE penalty strength.
Through extensive experiments on full-waveform inversion, data assimilation, and topology optimization, we map the resulting accuracy–efficiency trade-offs across these controls. 
We also provide a Jensen-gap analysis showing that the inference-time correction bias scales jointly with the diffusion noise level and the curvature of the objective, explaining why corrections are most effective in later stages and why stronger PDE penalties \rev{shrink} the reliable correction window.
Across all tasks, the best configurations, constant inner updates in a selective later interval, \rev{fall in the regime indicated by the analysis} and form the Pareto frontier between quality and cost within this design space.
\end{abstract}
\vspace{-1.45mm}
\section{Introduction}
\label{sec:intro}
\vspace{-1mm}
Partial differential equations (PDEs) describe physical phenomena across a wide range of scientific fields, including geophysics, climatology, material design, and other disciplines. Beyond forward modeling, many applications require recovering solutions that fit measurements or determining design variables that optimize an objective while satisfying PDE constraints, referred to as PDE-constrained inverse problems \citep{pde_inv}. 
These problems are ill‐posed and therefore require regularization to stabilize the solution \citep{fwi_intro, pde_co, tv1}. 
A particularly challenging issue in PDE-constrained inverse problems is that the estimated solution must satisfy nonlinear, high-dimensional PDE constraints.
Consequently, PDE inverse problems are computationally demanding, since enforcing physical constraints requires iterative optimization with repeated forward and adjoint PDE evaluations \citep{optim}.

Diffusion-based generative models have recently advanced the state of the art in sample quality and stability \citep{ddpm, ddim, sdm, beat_gan}. Building on these advances, pretrained diffusion models can serve as powerful regularizers for inverse problems, progressively generating solutions drawn from the learned data distribution while enforcing data consistency through plug-and-play (PnP) diffusion methods \citep{dps, diffpir, reddiff, pnpdm, daps}. 
This paradigm has shown strong performance in imaging and has recently been extended to scientific inverse problems \citep{inversebench}.

Unlike standard inverse problems that primarily enforce data consistency, PDE-constrained scenarios involve objectives coupled with complex PDEs or expensive physics-based simulations, requiring many iterations to adequately satisfy physical constraints.
Existing methods differ in how strongly corrections are enforced, how often they are applied, and how task-dependent constraints are incorporated, yet these choices are commonly fixed and evaluated under a single configuration, making it difficult to understand how correction strength, timing, and physical enforcement jointly influence reconstruction quality, physical consistency, and computational efficiency.

In this paper, we present a design-space analysis of PnP diffusion for PDE inverse problems.
We adopt a unified \emph{denoise--correct--sample} structure, in which a pretrained diffusion model provides a generative trajectory while PDE-constrained optimization enforces data consistency and physical constraints during the reverse diffusion process.
Within this formulation, we focus on three design controls: the number of inner optimization updates, the correction start time across diffusion timesteps, and the weighting of PDE penalty terms.
We evaluate these design choices on three scientific benchmarks, including full-waveform inversion, data assimilation, and topology optimization, by training diffusion models from scratch for each task.
Beyond the empirical mapping, we further analyze why certain configurations succeed: a Jensen-gap analysis shows that the correction bias scales jointly with the diffusion noise level and the curvature of the PDE-constrained objective, \rev{explaining why} corrections are most effective in later stages and \rev{why} stronger physical penalties \rev{shrink} the reliable correction window\rev{; the number of inner updates required under stronger penalties is reported as an empirical observation}. Our key contributions are:
\begin{itemize}
    \item \textbf{Empirical mapping of the design space.}
    We systematically study how the number of inner updates, correction start time, and PDE penalty strength jointly govern reconstruction accuracy, physical consistency, and computational cost across three representative scientific benchmarks: full-waveform inversion, data assimilation, and topology optimization.
    \item \textbf{Jensen-gap analysis of the correction bias.}
    We derive a second-order bound\rev{, at the level of both objective values and gradients,} showing that the correction bias scales jointly with the diffusion noise level and the curvature of the PDE-constrained objective, \rev{explaining why} corrections are most effective in later stages and \rev{why} stronger physical penalties \rev{shrink} the reliable correction window.
    \item \textbf{Theory–empirical alignment.}
    Across all three benchmarks, the empirically optimal configurations \rev{are consistent with the regime indicated by the analysis} and form the Pareto frontier between reconstruction quality and computational cost within this design space, providing simple guidelines for configuring PnP diffusion on PDE inverse problems.
\end{itemize}

\vspace{-1mm}
\section{Preliminaries}
\label{sec:preliminaries}
\vspace{-1mm}
\subsection{Diffusion Models}
\label{sec:prelim_dm}
\vspace{-1mm}
Diffusion models (DMs)~\citep{ddpm,sdm} generate samples by coupling a forward noising process with a reverse denoising process.
Starting from clean data $x_0\in\mathbb{R}^n$ from the data distribution $p_0$, the forward SDE progressively perturbs $x_t$ toward a tractable prior according to a noise schedule $\beta_t$ over $t\in[0,T]$, while the reverse-time dynamics remove noise and are governed by the score function:
\begin{align}
\label{eq:forward_sde}
dx_t &= -\dfrac{\beta_t}{2}\, x_t\, dt + \sqrt{\beta_t}\, dw_t , \\
\label{eq:reverse_sde}
dx_t &= \Bigl[ -\dfrac{\beta_t}{2} x_t - \beta_t \nabla_{x_t} \log p_t(x_t) \Bigr] dt
       + \sqrt{\beta_t}\, d\bar{w}_t ,
\end{align}
where $w_t$ and $\bar{w}_t$ denote Wiener processes and $p_t$ is the marginal density of $x_t$.
In practice, the score $\nabla_{x_t}\log p_t(x_t)$ is approximated by a neural network $s_\theta(x_t,t)$ trained via denoising score matching \citep{score_matching}. 
Under the common $\epsilon$-prediction parameterization, the score relates to the predicted noise via
$s_\theta(x_t,t)\approx -\epsilon_\theta(x_t,t)/\sqrt{1-\bar{\alpha}_t}$~\citep{epsilon1}, yielding the training objective
\begin{equation}
\min_{\theta}\;
\mathbb{E}_{x_0,t,\epsilon\sim\mathcal{N}(0,I)}
\left[\|\epsilon-\epsilon_\theta(x_t,t)\|_2^2\right].
\end{equation}
Sampling from the reverse process can be accelerated with DDIM~\citep{ddim}.
Let $\bar{\alpha}_t=\prod_{i=1}^t (1-\beta_i)$. A DDIM step can be written as
\begin{equation}
\hat{x}_0(x_t) = \frac{x_t-\sqrt{1-\bar{\alpha}_t}\,\epsilon_\theta(x_t,t)}{\sqrt{\bar{\alpha}_t}}, \quad
x_{t-1} = \sqrt{\bar{\alpha}_{t-1}}\,\hat{x}_0(x_t) + \sqrt{1-\bar{\alpha}_{t-1}}\,\hat{\epsilon}_t.
\end{equation}
where $\hat{x}_0(x_t)$ is a denoised estimate via Tweedie's formula~\citep{tweedie} and $\hat{\epsilon}_t$ controls sampling stochasticity.
\vspace{-1mm}
\subsection{Inference Structure in Plug-and-Play Diffusion}
\label{sec:prelim_pnp}
\vspace{-1mm}
A broad class of plug-and-play diffusion methods for inverse problems adopts an alternating \emph{denoise--correct--sample} inference structure during the reverse diffusion process~\citep{hqs3, diffpir, hqs4,
sitcom}. A pretrained diffusion model provides an implicit prior through denoising, while task-specific constraints are enforced via explicit correction steps at inference time. At each reverse transition from~$t$ to $t-1$, the inference
proceeds as follows.

\paragraph{Denoising step.}
Given current $x_t$, the denoised estimate $\hat{x}_0(x_t)$ is computed by Tweedie's formula:
\begin{equation}
\label{eq:ddim_tweedie}
\hat{x}_0(x_t)
\;=\;
\frac{x_t - \sqrt{1-\bar{\alpha}_t}\,\epsilon_\theta(x_t,t)}
     {\sqrt{\bar{\alpha}_t}}.
\end{equation}

\paragraph{Correction step.}
A proximal optimization subproblem enforces task-specific constraints:
\begin{equation}
\label{eq:optimization}
\hat{x}_0^{*}(x_t)
\;=\;
\arg\min_{x}
\left[
  \Phi(x;y)
  + \mu\,\|x - \hat{x}_0(x_t)\|^2
\right],
\end{equation}
where $\Phi(x;y)$ is the task-specific objective combining data fidelity and physical constraints, and $\mu$ balances the correction strength against the proximal term. The optimization is initialized at $\hat{x}_0(x_t)$.
\rev{A proximal term of this form appears in splitting-based methods such as DiffPIR, DAPS, and PnP-DM~\citep{diffpir, daps, pnpdm}. We keep $\mu$ in Eq.~\eqref{eq:optimization} so that these methods fit the same framework, but our main experiments set $\mu=0$ (Section~\ref{sec:design_choices}).}
\rev{Here $x$ is the optimization variable, which lives in the same space as the target $x_0$ (the velocity model in FWI, the system state in DA, and the density and displacement fields in TO), and $y$ collects the given measurements or problem conditions (observed data, sources, loads, or volume limits); Table~\ref{tab:pde_inverse_equations} lists $x$ and $y$ for each task.}

\paragraph{Sampling step.}
The corrected estimate $\hat{x}_0^{*}(x_t)$ replaces $\hat{x}_0(x_t)$ in the standard DDIM update~\citep{diffpir}:
\begin{equation}
\label{eq:backsample}
x_{t-1}
\;=\;
\sqrt{\bar{\alpha}_{t-1}}\,\hat{x}_0^{*}(x_t)
+ \sqrt{1-\bar{\alpha}_{t-1}}\,\hat{\epsilon}_t,
\end{equation}
where $\hat{\epsilon}_t$ is Gaussian noise or a deterministic substitute. This integrates task-specific constraints directly into the reverse diffusion process.

\begin{figure*}[t]
    \centering

    \includegraphics[width=0.89\textwidth]{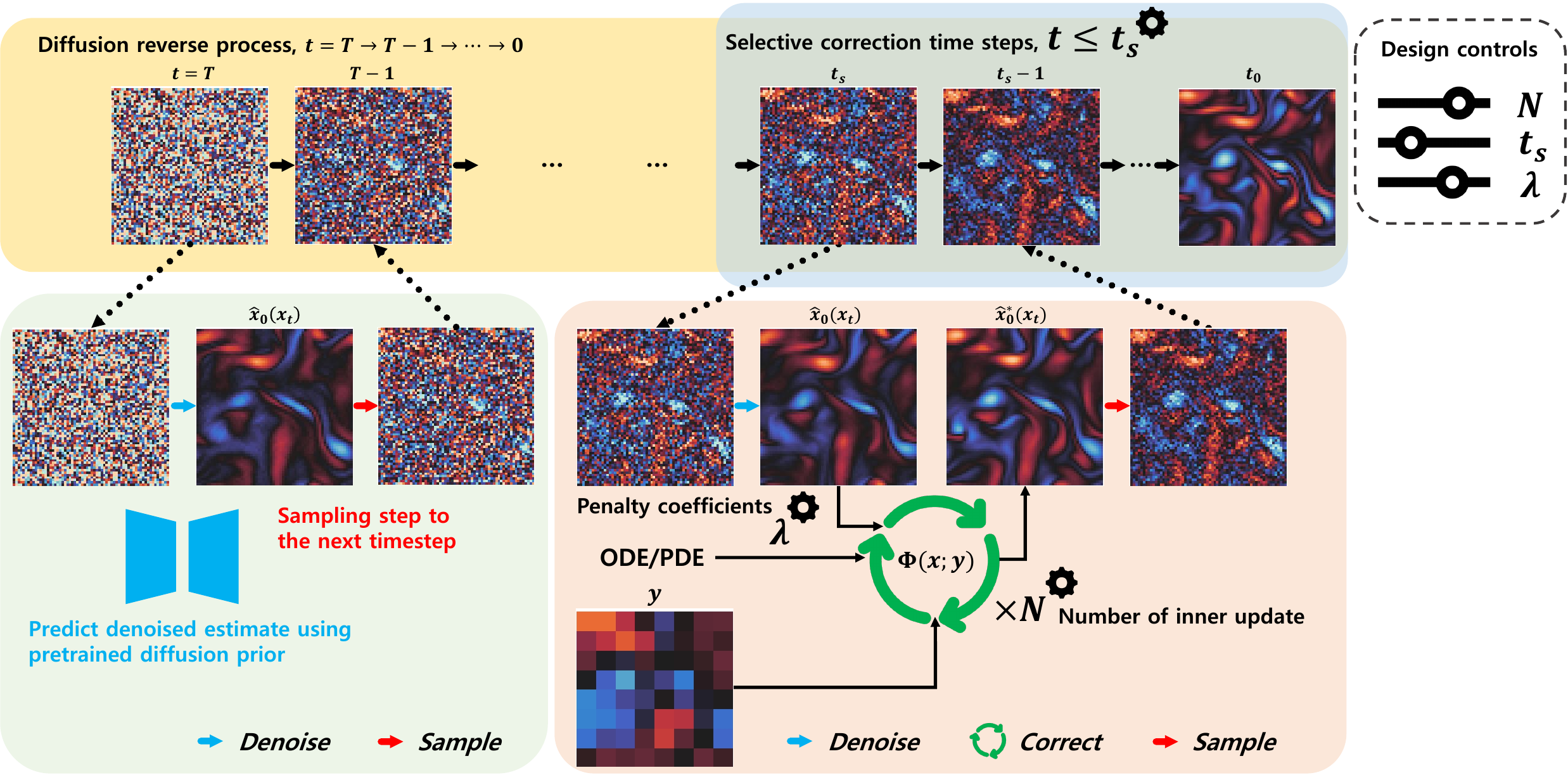}
    \vspace{-1mm}
    \caption{
    \textbf{Inference structure in plug-and-play diffusion for PDE-constrained inverse problems.}
    A pretrained diffusion model defines an implicit prior through the reverse diffusion process, with a denoised estimate $\hat{x}_0(x_t)$ obtained at each step via Tweedie’s formula.
    To enforce data fidelity and physical constraints, a correction step is optionally applied by solving a PDE-constrained optimization subproblem.
    This correction is executed only for timesteps $t\!\le\!t_s$ (selective correction), and each correction consists of $N$ inner gradient-based updates minimizing a task-specific objective $\Phi(x;y)$ with PDE penalty weighted by $\lambda$.
    The inference-time design controls $N, t_s$, and $\lambda$, which define the design space explored in this work and govern the trade-off among physical consistency, reconstruction accuracy, and computational cost.
    }
    \label{Inference_structure}
\end{figure*}
\vspace{-2mm}
\section{Approach}
\label{sec:approach}
\vspace{-1mm}
Building on the inference structure reviewed in Section~\ref{sec:prelim_pnp}, we conduct a systematic empirical study of how inference-time design choices affect PnP diffusion for PDE inverse problems. We (i) formulate three representative PDE inverse problems with task-specific objectives $\Phi(x;y)$ that couple data fidelity with physical constraints (Sec.~\ref{Formulation}); (ii) identify three inference-time design controls (inner update count $N$, selective correction start time $t_s$, and PDE penalty coefficient $\lambda$) that parameterize this structure, and systematically vary them to map the performance--efficiency Pareto frontier across all three tasks (Sec.~\ref{sec:design_choices}, Sec.~\ref{sec:main_results}); and (iii) provide a qualitative explanation of the observed trends via a Jensen-gap bound (Sec.~\ref{sec:theory}), in particular why concentrating corrections in later, lower-noise stages is beneficial and how the correction window shifts with $\lambda$.

\vspace{-1mm}
\subsection{PDE-Constrained Inverse Problems}
\label{Formulation}
\vspace{-2mm}
We consider three representative PDE-constrained inverse problems with
task-specific objectives $\Phi(x;y)$ that couple data fidelity with physical constraints.
Table~\ref{tab:pde_inverse_equations} summarizes each
problem; all three involve nonlinear physical constraints
that induce large objective curvature, motivating the
theoretical analysis in Section~\ref{sec:theory}.
Further numerical details are provided in
Appendix~\ref{problem_details}.

\begin{table*}[t]
\centering
\small
\vspace{-2mm}
\caption{%
  \textbf{PDE-constrained inverse problems.}
  For each task, we list the target variable $x$, observation $y$,
  task-specific objective $\Phi(x;y)$, and the source of nonlinearity in $\Phi$.}
\label{tab:pde_inverse_equations}
\begin{tabular}{ccccc}
\toprule
\textbf{Problem}
  & \textbf{Target $x$}
  & \textbf{Given $y$}
  & \textbf{Objective $\Phi(x;y)$}
  & \textbf{Source of nonlinearity} \\
\midrule
FWI
  & $v$
  & $u_{\text{obs}},\,s$
  & $\tfrac{1}{2}\!\sum_{r}\!\int\!\|u(x_r,t;v)-u_{\text{obs}}\|^{2}\,dt$
  & PDE solver (implicit) \\
\addlinespace
DA
  & $u$
  & $u_{\text{obs}}$
  & $\tfrac{1}{2}\|\mathcal{H}u-u_{\text{obs}}\|^{2}
     +\lambda\|\mathcal{C}(u)\|^{2}$
  & PDE penalty \\
\addlinespace
TO
  & $\rho,u$
  & $f,V_{\max}$
  & $\int_{\Omega}\!f\!\cdot \!u\,d\Omega
     +\lambda_{1}\|\mathcal{C}_{1}\|^{2}
     +\lambda_{2}\,\mathrm{ReLU}(\mathcal{C}_{2})$
  & PDE + volume penalties \\
\bottomrule
\end{tabular}
\vspace{-3mm}
\end{table*}
 
\textbf{Full-waveform inversion (FWI)} recovers the seismic
velocity model~$v$ by minimizing the discrepancy between
observed and simulated wavefields:
\begin{equation}
  \label{eq:fwi}
  \Phi(v;\,u_{\mathrm{obs}})
  =
  \frac{1}{2}\sum_{r=1}^{N_{r}}
  \int_{t_{0}}^{t_{f}}
  \bigl\|u(x_{r},t;\,v)-u_{\mathrm{obs}}(x_{r},t)\bigr\|^{2}\,dt,
\end{equation}
where $u(\cdot\,;v)$ is the wavefield governed implicitly by
the acoustic wave equation $\mathcal{C}(v,u)\!=\!0$
(Appendix~\ref{fwi_details}). Because $u$ depends
nonlinearly on $v$ through the PDE solver, the Hessian
$H_{\Phi}$ has no closed form and is generally large.

\textbf{Data assimilation (DA)} estimates the state~$u$ of a
dynamical system from sparse observations~$u_{\mathrm{obs}}$
using the penalty method~\citep{penalty,pinn,da_pinn}:
\begin{equation}
  \label{eq:da}
  \Phi(u;\,u_{\mathrm{obs}})
  =
  \frac{1}{2}\|\mathcal{H}u - u_{\mathrm{obs}}\|^{2}
  +\lambda\|\mathcal{C}(u)\|^{2},
\end{equation}
where $\mathcal{H}$ is the observation operator mapping the
state to partial measurements, and $\mathcal{C}(u)\!=\!0$
encodes the governing ODE/PDE (Lorenz-63 or Navier--Stokes;
Appendix~\ref{da_details}).

\textbf{Topology optimization (TO)} seeks the material
density~$\rho$ and displacement~$u$ that minimize structural
compliance subject to elasticity and volume constraints:
\begin{equation}
  \label{eq:to}
  \Phi(\rho,u;\,f,V_{\max})
  =
  \int_{\Omega}\!f\cdot u\,d\Omega
  +\lambda_{1}\|\mathcal{C}(\rho,u)\|^{2}
  +\lambda_{2}\,\mathrm{ReLU}
    \!\left(\int_{\Omega}\!\rho\,d\Omega - V_{\max}\right),
\end{equation}
where $\mathcal{C}(\rho,u)=0$ is the finite-element elasticity
equation (Appendix~\ref{to_details}).
\vspace{-1mm}
\subsection{Design Choices in Plug-and-Play Diffusion for PDE Inverse Problems}
\label{sec:design_choices}
\vspace{-1mm}
Building on the inference structure of Section~\ref{sec:prelim_pnp}, we define and vary the design choices that govern the trade-off between performance and computational cost when PDE-constrained objectives are integrated into the reverse process.

\textbf{Number of inner updates ($N$).}
We implement the correction step in Eq.~\eqref{eq:optimization} using $N$ inner gradient-based updates per reverse timestep.
This choice is motivated by optimization-based PnP frameworks that enforce data consistency through iterative refinement at inference time \citep{diffpir, hqs4, dps_hard1, sitcom}.
At timestep $t$, the inner optimization is initialized at the denoised estimate $\hat{x}_0^{(0)} = \hat{x}_0(x_t)$ and updated as
\begin{equation}
\label{eq:inner-update}
\hat{x}_0^{(n+1)} = \hat{x}_0^{(n)} - \alpha \nabla_{\hat{x}_0^{(n)}} \left[
\Phi(\hat{x}_0^{(n)};y) + \mu \bigl\|\hat{x}_0^{(n)} - \hat{x}_0(x_t)\bigr\|_2^2
\right], 
\end{equation}
for $n=0,\dots,N-1$. Unless stated otherwise, we set $\mu = 0$, so that Eq.~\eqref{eq:inner-update}
reduces to $N$ gradient steps on $\Phi(x; y)$ initialized at the Tweedie estimate $\hat{x}_0(x_t)$, which anchors the correction only implicitly, following
prior works \citep{dps_hard1, hqs4, sitcom}.
\rev{The proximal weight $\mu$ is not one of the controls we study, and the main experiments, the analysis of Section~\ref{sec:theory}, and the guidelines all refer to $\mu=0$. Because the implicit anchoring weakens as $N$ grows, Appendix~\ref{app:mu_ablation} ablates $\mu$ and $N$ on Kolmogorov flow, where no tested $\mu>0$ improves on $\mu=0$.}
Increasing $N$ strengthens enforcement of the task-specific objective $\Phi(x;y)$, improving data consistency and satisfaction of PDE constraints, but each additional inner update adds a proportional increase in runtime.

\textbf{Selective correction start time ($t_s$).}
As discussed in \citep{freedom, dps_hard1, dreamsampler}, enforcing guidance is more effective later in the reverse diffusion process, when the semantic structure begins to emerge. 
To reduce unnecessary computation at early, high-noise diffusion steps, we adopt this selective correction, where the correction step is executed only for reverse diffusion timesteps $t = t_s, t_s-1, \ldots, 1,$ and skipped for $t > t_s$. 
We report this choice as the fraction $t_s/T$ of the $T$ diffusion steps; a smaller $t_s/T$ concentrates corrections in later, lower-noise stages at lower cost.

\textbf{PDE penalty coefficients ($\lambda$).}
\label{subsec:penalty_coefficients}
For data assimilation and topology optimization, physical constraints are incorporated into the objective function via penalty terms (e.g., $\lambda$, $\lambda_1$, $\lambda_2$), which balance data fidelity and PDE residuals.
Insufficient penalty strength fails to enforce physical constraints, whereas overly large penalties can hinder convergence and degrade data consistency.
 \vspace{-1mm}
\subsection{Theoretical Analysis of the Design Space}
\label{sec:theory}
 \vspace{-1mm}
\begin{revblock}
The correction step in Eq.~\eqref{eq:optimization} minimizes $\Phi(x;y)$ starting from the Tweedie estimate $\hat{x}_0(x_t)$, whereas the quantity of interest given $x_t$ is the posterior-averaged objective $\mathbb{E}[\Phi(x_0)\mid x_t]$. We analyze the discrepancy between the two at two levels: for objective values (the \emph{Jensen gap}, Proposition~\ref{prop:bias}) and for the gradients that the inner updates actually use (Proposition~\ref{prop:grad}). Both are governed by the posterior covariance $\Sigma_t = \mathrm{Cov}(x_0\mid x_t)$ together with the curvature of $\Phi$ or its rate of change, and both are amplified by nonlinear PDE constraints. We present this analysis as a qualitative explanation of the empirical trends in Section~\ref{sec:main_results}, not as a rule that prescribes $(N, t_s, \lambda)$.
\end{revblock}

\begin{assumption}
\label{asm:smooth}
(i)~$\Phi(\,\cdot\,;y)$ is twice continuously differentiable on a convex region $\mathcal{K}$ containing the support of $x_0\mid x_t$, with Hessian $H_\Phi := \nabla^2\Phi$ satisfying $\|H_\Phi(\hat{x}_0(x_t))\|_F \leq M_\Phi$ and $L_H$-Lipschitz on $\mathcal{K}$, and $\mathbb{E}[\|x_0-\hat{x}_0(x_t)\|^3\mid x_t]<\infty$.
(ii)~The posterior covariance satisfies $\Sigma_t \preceq \sigma_t^2 I$ for all $t$, where $\sigma_t^2 = (1-\bar\alpha_t)/\bar\alpha_t$.
(iii)~The denoiser is exact: $\hat{x}_0(x_t) = \mathbb{E}[x_0\mid x_t]$.
\end{assumption}

\noindent
Condition~(i) holds for FWI and DA; the TO volume penalty uses a $\mathrm{ReLU}$, so for TO the analysis applies to a smooth surrogate of that penalty. Condition~(ii) holds whenever the marginal $p_t$ is log-concave (e.g., at noise levels where Gaussian smoothing dominates the prior curvature) via the second-order Tweedie identity (Appendix~\ref{app:cov_bound}). Conditions~(ii) and~(iii) are idealizations: we do not verify (ii) for the learned distributions, and a learned denoiser satisfies (iii) only approximately (Remark~\ref{rem:scope} gives the resulting correction).

\begin{proposition}[Jensen Gap Bound]
\label{prop:bias}
Under Assumption~\ref{asm:smooth} and the forward process with $\sigma_t^2 = (1-\bar\alpha_t)/\bar\alpha_t$,
\vspace{-1mm}
\begin{align}
  \underbrace{\mathbb{E}[\Phi(x_0)\mid x_t]
    - \Phi(\hat{x}_0(x_t))}_{\text{Jensen gap}}
  &\;=\;
  \frac{1}{2}\, \mathrm{tr}\!\bigl(H_\Phi(\hat{x}_0)\,\Sigma_t\bigr) \;+\; R_t
  \label{eq:bias} \\[-0.6em]
  \tfrac{1}{2}\,\bigl|\mathrm{tr}\!\bigl(H_\Phi(\hat{x}_0)\,\Sigma_t\bigr)\bigr|
  &\;\leq\;
  \frac{M_\Phi\,\sqrt{d}}{2}\;\sigma_t^2,
  \label{eq:bias_bound}
\end{align}
\vspace{-0.5mm}
where $R_t$ is the third-order Taylor remainder, $|R_t| \le \tfrac{L_H}{6}\,\mathbb{E}[\|x_0-\hat{x}_0(x_t)\|^3 \mid x_t]$, and $d = \dim(x)$. The bound vanishes as $t\!\to\!0$ and is largest near $t = T$.
\end{proposition}

\noindent
The expansion in Eq.~\eqref{eq:bias} follows from a second-order Taylor expansion of $\mathbb{E}[\Phi(x_0)\mid x_t]$ around $\hat{x}_0(x_t)$, with $R_t$ collecting the third- and higher-order terms (Appendix~\ref{app:theory}). The same Jensen-gap appears qualitatively in physics-informed diffusion training~\citep{pidm,pild,piddm} as motivation for heuristic loss-weighting schedules; Eq.~\eqref{eq:bias_bound} provides a quantitative second-order bound for the inference-time correction step on the PDE-constrained objective~$\Phi$.

\begin{wrapfigure}[19]{r}{0.44\textwidth}
    \vspace{-3mm}
    \centering
    {\color{black}\includegraphics[width=0.43\textwidth]{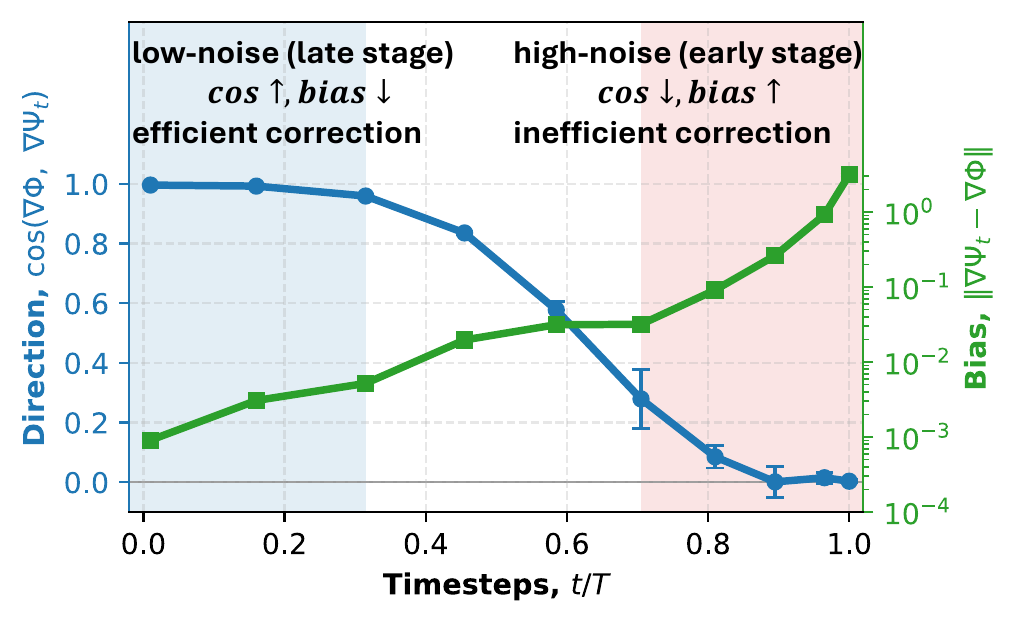}}%
    \vspace{-3mm}
    \caption{\rev{
    \textbf{Gradient alignment along a reverse trajectory.} Blue, left axis: cosine between $\nabla\Phi(\hat{x}_0)$ and the estimate of $\nabla\Psi_t(\hat{x}_0)$ from samples of the learned model (Appendix~\ref{app:grad_bias}). Green, right axis (log): absolute bias $\|\nabla\Psi_t-\nabla\Phi\|$. Mean and $95\%$ confidence interval over eight trajectories.}}
    \vspace{-3mm}
    \label{fig:grad_align}
\end{wrapfigure}

\begin{revblock}
\paragraph{From objective values to gradients.}
Proposition~\ref{prop:bias} concerns objective values, whereas each inner update uses the gradient $\nabla\Phi$. To address the gradient directly, let $\delta := x_0 - \hat{x}_0(x_t)$ with $x_0\sim p(x_0\mid x_t)$, and define the \emph{fixed-distribution surrogate}
\begin{equation}
  \label{eq:surrogate}
  \Psi_t(x) \;:=\; \mathbb{E}\bigl[\Phi(x+\delta)\mid x_t\bigr],
\end{equation}
which shifts the posterior residual to an arbitrary point $x$. At $x=\hat{x}_0(x_t)$ it equals the posterior-averaged objective $\mathbb{E}[\Phi(x_0)\mid x_t]$ of Eq.~\eqref{eq:bias}, and since the law of $\delta$ does not depend on $x$, $\nabla\Psi_t(x) = \mathbb{E}[\nabla\Phi(x+\delta)\mid x_t]$.

\begin{proposition}[Gradient Bias]
\label{prop:grad}
Under Assumption~\ref{asm:smooth}, suppose that $\nabla^2\Phi$ is $L_H$-Lipschitz on a convex set $\mathcal{K}$ that contains $x$ and $x+\delta$ for every $\delta$ in the support of the posterior residual. Then
\begin{equation}
  \label{eq:grad_bias}
  \bigl\|\nabla\Psi_t(x)-\nabla\Phi(x)\bigr\|
  \;\leq\;
  \beta_t \;:=\; \frac{L_H}{2}\,\mathrm{tr}(\Sigma_t)
  \;\leq\; \frac{L_H\,d}{2}\,\sigma_t^2 .
\end{equation}
\end{proposition}

\begin{corollary}[Descent Direction]
\label{cor:descent}
Under the conditions of Proposition~\ref{prop:grad}, if $\beta_t < \|\nabla\Phi(x)\|$, then
$\langle \nabla\Phi(x), \nabla\Psi_t(x)\rangle \geq \|\nabla\Phi(x)\|\bigl(\|\nabla\Phi(x)\|-\beta_t\bigr) > 0$,
so $-\nabla\Phi(x)$ is a descent direction of the surrogate $\Psi_t$ at $x$.
\end{corollary}

\noindent
The proof (Appendix~\ref{app:grad_bias}) expands $\nabla\Phi(x+\delta)$ to first order with an integral remainder; Assumption~\ref{asm:smooth}(iii) gives $\mathbb{E}[\delta\mid x_t]=0$, which removes the linear term, and $\mathbb{E}[\|\delta\|^2\mid x_t]=\mathrm{tr}(\Sigma_t)$.

\begin{remark}[Scope of Proposition~\ref{prop:grad}]
\label{rem:scope}
\textbf{Learned denoiser.} If $e := \mathbb{E}[x_0\mid x_t]-\hat{x}_0(x_t)\neq 0$, the linear term no longer vanishes and the bound becomes $\|H_\Phi(x)\,e\| + \tfrac{L_H}{2}\bigl(\mathrm{tr}(\Sigma_t)+\|e\|^2\bigr)$.
\textbf{Scope.} The bound is pointwise and concerns the gradient-descent direction $-\nabla\Phi$; it does not by itself guarantee that $N$ inner updates, in particular the Adam updates of our experiments, decrease $\Psi_t$ (Appendix~\ref{app:opt_sensitivity} compares Adam with gradient descent empirically).
\textbf{Source of the bias.} The gradient bias is governed by the third derivative of $\Phi$: it vanishes for quadratic objectives, such as a linear forward model with a squared loss, and therefore arises from the nonlinearity of the physics. For a quadratic or linear data term plus a penalty $\lambda P(x)$ with $P=\|\mathcal{C}(x)\|^2$, $L_H = \lambda L_P$ on a fixed bounded region (Appendix~\ref{app:grad_bias}).
\textbf{Absolute versus directional bias.} A larger $\lambda$ increases the absolute bound $\beta_t$ but does not imply a worse gradient direction: for $\Phi=\lambda P$, the angle between $\nabla\Phi$ and $\nabla\Psi_t$ does not depend on $\lambda$, because both gradients scale by $\lambda$. How the angle depends on $t$ and $\lambda$ is therefore an empirical question (Figure~\ref{fig:grad_align}).
\end{remark}
\end{revblock}

\paragraph{Why PDE constraints amplify the gap.}
The first factor $\Sigma_t$ in Eq.~\eqref{eq:bias_bound}
is bounded by the noise schedule (Assumption~\ref{asm:smooth}(ii)), while the second factor $M_\Phi$ depends on the structure of $\Phi$.
For the objectives in Section~\ref{Formulation}, the
Hessian decomposes into data-fidelity and PDE-penalty contributions:
\begin{equation}
  \label{eq:hessian_pde}
  H_\Phi
  \;=\;
  H_{\mathcal{L}_{\mathrm{data}}}
  + 2\lambda\!\left(
    J_\mathcal{C}^\top J_\mathcal{C}
    + \textstyle\sum_i \mathcal{C}_i(x)\,H_{\mathcal{C}_i}
  \right),
\end{equation}
where $J_\mathcal{C}$ is the Jacobian of $\mathcal{C}$ and $H_{\mathcal{C}_i}$ is the Hessian of its $i$-th
component (Appendix~\ref{app:theory}). These terms are non-negligible for nonlinear physics (wave propagation, fluid dynamics, elasticity) and can increase the curvature bound $M_\Phi$ beyond that of a purely data-fidelity objective.

\begin{revblock}
\begin{corollary}[Correction Threshold]
\label{cor:ts}
For a fixed absolute tolerance $\varepsilon > 0$ on the gradient bias, the bound of Eq.~\eqref{eq:grad_bias} is at most $\varepsilon$ for all $t \le t_\varepsilon$, where
\begin{equation}
  \label{eq:ts_star}
  t_\varepsilon
  \;:=\;
  \max\bigl\{\,t \,:\,
    \sigma_t^2 \leq 2\varepsilon / (L_H\, d)
  \bigr\}.
\end{equation}
A larger $L_H$ gives a smaller $t_\varepsilon$.
\end{corollary}

\begin{corollary}[Penalty-Coupled Threshold]
\label{cor:lambda}
For objectives of the form in Remark~\ref{rem:scope} with $L_H = \lambda L_P$, $t_\varepsilon$ is non-increasing in $\lambda$ for a fixed absolute tolerance $\varepsilon$.
\end{corollary}

\noindent
Two cautions apply to these corollaries. First, $t_\varepsilon$ is a property of the bound for a chosen tolerance; it is distinct from the empirical window limit $t_s^*$ that we measure in Section~\ref{sec:theory_emp}. The analysis indicates the direction in which the window should move with curvature, not the value of $t_s^*$. Second, Corollary~\ref{cor:lambda} concerns the \emph{absolute} bias (Remark~\ref{rem:scope}). Whether $t_s^*$ shrinks with $\lambda$ is tested empirically in Section~\ref{sec:theory_emp}.

\begin{remark}[Number of Inner Updates]
\label{rem:N}
Empirically, the number of updates $N$ needed to approach the minimum grows with $\lambda$ (Figure~\ref{fig:cor_verify}, left), and we report this as an observation rather than a consequence of the bounds. Appendix~\ref{app:opt_sensitivity} tests whether the observation is robust to the choice of inner optimizer and step size.
\end{remark}
\end{revblock}

\paragraph{Practical considerations.}
\begin{revblock}
Because $M_\Phi$ and $L_H$ require Hessian or higher-derivative information through the PDE solver, they are not computed in practice: the analysis explains \emph{why} late corrections are more cost-effective but does not prescribe $t_s$ or $N$ for a new problem, and selection remains empirical. Two low-cost procedures follow from our measurements. \textbf{A default without calibration:} $N=20$ with $t_s/T=0.5$ stays within $1.3\%$ of the full-window error on all six benchmarks while using $51$--$55\%$ of the runtime (Table~\ref{tab:window}). \textbf{A one-dimensional scan:} because the error saturates in $N$, scanning $t_s/T$ at a fixed $N=10$ locates the task-dependent window limit at $20$--$22\%$ of the cost of the full $(N, t_s/T)$ sweep (Appendix~\ref{sec:limitations}).
To probe the gradient bias directly without Hessian computations, we estimate $\nabla\Psi_t(\hat{x}_0)$ along a reverse trajectory by averaging $\nabla\Phi$ over samples of $x_0$ drawn from the learned model conditioned on $x_t$, and compare it with $\nabla\Phi(\hat{x}_0)$ (Figure~\ref{fig:grad_align}). A cheaper value-level proxy, the variance of $\Phi$ under Gaussian perturbations of $\hat{x}_0$, is described in Appendix~\ref{app:emp_proxy}.
\end{revblock}

\paragraph{Summary and connection to empirical study.}
\rev{The analysis motivates three expectations, which we test in Section~\ref{sec:theory_emp}: (i) the bias of the correction, at both the value and the gradient level, decreases toward late, low-noise stages; (ii) consequently, at a fixed budget, concentrating updates in a late window should be more cost-effective than spreading them over all timesteps; and (iii) for a fixed absolute tolerance, a larger penalty $\lambda$ shrinks the window over which the bias bound holds. The dependence of $N$ on $\lambda$ is not a prediction of the analysis and is reported as an empirical observation (Remark~\ref{rem:N}).}

\vspace{-2mm}
\section{Related Works}
\vspace{-2mm}
\subsection{Diffusion Priors for Inverse Problems}
\vspace{-1mm}
Inverse problems can be formulated as posterior inference,
$p(x|y) \propto p(x)p(y|x)$, where $p(x)$ encodes prior knowledge and $p(y|x)$ enforces data consistency.
Plug-and-play (PnP) diffusion methods instantiate this by combining pretrained diffusion models as implicit priors with inference-time corrections during the reverse process.
A key distinction among diffusion-based inverse solvers lies in how inference-time corrections are applied.
Early approaches such as DPS~\citep{dps} inject a single likelihood-gradient correction per reverse step, whereas DiffPIR~\citep{diffpir} alternates denoising with data-consistency proximal steps.
Recent approaches strengthen enforcement via multiple inner iterations per reverse step, including HQS-based methods~\citep{hqs4}, DDS~\citep{dds}, PnP-DM~\citep{pnpdm}, and DAPS~\citep{daps}.
These choices are particularly consequential in PDE inverse problems, where evaluating the objective involves expensive forward models and physics-based residuals.
A related thread analyzes the approximation error of these corrections, e.g., the Tweedie-based likelihood in DPS~\citep{dps} and refinements thereof~\citep{mcg, pseudo_inverse}; our analysis instead targets a Jensen-gap bound specific to PDE-constrained objectives, where nonlinear physics amplifies the bias beyond data-fidelity-only analyses.
\vspace{-1mm}
\subsection{Diffusion Models for PDEs}
\vspace{-1mm}
Diffusion models are increasingly adapted for domain-specific scientific applications.
In FWI, diffusion priors regularize velocity models while injecting observation-driven gradients from wave-equation misfits at each reverse step~\citep{diff_fwi1,diff_fwi2,diff_fwi3}.
These approaches rely on one-step guidance and do not explore inference-time design choices.
In DA, score-based methods combine learned priors with observation likelihoods at inference time~\citep{diff_da3}, while physics-aware variants incorporate PDE residuals as guidance during sampling~\citep{diff_da4, fundps}.
In TO, diffusion models have been explored for constrained design generation~\citep{beat_gan_topo, diff_topo1}, while physics-informed variants enforce PDE constraints through training-time losses, producing physically consistent samples without inference-time correction~\citep{pidm}.
Recently, InverseBench~\citep{inversebench} evaluates PnP diffusions across scientific applications, but focuses on algorithmic variants under fixed configurations.
In contrast, our work systematically analyzes the inference-time design space and maps the resulting performance--efficiency trade-offs in PDE inverse problems.
\subsection{Relation to Existing Studies}
\label{sec:relation}
\vspace{-1mm}
\begin{wrapfigure}{r}{0.35\textwidth}
    \vspace{-9.5mm}
    \centering
    \includegraphics[width=0.34\textwidth]{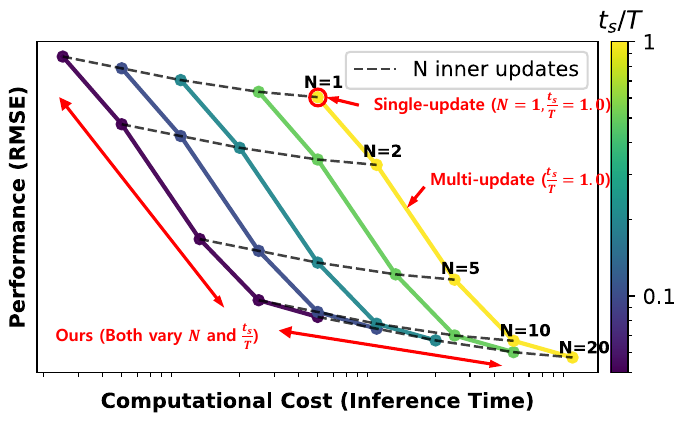}
    \vspace{-2mm}
    \caption{\textbf{Design-space view of PnP diffusion.}
    Existing methods occupy fixed configurations in the $(N,\tfrac{t_s}{T})$ plane: single-update at $(1,1.0)$ (red), multi-update along $\tfrac{t_s}{T}{=}1.0$ (yellow). Our framework varies on both axes.}
    \label{fig:conceptual_relation}
    \vspace{-4mm}
\end{wrapfigure}
\vspace{-1mm}
Figure~\ref{fig:conceptual_relation} and Table~\ref{table_features} provide a unified design-space view of existing diffusion-based inverse solvers. We characterize prior methods along three inference-time dimensions: the number of inner updates $N$, the selective correction start time $t_s$, and the use of PDE residuals or penalties during inference.
Single-update methods such as DPS correspond to $(N\!=\!1,\!\frac{t_s}{T}\!=\!1.0)$ and apply weak corrections uniformly across all reverse steps.
Multi-update methods increase $N$ to strengthen enforcement but still operate along the $\frac{t_s}{T}\!=\!1.0$ trajectory, applying corrections at every timestep.
Among PDE-specific methods, several incorporate physics via residual guidance or penalties during inference, but still apply corrections uniformly across all reverse steps and do not combine them with multiple inner updates.
\rev{Our study varies both $N$ and $t_s$ and combines them with PDE penalties. None of the three axes is new in isolation (DAPS, DreamSampler, and CoCoGen/DiffusionPDE/FunDPS, respectively), and we do not propose a new inference mechanism. The contribution is the joint characterization, under one implementation and matched budgets, that no individual method provides: (i) at equal cost, the allocation of corrections across timesteps matters; (ii) a task-dependent window limit below which accuracy degrades sharply; and (iii) the coupling between penalty strength and the number and timing of updates (Sections~\ref{sec:main_results}--\ref{sec:theory_emp}).}

\begin{figure*}[t]
    \centering
    \vspace{-3mm}
    \begin{subfigure}[t]{0.325\textwidth}
        \centering
        \includegraphics[width=\linewidth]{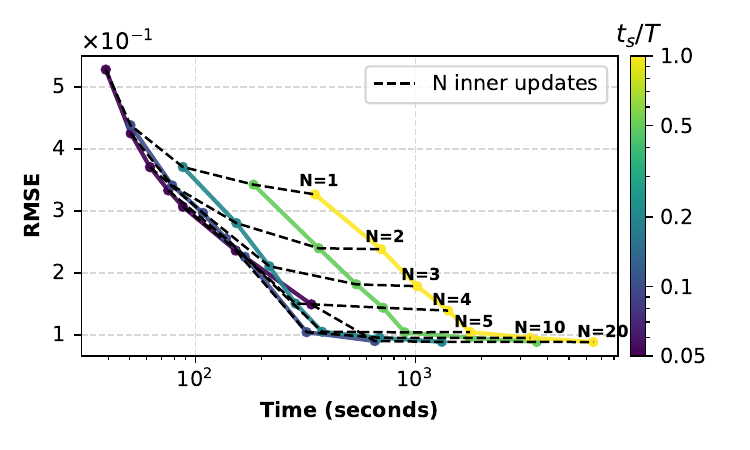}
        \caption{FWI (CurveFault)}
    \end{subfigure}
    \hfill
    \begin{subfigure}[t]{0.325\textwidth}
        \centering
        \includegraphics[width=\linewidth]{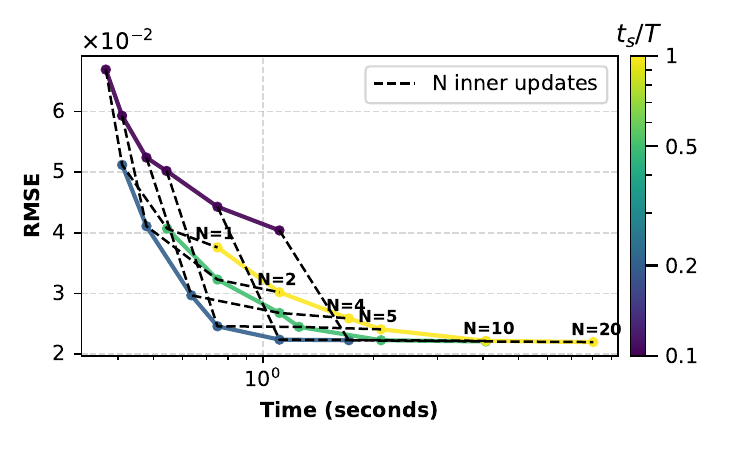}
        \caption{DA (Lorenz-63)}
    \end{subfigure}
    \hfill
    \begin{subfigure}[t]{0.325\textwidth}
        \centering
        \includegraphics[width=\linewidth]{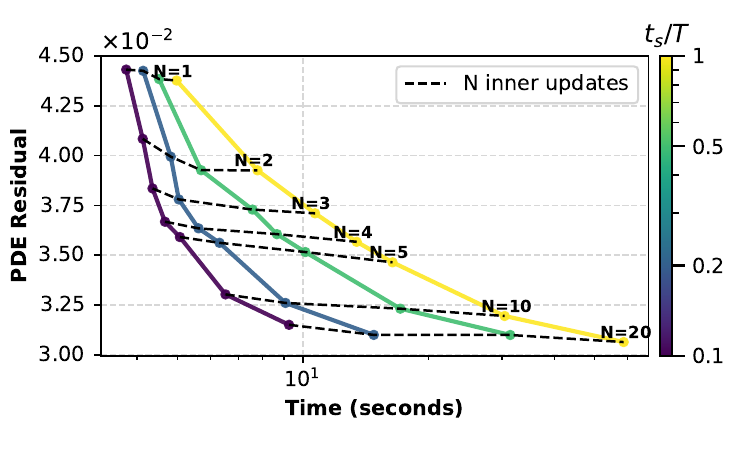}
        \caption{TO (In-distribution)}
    \end{subfigure}

    \begin{subfigure}[t]{0.325\textwidth}
        \centering
        \includegraphics[width=\linewidth]{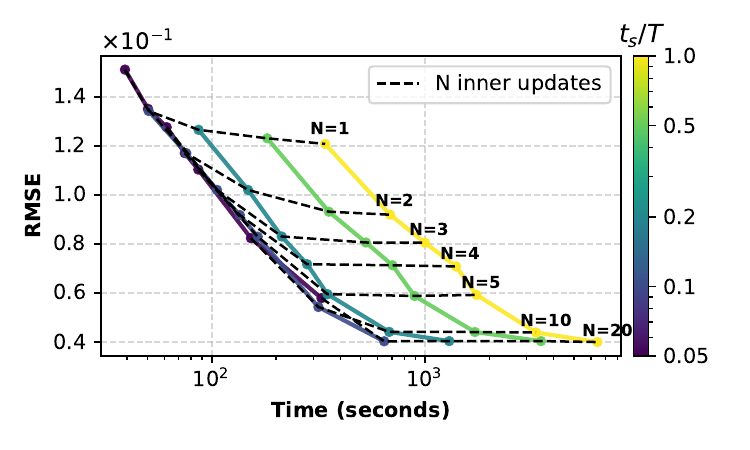}
        \caption{FWI (Style)}
    \end{subfigure}
    \hfill
    \begin{subfigure}[t]{0.325\textwidth}
        \centering
        \includegraphics[width=\linewidth]{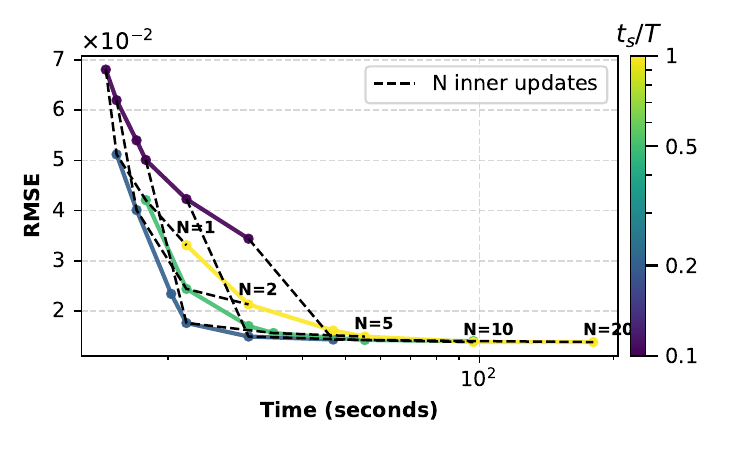}
        \caption{DA (Kolmogorov Flow)}
    \end{subfigure}
    \hfill
    \begin{subfigure}[t]{0.325\textwidth}
        \centering
        \includegraphics[width=\linewidth]{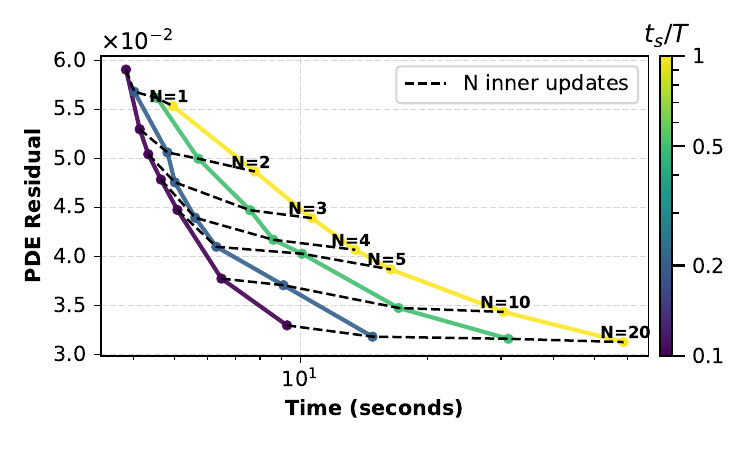}
        \caption{TO (Out-of-distribution)}
    \end{subfigure}
    \caption{\textbf{Performance--efficiency tradeoffs in plug-and-play diffusion for PDE inverse problems.} For FWI (a, d) and DA (b, e), reconstruction error is measured by RMSE, while for TO (c, f), performance is quantified by the RMSE of the elastic PDE residual.
    Colors indicate $\frac{t_s}{T}$, where $T$ is the total diffusion steps, and corrections are applied only during reverse diffusion steps $t_s, t_s-1, \ldots, 1$, while dashed curves correspond to the number of inner updates $N$. Across all tasks, increasing $N$ improves performance but exhibits saturation, whereas a smaller $\frac{t_s}{T}$ substantially reduces computational cost. 
    For comparable total correction budgets, concentrating correction in later diffusion steps consistently yields better performance, revealing a Pareto frontier between performance and runtime. Across tasks, configurations with $N \! \in \![10, 20]$ combined with $\frac{t_s}{T} \! \in \![0.2, 0.5]$ consistently lie near this frontier, achieving high accuracy while maintaining a feasible computational cost.}
    \label{fig:rmse_2x3_comparison}
    \vspace{-5mm}
\end{figure*}

\begin{figure*}[htpb]
    \centering
    \begin{subfigure}[t]{0.49\textwidth}
        \centering
        \includegraphics[width=\textwidth]{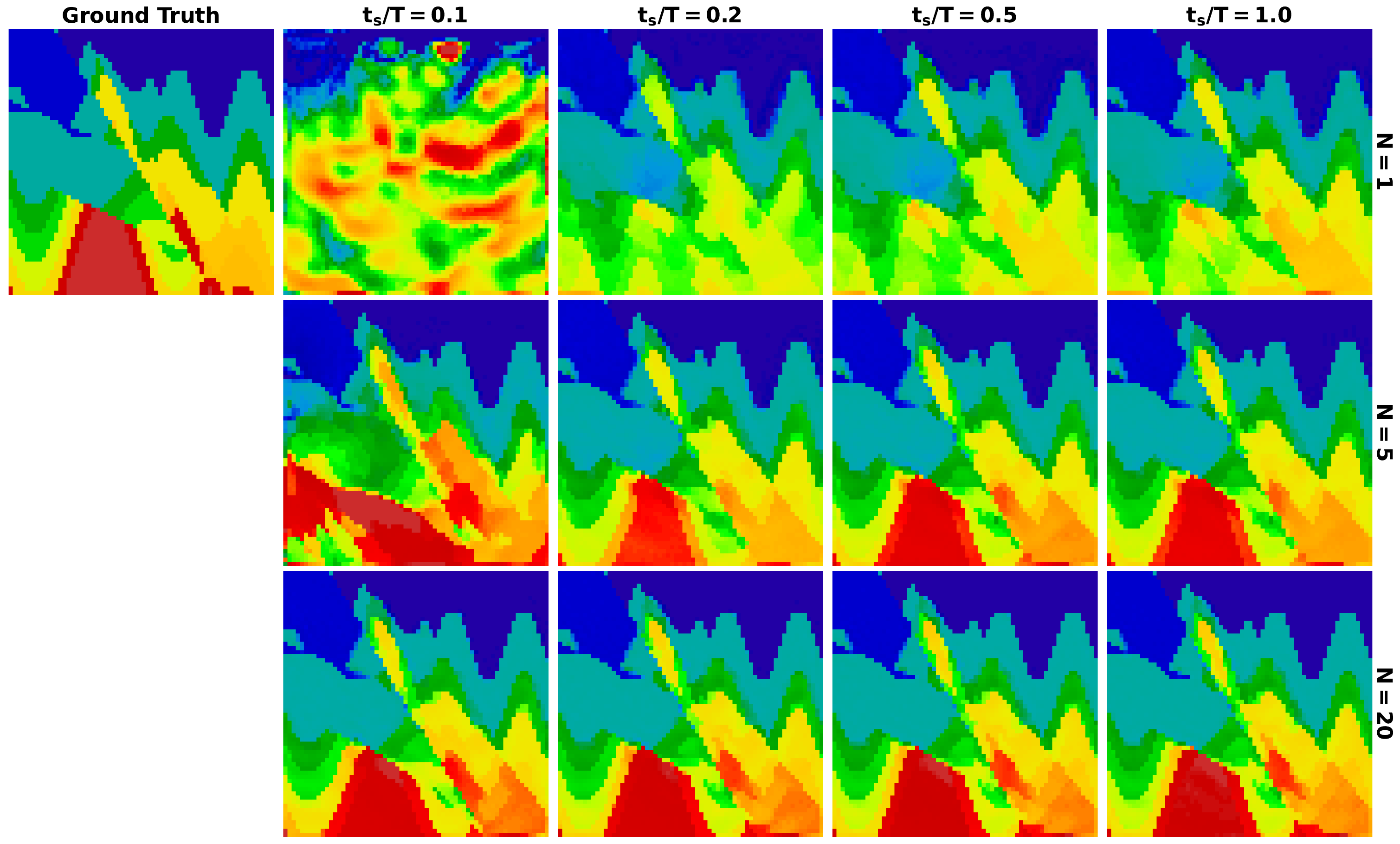}
        \caption{FWI (CurveFault)}
        \label{fig:fwi_curvefault}
    \end{subfigure}
    \hfill
    \begin{subfigure}[t]{0.49\textwidth}
        \centering
        \includegraphics[width=\textwidth]{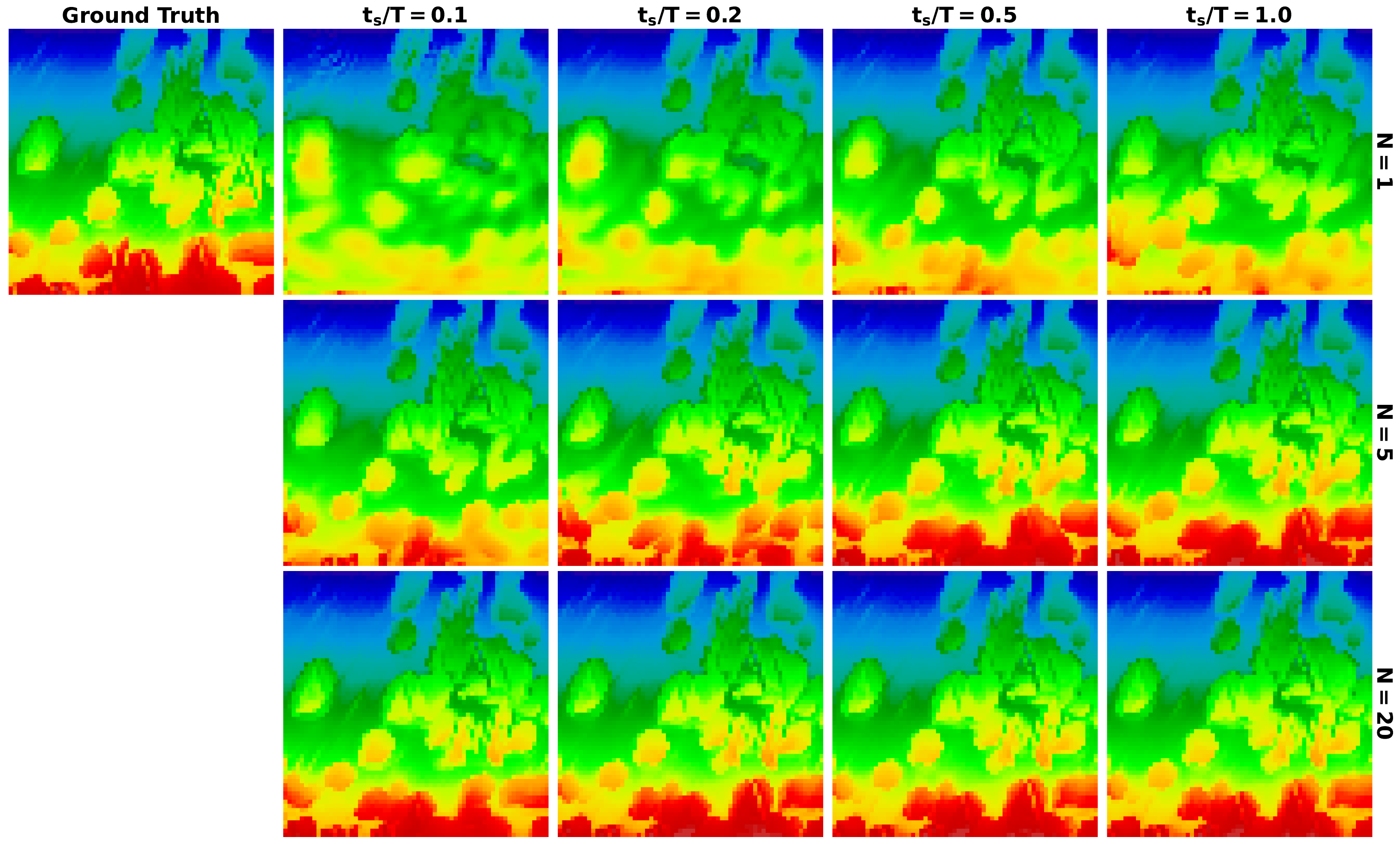}
        \caption{FWI (Style)}
        \label{fig:fwi_style}
    \end{subfigure}

    \begin{subfigure}[t]{0.49\textwidth}
        \centering
        \includegraphics[width=\textwidth]{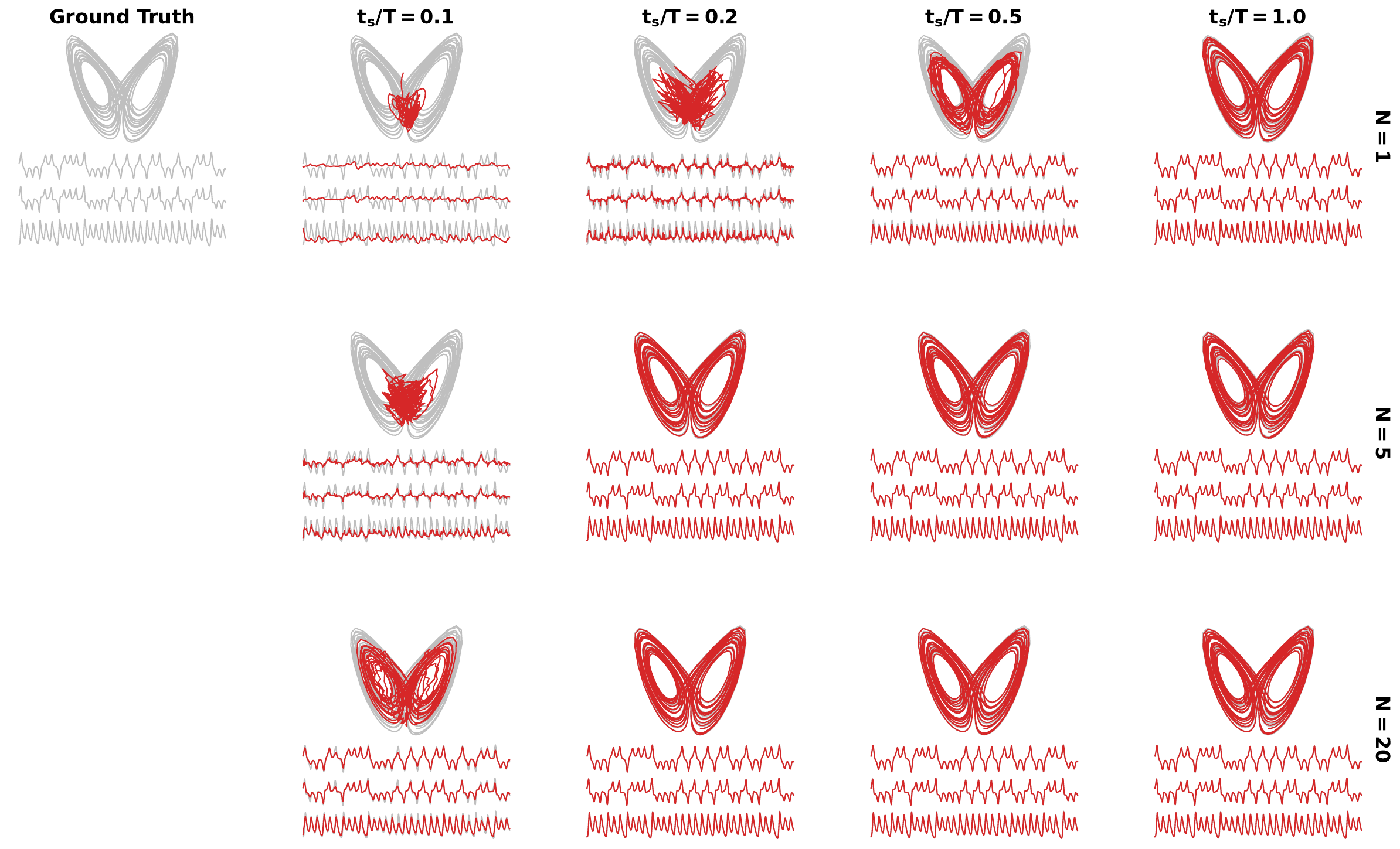}
        \caption{DA (Lorenz-63)}
        \label{fig:da_lorenz}
    \end{subfigure}
    \hfill
    \begin{subfigure}[t]{0.49\textwidth}
        \centering
        \includegraphics[width=\textwidth]{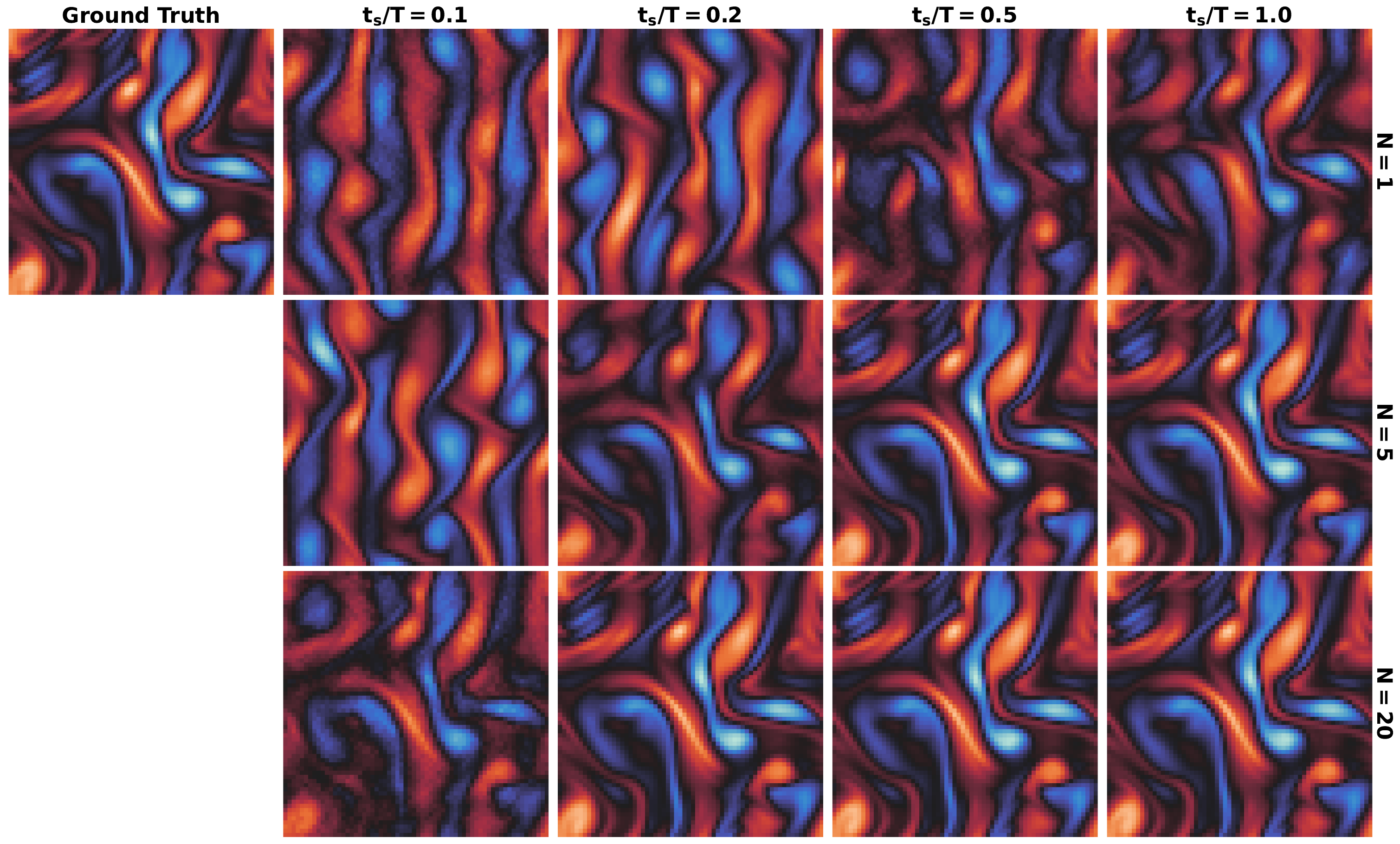}
        \caption{DA (Kolmogorov Flow)}
        \label{fig:da_kolmogorov}
    \end{subfigure}
    \begin{subfigure}[t]{0.49\textwidth}
        \centering
        \includegraphics[width=\textwidth]{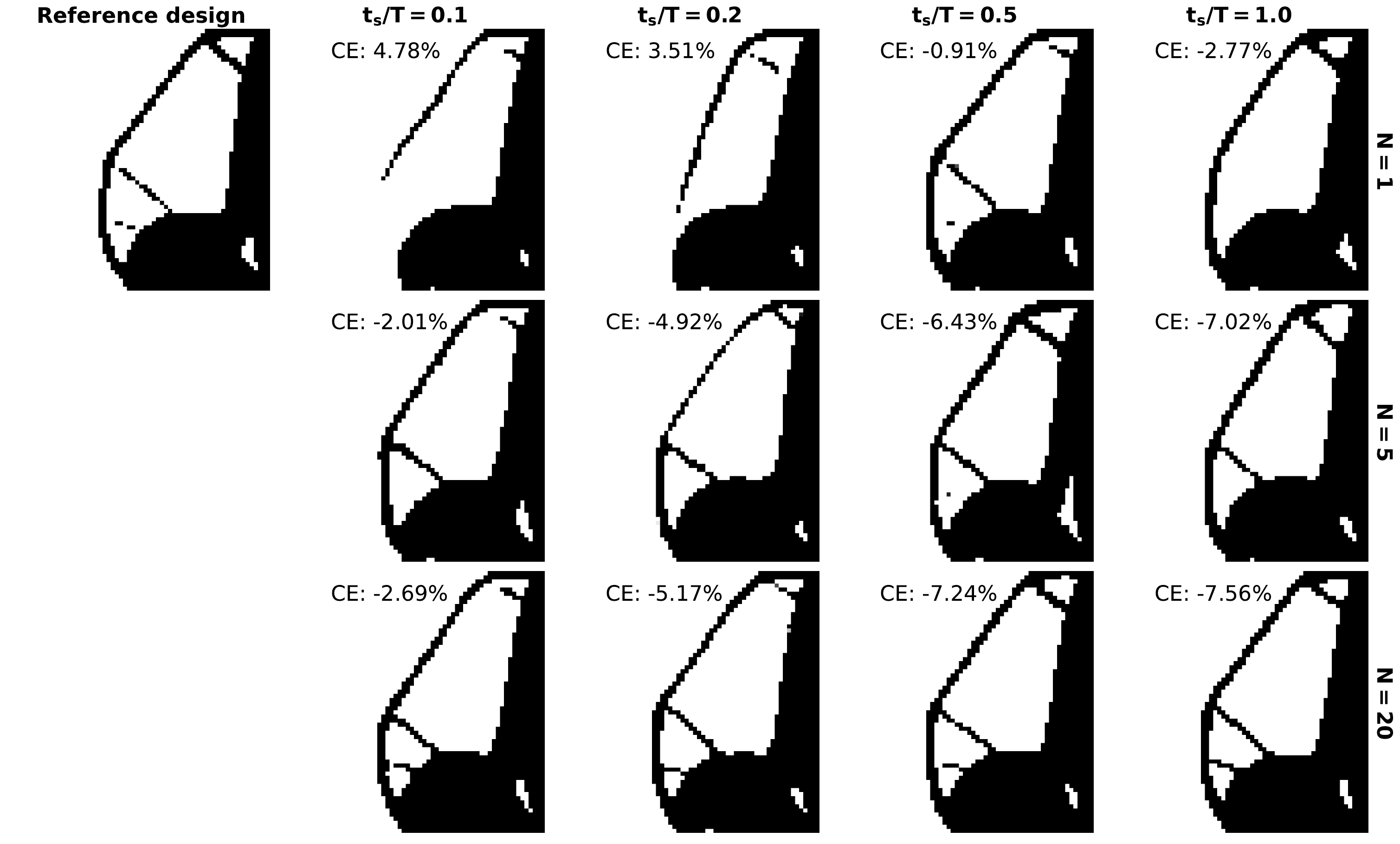}
        \caption{TO (In-distribution)}
        \label{fig:to_indist}
    \end{subfigure}
    \hfill
    \begin{subfigure}[t]{0.49\textwidth}
        \centering
        \includegraphics[width=\textwidth]{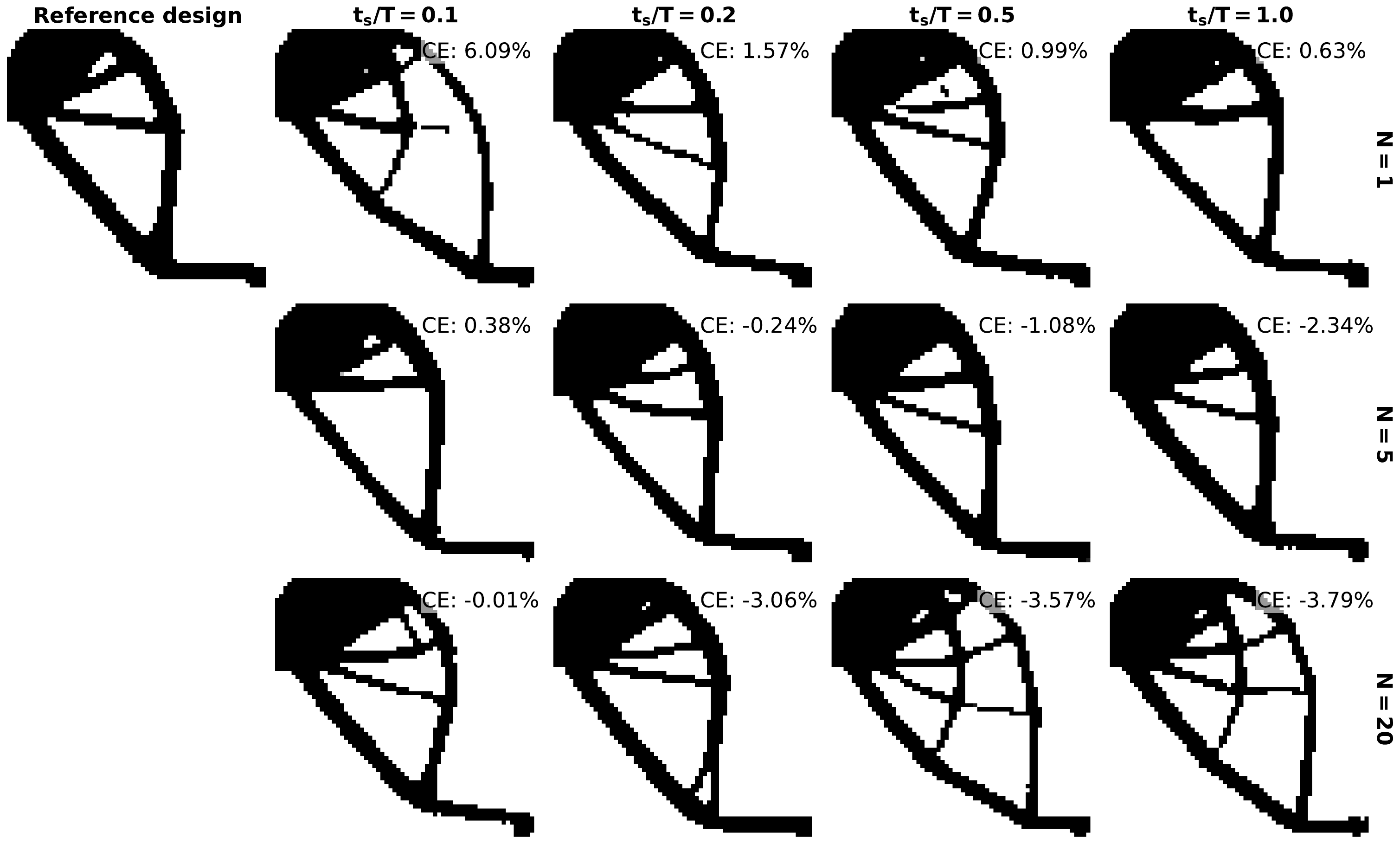}
        \caption{TO (Out-of-distribution)}
        \label{fig:to_outdist}
    \end{subfigure}

    \caption{\textbf{Qualitative results across the PDE inverse problems.}
    Ground truth (or reference) and reconstructed solutions are shown for
    (a) FWI (CurveFault),
    (b) FWI (Style),
    (c) DA (Lorenz-63),
    (d) DA (Kolmogorov Flow),
    (e) TO (in-distribution), and
    (f) TO (out-of-distribution) benchmarks.
    At $N=1$, the corrections are insufficient to fully optimize the objective, leading to suboptimal reconstructions or designs.
    In contrast, at $N=20$, performance remains strong even when corrections are restricted to the final $20\%$ of the reverse process, $\frac{t_s}{T}=0.2$, indicating that runtime can be substantially reduced without significant degradation. Notably, results of $N=5$ with $\frac{t_s}{T}=0.2$, which concentrate corrections in the final $20\%$ of the reverse process, often yield higher-quality results than those with $N=1$ and $\frac{t_s}{T}=1$, which uniformly distribute the correction counts, despite having the same total correction counts. For the TO benchmarks, reference designs are obtained using the traditional SIMP method~\citep{to2} and included in the test set. Performance for each topology is measured by the median compliance error relative to the reference design; negative compliance errors indicate that the generated designs are more structurally stable under the given boundary conditions than the SIMP reference.}
    \label{fig:qualitative_3x2}
\end{figure*}

\section{Experiments}
\label{sec:experiments}
\vspace{-1mm}
\subsection{Datasets and Implementations}
\vspace{-1mm}
For full-waveform inversion (FWI), we use the CurveFault B and Style B datasets from the OpenFWI benchmark \citep{openfwi}.
For data assimilation (DA), we follow the data generation and experimental setup described in \citet{diff_da3} for both the Lorenz-63 system and the Kolmogorov flow.
For topology optimization (TO), we use the benchmark dataset introduced in \citet{beat_gan_topo}.
The total number of diffusion steps $T$ is task-dependent: we set $T{=}1000$ for both FWI benchmarks, $T{=}200$ for both DA benchmarks, and $T{=}100$ for both TO benchmarks. We utilize the Adam optimizer \citep{adam} for the inner gradient-based updates. Further details on the datasets and implementations are provided in Appendix~\ref{problem_details} and \ref{implementation_details}. 
\vspace{-1mm}
\begin{figure*}[t]
    \centering
    \includegraphics[width=0.9\textwidth]{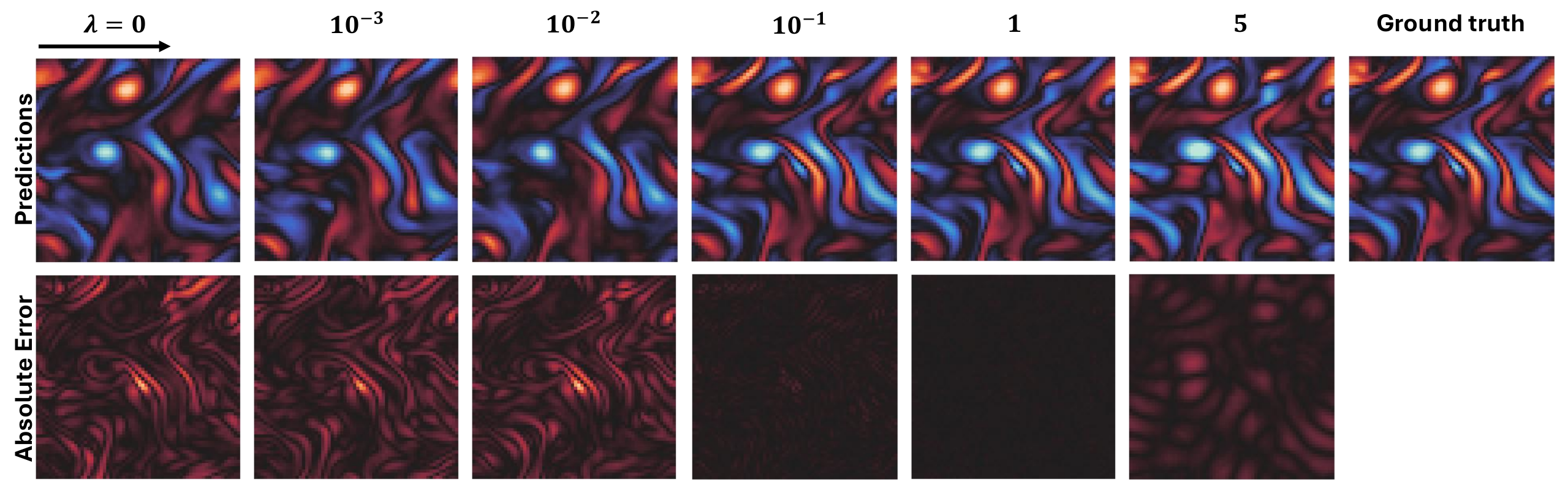}
    \vspace{-1mm}
    \caption{\textbf{Sensitivity to the PDE penalty coefficient $\lambda$ in DA.} The top row shows predictions for various values of $\lambda$, while the second row presents the corresponding absolute errors with respect to the ground truth. A small penalty coefficient ($\lambda\!\leq\! 10^{-2}$) is less effective at enforcing the PDE constraints, causing the predictions to fail to capture fine details. In contrast, a large penalty coefficient leads to unstable predictions. Notably, when $\lambda\!=\!0$, the reconstruction relies solely on sparse observations in DA tasks, yielding significantly inferior results compared to those incorporating PDE constraints.
    The interaction between $\lambda$ and the number of inner updates $N$ is further illustrated in Figure~\ref{fig:sensi}.}
    \label{figure_da_sensitivity}
\end{figure*}
\subsection{Empirical Results}
\label{sec:main_results}
All comparisons in this study are between configurations of the unified denoise--correct--sample structure under the correction operation of Eq.~\eqref{eq:inner-update}; we map how the shared inference-time controls $(N, t_s, \lambda)$ govern the accuracy--efficiency trade-off, rather than claiming superiority over prior methods under their own implementations and schedules.
Figures~\ref{fig:rmse_2x3_comparison} and~\ref{fig:rmse_2x3_comparison_2} map the interaction between the number of inner updates $N$ and the correction start time $t_s$; qualitative results are shown in Figure~\ref{fig:to_qualitative_appx}.

\textbf{Effect of the number of inner updates ($N$).}
Increasing $N$ beyond a single update improves performance on all benchmarks, since $\Phi(\mathbf{x};\mathbf{y})$ is minimized more thoroughly, but each update adds a proportional runtime cost. The gains saturate: for $N\!\in\!\{5,10,20\}$ the improvement diminishes, and on all six benchmarks the error changes by less than $10\%$ from $N{=}10$ to $N{=}20$ at $t_s/T{=}1$.

\begin{figure}[t]
\centering
\begin{minipage}[c]{0.42\textwidth}
\centering
\includegraphics[width=\linewidth]{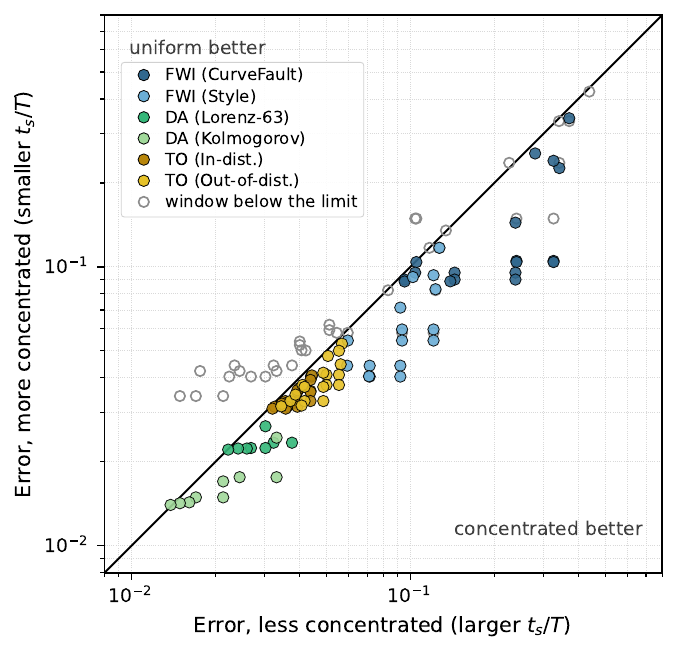}
\end{minipage}\hfill
\begin{minipage}[c]{0.54\textwidth}
\centering
\captionof{table}{\textbf{Large runtime savings at small accuracy cost, down to a task-dependent limit} ($t_s/T{=}0.10$ for FWI and TO, $0.20$ for DA). Each cell gives the error increase relative to applying the same $N{=}20$ corrections at $t_s/T{=}1$.}
\label{tab:window}
\scriptsize
\setlength{\tabcolsep}{2.4pt}
\renewcommand{\arraystretch}{1.15}
\begin{tabular}{lcccc}
\toprule
$t_s/T$ & 0.50 & 0.20 & 0.10 & 0.05 \\
Runtime kept $\downarrow$ (vs.\ $t_s/T{=}1$)  & $51$--$55\%$ & $20$--$26\%$ & $10$--$17\%$ & $5\%$ \\
\midrule
& \multicolumn{4}{c}{Error increase $\downarrow$ (vs.\ $t_s/T{=}1$)} \\
\cmidrule(lr){2-5}
FWI (CurveFault)  & $0.3\%$ & $0.5\%$ & $1.9\%$  & $68.7\%$ \\
FWI (Style)       & $1.0\%$ & $1.0\%$ & $0.7\%$  & $44.6\%$ \\
DA (Lorenz-63)    & $0.5\%$ & $1.4\%$ & $83.6\%$ & -- \\
DA (Kolmogorov)   & $0.7\%$ & $2.2\%$ & $149.3\%$ & -- \\
TO (In-dist.)     & $1.3\%$ & $1.3\%$ & $2.9\%$  & -- \\
TO (Out-of-dist.) & $1.0\%$ & $1.6\%$ & $5.4\%$  & -- \\
\bottomrule
\end{tabular}
\end{minipage}
\caption{\textbf{At equal correction budget, concentrating updates late is better.} Each point is a pair of configurations with identical budget $N\cdot t_s/T$ on the same benchmark; the horizontal axis is the error of the less-concentrated one and the vertical axis that of the more-concentrated one, so points below the diagonal favor concentration. Filled markers are pairs with both $t_s/T$ values above the task-dependent limit (Table~\ref{tab:window}); open gray markers involve a value below the limit and contain all but one of the remaining exceptions.}
\label{fig:matched_scatter}
\end{figure}

\textbf{Effect of selective correction start time ($t_s$).}
A smaller $t_s/T$ substantially reduces runtime with little loss when $N$ is large enough to enforce the constraints.
Table~\ref{tab:window} quantifies this at $N{=}20$: the correction window can be
shortened to $t_s/T{=}0.10$ (FWI, TO) or $0.20$ (DA) at an accuracy cost of at
most $5.4\%$, while using only $10$--$26\%$ of the full-trajectory runtime.
Shrinking the window further breaks down: the accuracy cost jumps to
$45$--$149\%$ for a runtime saving of at most a further $10\%$. \rev{We call the smallest swept $t_s/T$ before this jump the \emph{task-dependent window limit} ($0.10$ for FWI and TO, $0.20$ for DA).} The limit is
wider for the chaotic dynamics of DA, where corrections must act before the
coarse structure of the trajectory has been established.

\textbf{Performance--efficiency tradeoffs.}
\rev{We compare configurations at a matched \emph{correction budget} $C=N\cdot t_s/T$ (inner updates per trajectory, divided by $T$). Since the $T$ denoising evaluations are fixed and each inner update has a near-constant cost, runtime is affine in $C$ ($R^2\ge0.997$ on every benchmark; Appendix~\ref{app:cost}), so equal $C$ means equal runtime. At matched $C$,} concentrating updates in later, lower-noise stages outperforms uniform allocation in almost all comparisons ($89$ out of $90$) above the limit, with a median error reduction of $10$--$35\%$ (Figure~\ref{fig:matched_scatter}). The single-update configuration $(1,\,1.0)$, the DPS-style operating point, is dominated on all six benchmarks: e.g., $(10,\,0.1)$ on FWI (CurveFault) attains $3.1\times$ lower RMSE in less runtime. Overall, the high-accuracy end of the Pareto frontier is occupied by $N\!\in\![10,20]$ with $t_s/T$ near the task-dependent limit.

\textbf{Effect of PDE penalty coefficients ($\lambda$).}
Figures~\ref{figure_da_sensitivity}, \ref{figure_lorenz_lambda01}, and \ref{figure_topo_sensitivity} illustrate that an appropriate $\lambda$ achieves the best trade-off: small $\lambda$ fails to enforce physical constraints, missing fine details (DA) or violating the physics (TO), while large $\lambda$ destabilizes the solution or over-constrains the original objective. Figure~\ref{fig:sensi}
further shows that the PDE penalty becomes effective only when combined with multiple inner updates.

\subsection{Theory--Empirical Verification}
\label{sec:theory_emp}
\vspace{-1mm}
\begin{wrapfigure}{r}{0.58\textwidth}
  \vspace{-5mm}
  \centering
  \includegraphics[width=0.288\textwidth]{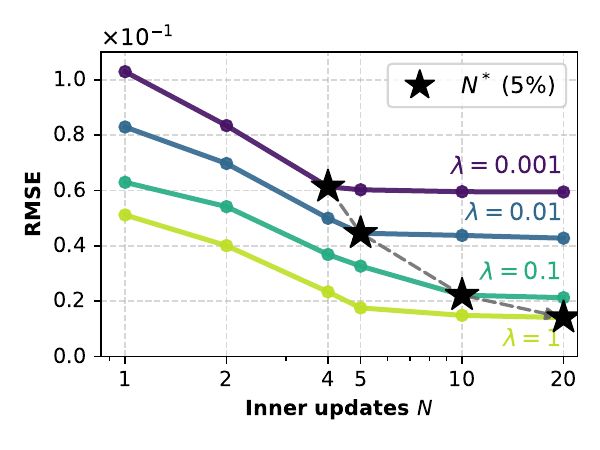}\hspace{0.000\textwidth}%
  \includegraphics[width=0.288\textwidth]{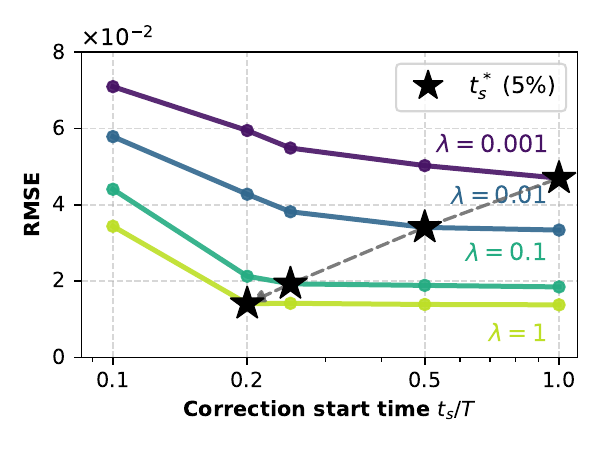}
  \vspace{-5mm}
  \caption{\textbf{Penalty-coupled \rev{trends}.} Stars mark $N^*(\lambda)$ and \rev{$t_s^*(\lambda)$}: the smallest $N$ (resp.\ $t_s/T$) at which RMSE enters within $5\%$ of the curve minimum. \textbf{Left:} $N^*$ increases with $\lambda$ \rev{(an empirical observation; Remark~\ref{rem:N})}. \textbf{Right:} \rev{$t_s^*/T$} shrinks with $\lambda$, consistent with \rev{the direction indicated by} Corollary~\ref{cor:lambda}. \rev{On this benchmark,} stronger physical enforcement requires more, but later-confined, correction effort.}
  \label{fig:cor_verify}
  \vspace{-4mm}
\end{wrapfigure}
Our empirical findings are consistent with the three expectations of Section~\ref{sec:theory}.
\textbf{(i)~Late-stage decay of the bias.}
\rev{On Lorenz-63 (Figure~\ref{fig:grad_align}), the gradient the algorithm uses, $\nabla\Phi(\hat{x}_0)$, and the estimated posterior-averaged gradient $\nabla\Psi_t(\hat{x}_0)$ are nearly orthogonal in the high-noise stage ($t/T\gtrsim0.8$) and become almost parallel in the low-noise stage, while the bias between them shrinks by orders of magnitude over the same range. The cosine is positive for $t/T\lesssim0.8$, which supports reading $-\nabla\Phi(\hat{x}_0)$ as a local descent direction of $\Psi_t$ (Corollary~\ref{cor:descent}) not only inside the DA window limit of Table~\ref{tab:window} ($t_s/T=0.2$) but well beyond it, whereas the direction is accurate only late. The value-level proxy $\widehat{V}(t)$ on FWI decays monotonically from the early to the late stage on both CurveFault and Style (Figure~\ref{fig:jensen_verify_fwi}, Appendix~\ref{app:emp_proxy}), consistent with the noise scaling of Propositions~\ref{prop:bias} and~\ref{prop:grad}.}
\textbf{(ii)~Concentrated updates outperform uniform.}
\rev{At matched budget $C$, concentrating updates late lowers the error in $89$ of $90$ comparisons above the window limit, and the DPS-style point $(N,\,t_s/T)=(1,\,1.0)$, one update at every timestep, is dominated on all six benchmarks (Figure~\ref{fig:matched_scatter}), consistent with the late-stage decay of the bias. Table~\ref{tab:window} qualifies this: at $N=20$, extending the window back to $t_s/T=1$ never increases the error, so early corrections are inefficient rather than harmful.}
\textbf{(iii)~Penalty-coupled regime.}
On Kolmogorov flow (Figure~\ref{fig:cor_verify}), \rev{we read off two thresholds for each $\lambda$: the smallest $N$ at fixed $t_s/T$, and the smallest $t_s/T$ at fixed $N$, whose RMSE is within $\tau=5\%$ of the curve minimum ($N^*(\lambda)$ and $t_s^*(\lambda)$, Appendix~\ref{app:operational_verify}). As $\lambda$ increases, $t_s^*(\lambda)$ shrinks, consistent with the direction indicated by Corollary~\ref{cor:lambda}, while $N^*(\lambda)$ grows, which we report as an empirical observation (Remark~\ref{rem:N}).}

\vspace{-2mm}
\section{Conclusion}
\vspace{-2mm}
We present a design-space analysis of plug-and-play diffusion for PDE-constrained inverse problems across full-waveform inversion, data assimilation, and topology optimization. Sufficient inner updates concentrated in later, low-noise stages substantially reduce runtime without sacrificing accuracy or physical consistency, and an appropriate PDE penalty recovers fine-scale detail without destabilizing the objective. A Jensen-gap analysis explains these trends \rev{qualitatively}, with the \rev{late-stage decay of the bias and the narrowing of the correction window at larger $\lambda$, while the larger number of inner updates at larger $\lambda$ is an empirical observation.}

\bibliography{example_paper}
\bibliographystyle{tmlr}

\newpage
\appendix

\section{\rev{Proofs and Details of the Theoretical Analysis}}
\label{app:theory}
 
We derive Eq.~\eqref{eq:bias} (the second-order Jensen-gap expansion), Eq.~\eqref{eq:bias_bound} (the bound under the DDPM noise schedule), and characterize the PDE-specific Hessian structure of Eq.~\eqref{eq:hessian_pde}. \rev{We then prove Proposition~\ref{prop:grad} and Corollary~\ref{cor:descent} (Appendix~\ref{app:grad_bias}) and give the details of the empirical checks in \S\ref{sec:theory_emp} (Appendices~\ref{app:emp_proxy} and~\ref{app:operational_verify}).}
 
\subsection{Step 1: Taylor expansion of the conditional expectation}
\label{app:taylor}
 
Let $\delta := x_0 - \hat{x}_0(x_t)$ denote the deviation
of the clean sample from the Tweedie estimate.
\rev{Throughout this appendix we assume an exact denoiser (Assumption~\ref{asm:smooth}(iii)), so that by Tweedie's formula} $\hat{x}_0(x_t) =
\mathbb{E}[x_0\mid x_t]$ \rev{and}
$\mathbb{E}[\delta\mid x_t] = 0$.
 
A second-order Taylor expansion of $\Phi$ around
$\hat{x}_0(x_t)$ gives, for $x_0$ in a neighborhood of
$\hat{x}_0$:
\begin{equation}
  \label{eq:taylor}
  \Phi(x_0)
  \;=\;
  \Phi(\hat{x}_0)
  + \nabla\Phi(\hat{x}_0)^\top \delta
  + \tfrac{1}{2}\,\delta^\top H_\Phi(\hat{x}_0)\,\delta
  + r(\delta),
  \qquad |r(\delta)| \le \tfrac{L_H}{6}\,\|\delta\|^3,
\end{equation}
\rev{where the bound on the integral-form remainder $r$ uses that $H_\Phi$ is $L_H$-Lipschitz on the convex region $\mathcal{K}$ containing the segment from $\hat{x}_0$ to $x_0$ (Assumption~\ref{asm:smooth}(i)).}
Taking the conditional expectation over $x_0\mid x_t$ and
using $\mathbb{E}[\delta\mid x_t] = 0$:
\begin{align}
  \mathbb{E}[\Phi(x_0)\mid x_t]
  &\;=\;
  \Phi(\hat{x}_0)
  + \nabla\Phi(\hat{x}_0)^\top\!
    \underbrace{\mathbb{E}[\delta\mid x_t]}_{=\,0}
  + \tfrac{1}{2}\,
    \mathbb{E}\!\left[\delta^\top H_\Phi(\hat{x}_0)\,\delta
                \,\bigm|\, x_t\right]
    + \mathbb{E}[r(\delta)\mid x_t]
  \notag\\
  &\;=\;
  \Phi(\hat{x}_0)
  + \tfrac{1}{2}\,
    \mathrm{tr}\!\bigl(H_\Phi(\hat{x}_0)\,\Sigma_t\bigr)
  + R_t,
\end{align}
where in the last line we used the matrix identity
$\mathbb{E}[\delta^\top A\,\delta\mid x_t]
= \mathrm{tr}(A\,\Sigma_t)$ for symmetric $A$ (with
$\Sigma_t = \mathbb{E}[\delta\delta^\top\mid x_t]$), and
$R_t := \mathbb{E}[r(\delta)\mid x_t]$ satisfies
$|R_t| \le \tfrac{L_H}{6}\,\mathbb{E}[\|\delta\|^3\mid x_t]$, which is finite by the third-moment condition of Assumption~\ref{asm:smooth}(i).
When the posterior has sub-Gaussian tails at scale $\sigma_t$,
$R_t = \mathcal{O}(\sigma_t^3)$, higher order than the retained
$\mathcal{O}(\sigma_t^2)$ term.
Rearranging gives Eq.~\eqref{eq:bias}.
 
\subsection{Step 2: Bounding $\Sigma_t$ under the DDPM schedule}
\label{app:cov_bound}
 
\begin{lemma}
\label{lem:cov}
Under the DDPM forward process
$x_t = \sqrt{\bar\alpha_t}\,x_0
+ \sqrt{1-\bar\alpha_t}\,\epsilon$ with
$\epsilon\sim\mathcal{N}(0,I)$, if the marginal $p_t$ is
log-concave, then the posterior covariance
satisfies
\begin{equation}
  \Sigma_t
  \;=\;
  \mathrm{Cov}(x_0\mid x_t)
  \;\preceq\;
  \sigma_t^2 I,
  \qquad
  \sigma_t^2 := \frac{1-\bar\alpha_t}{\bar\alpha_t}.
\end{equation}
\end{lemma}
 
\begin{proof}
The second-order Tweedie moment
identity~\citep{tweedie} gives
\begin{equation}
  \Sigma_t
  \;=\;
  \frac{1-\bar\alpha_t}{\bar\alpha_t}\!
  \left(
    I + \rev{(1-\bar\alpha_t)}\,
    \nabla^2_{x_t}\!\log p_t(x_t)
  \right).
\end{equation}
The marginal density $p_t$ is the convolution of $p_0$
with a Gaussian of variance $1-\bar\alpha_t$, namely
$p_t(x_t) = \int p_0(x_0)\,\mathcal{N}(x_t;
\sqrt{\bar\alpha_t}\,x_0, (1-\bar\alpha_t)I)\,dx_0$.
Log-concavity of $p_t$ gives
$\nabla^2_{x_t}\!\log p_t \preceq 0$, and substituting into
the identity above yields
$\Sigma_t \preceq \sigma_t^2 I$.
\end{proof}
\noindent
Gaussian smoothing favors log-concavity of $p_t$ at high noise
levels, where the convolution dominates the prior curvature;
Assumption~\ref{asm:smooth}(ii) posits the resulting covariance
bound directly across all timesteps.
 
Combining Lemma~\ref{lem:cov} with
Assumption~\ref{asm:smooth}(i):
\begin{align}
  \tfrac{1}{2}\,\bigl|
    \mathrm{tr}\!\bigl(H_\Phi(\hat{x}_0)\,\Sigma_t\bigr)
  \bigr|
  &\;\leq\;
  \tfrac{1}{2}\,
    \|H_\Phi(\hat{x}_0)\|_F\,\rev{\|\Sigma_t\|_F}
  \notag \;\leq\;
  \tfrac{1}{2}\,M_\Phi\cdot \sqrt{d}\,\sigma_t^2,
\end{align}
where the first inequality is Cauchy--Schwarz on the
Frobenius inner product and
\rev{$\|\Sigma_t\|_F\leq \sqrt{d}\,\sigma_t^2$ follows from
$0 \preceq \Sigma_t \preceq \sigma_t^2 I$, since every eigenvalue of $\Sigma_t$ lies in $[0,\sigma_t^2]$.}
This establishes Eq.~\eqref{eq:bias_bound}.
The bound is monotonically increasing in~$t$ since
$\bar\alpha_t$ is strictly decreasing along the DDPM
schedule, so $\sigma_t^2 = (1-\bar\alpha_t)/\bar\alpha_t$
is strictly increasing.
 
\subsection{Step 3: PDE-specific Hessian structure}
\label{app:hessian}
 
We characterize the curvature bound $M_\Phi$ for each
task in Section~\ref{Formulation} and derive
Eq.~\eqref{eq:hessian_pde}.
 
\paragraph{DA and TO (explicit penalty term).}
The objectives in DA and TO contain an explicit penalty
$\lambda\|\mathcal{C}(x)\|^2$.
Using the chain rule, the Hessian of this term is
\begin{equation}
  \label{eq:hessian_explicit}
  \nabla^2\!\bigl[\lambda\|\mathcal{C}(x)\|^2\bigr]
  \;=\;
  2\lambda\!\left(
    J_\mathcal{C}(x)^\top J_\mathcal{C}(x)
    + \sum_i \mathcal{C}_i(x)\,H_{\mathcal{C}_i}(x)
  \right),
\end{equation}
where $J_\mathcal{C}(x)\in\mathbb{R}^{m\times d}$ is the Jacobian of $\mathcal{C}$ and $H_{\mathcal{C}_i}(x)\in\mathbb{R}^{d\times d}$ is the
Hessian of the $i$-th component $\mathcal{C}_i$.
The first (Gauss--Newton) term is always positive semi-definite.
The second term is non-negligible whenever $\mathcal{C}$ is nonlinear, and the iterate is away from the constraint manifold $\{\mathcal{C}(x) = 0\}$, i.e., when the residuals $\mathcal{C}_i(x)$ are not zero.
For the nonlinear physics in Section~\ref{Formulation} (Lorenz-63, Navier--Stokes, elasticity), both terms contribute to $H_\Phi$, giving the decomposition in Eq.~\eqref{eq:hessian_pde}: $H_\Phi = H_{\mathcal{L}_{\mathrm{data}}} + 2\lambda\!\left(J_\mathcal{C}^\top J_\mathcal{C} + \sum_i\mathcal{C}_i H_{\mathcal{C}_i}\right)$.
 
\paragraph{FWI (implicit PDE constraint).}
The FWI objective $\Phi(v) = \tfrac{1}{2}\sum_r\!\int\! \|u(\cdot;v) - u_{\mathrm{obs}}\|^2\,dt$ has no explicit penalty term, but the wavefield $u(\cdot;v)$ depends on the velocity model $v$ implicitly through the wave equation $\mathcal{C}(v,u) = 0$.
Differentiating $\Phi$ twice via the adjoint method yields
\begin{equation}
  H_\Phi
  \;=\;
  J_u(v)^\top J_u(v)
  + \sum_r\!\int\!(u - u_{\mathrm{obs}})^\top\,
    \nabla^2_v u\,\,dt,
\end{equation}
where $J_u(v) = \partial u/\partial v$ is the Jacobian of the PDE-solution map.
The second-order term involves the second derivatives of the wave-equation solution map with respect to $v$ and is non-negligible whenever $u\neq u_{\mathrm{obs}}$ (i.e., away from the optimum), so the curvature can substantially exceed the Gauss--Newton term $\|J_u^\top J_u\|_F$ in this regime.
 
\paragraph{Summary.}
In all three tasks, $\|H_\Phi\|_F$ contains both a positive semi-definite term ($J^\top J$) and a second-order residual term that is non-negligible away from the optimum.
The latter is absent in linear inverse problems with $\Phi = \tfrac{1}{2}\|\mathcal{A}x - y\|^2$, where $H_\Phi = \mathcal{A}^\top\mathcal{A}$ contains only the Gauss--Newton term.
Hence the PDE term can increase the curvature bound $M_\Phi$ in Eq.~\eqref{eq:bias_bound}, and with it the Jensen-gap bound, relative to a purely data-fidelity objective.

\begin{revblock}
\subsection{Step 4: Gradient-level bias (Proposition~\ref{prop:grad} and Corollary~\ref{cor:descent})}
\label{app:grad_bias}

\paragraph{Proof of Proposition~\ref{prop:grad}.}
Fix $x_t$ and $x\in\mathcal{K}$. For every $\delta$ in the support of the posterior residual, the segment $\{x+s\delta: s\in[0,1]\}$ lies in the convex set $\mathcal{K}$, so
\begin{equation}
  \nabla\Phi(x+\delta)
  = \nabla\Phi(x) + H_\Phi(x)\,\delta + r(\delta),
  \qquad
  r(\delta) := \int_0^1 \bigl(H_\Phi(x+s\delta)-H_\Phi(x)\bigr)\delta\,ds ,
\end{equation}
and the $L_H$-Lipschitz property of $H_\Phi$ on $\mathcal{K}$ gives $\|r(\delta)\| \le \int_0^1 L_H\, s\,\|\delta\|^2\,ds = \tfrac{L_H}{2}\|\delta\|^2$.
Taking the conditional expectation and using $\nabla\Psi_t(x) = \mathbb{E}[\nabla\Phi(x+\delta)\mid x_t]$ (the law of $\delta$ does not depend on $x$),
\begin{equation}
  \nabla\Psi_t(x)-\nabla\Phi(x)
  = H_\Phi(x)\,\mathbb{E}[\delta\mid x_t] + \mathbb{E}[r(\delta)\mid x_t].
\end{equation}
Under Assumption~\ref{asm:smooth}(iii), $\mathbb{E}[\delta\mid x_t]=0$, and hence
$\|\nabla\Psi_t(x)-\nabla\Phi(x)\| \le \tfrac{L_H}{2}\,\mathbb{E}[\|\delta\|^2\mid x_t] = \tfrac{L_H}{2}\,\mathrm{tr}(\Sigma_t)$.
Finally, $\mathrm{tr}(\Sigma_t)\le d\,\sigma_t^2$ by Assumption~\ref{asm:smooth}(ii). \hfill$\square$

\paragraph{Learned denoiser.}
If $\hat{x}_0(x_t)\neq\mathbb{E}[x_0\mid x_t]$, let $e := \mathbb{E}[x_0\mid x_t]-\hat{x}_0(x_t)$. Then $\mathbb{E}[\delta\mid x_t]=e$ and $\mathbb{E}[\|\delta\|^2\mid x_t] = \mathrm{tr}(\Sigma_t)+\|e\|^2$, so the same argument gives
$\|\nabla\Psi_t(x)-\nabla\Phi(x)\| \le \|H_\Phi(x)\,e\| + \tfrac{L_H}{2}\bigl(\mathrm{tr}(\Sigma_t)+\|e\|^2\bigr)$.

\paragraph{Proof of Corollary~\ref{cor:descent}.}
Write $g=\nabla\Phi(x)$ and $h=\nabla\Psi_t(x)$, so that $\|g-h\|\le\beta_t$. Then
$\langle g,h\rangle = \|g\|^2 + \langle h-g, g\rangle \ge \|g\|^2 - \beta_t\|g\| = \|g\|(\|g\|-\beta_t)$,
which is positive when $\beta_t<\|g\|$. In that case $\langle \nabla\Psi_t(x), -g\rangle<0$, so $-g$ is a descent direction of $\Psi_t$ at $x$. Expanding around $h$ instead gives the symmetric sufficient condition $\beta_t<\|h\|$. \hfill$\square$

\paragraph{Two qualifications.}
For the polynomial residuals of Lorenz-63 and Navier--Stokes, $L_P$ is finite only on bounded sets, so Proposition~\ref{prop:grad} and Corollary~\ref{cor:descent} hold on a bounded region containing the segment between $x$ and $x+\delta$. Along the inner loop, a descent step at the iterate $x^{(n)}$ requires $\beta_t<\|\nabla\Phi(x^{(n)})\|$ and a sufficiently small step size; near a minimizer of $\Phi$ the condition fails because $\|\nabla\Phi\|\to0$. For the same reason, $\beta_t\to 0$ as $t\to 0$ does not by itself imply that the angle between $\nabla\Phi$ and $\nabla\Psi_t$ vanishes, since $\|\nabla\Phi\|$ may also become small; Figure~\ref{fig:grad_align} therefore reports, alongside the absolute bias, the cosine, whose sign is exactly the descent condition of Corollary~\ref{cor:descent}.

\paragraph{Measured quantity.}
Figure~\ref{fig:grad_align} estimates $\nabla\Psi_t(\hat{x}_0)$ by Monte Carlo, $\frac{1}{K}\sum_{k}\nabla\Phi(\hat{x}_0+\delta^{(k)})$ with $\delta^{(k)}=x_0^{(k)}-\hat{x}_0$ and $x_0^{(k)}$ drawn from the learned model conditioned on $x_t$ ($K=16$; Lorenz-63 with $\lambda=0.01$, eight reverse trajectories, $N=20$, $t_s/T=1$; the across-trajectory standard deviation of the cosine is at most $0.03$ at every $t$ except $t/T\approx0.7$, where it is $0.06$). Since the samples come from the learned rather than the exact posterior, the estimate is subject to the denoiser-error term of Remark~\ref{rem:scope} and to Monte Carlo error at small $K$. The Gaussian-smoothed objective $G_t(x) := \mathbb{E}_{\xi\sim\mathcal{N}(0,I)}[\Phi(x+\sigma_t\xi)]$ is a cheaper idealization that replaces the posterior by $\mathcal{N}(\hat{x}_0,\sigma_t^2 I)$: its residual has mean zero by construction, so the proof above applies to $G_t$ without Assumption~\ref{asm:smooth}(iii), with $\mathrm{tr}(\Sigma_t)$ replaced by $d\,\sigma_t^2$, provided that $H_\Phi$ is $L_H$-Lipschitz on the whole space; for the polynomial residuals this holds only on bounded sets, so $G_t$ serves as an idealization rather than as a bound. $G_t$ coincides with $\Psi_t$ only if the posterior residual is $\mathcal{N}(0,\sigma_t^2 I)$, which we do not assume.
\end{revblock}

\subsection{Empirical Jensen-gap proxy}
\label{app:emp_proxy}
\begin{figure}[t]
    \centering
    \includegraphics[width=0.4\textwidth]{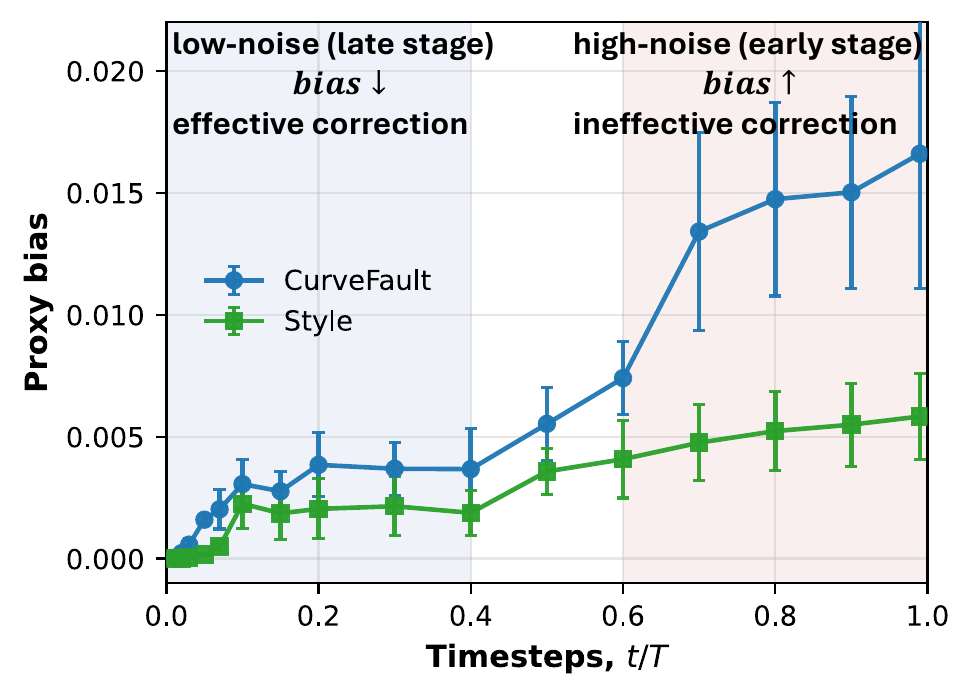}
    \vspace{-3mm}
    \caption{
    \textbf{Noise-scaling of the correction bias.} The proxy \rev{$\widehat{V}(t)$} is small in the low-noise (late) regime and large in the high-noise (early) regime. \rev{The proxy is a value-level quantity: it supports the noise scaling of the bounds, not their magnitude or the alignment of the gradient.}}
    \label{fig:jensen_verify_fwi}
\end{figure}
 
This appendix details the verification procedure briefly described in Section~\ref{sec:theory}.
We measure the variance of $\Phi$ across $K$ stochastic Tweedie samples
$\tilde{x}_0^{(k)} = \hat{x}_0(x_t) + \sigma_t\xi^{(k)}$, $\xi^{(k)}\sim\mathcal{N}(0, I)$, which satisfies
\begin{equation}
  \label{eq:emp_gap}
  \mathrm{Var}_{\xi\sim\mathcal{N}(0,I)}\bigl[\Phi(\hat{x}_0+\sigma_t\xi)\bigr]
  \;=\;
  \sigma_t^2\,\|\nabla\Phi(\hat{x}_0)\|^2
  + \mathcal{O}(\sigma_t^4).
\end{equation}
While this gradient-based quantity is distinct from the Hessian-based Jensen gap in Eq.~\eqref{eq:bias_bound}, its leading term carries the same factor $\sigma_t^2$ as the upper bound $\tfrac{M_\Phi\sqrt{d}}{2}\sigma_t^2$ on the second-order Jensen term, so the procedure probes the noise-scaling part of the theory without explicit Hessian computation. Direct Hessian-based estimation is left as future work. \rev{Eq.~\eqref{eq:emp_gap} is a statement about the Gaussian perturbation that we sample, not about the exact posterior $p(x_0\mid x_t)$: for a general posterior residual the expansion also contains a third-moment cross term of order $\sigma_t^3$, which vanishes here because the odd moments of a Gaussian are zero.}
 
\paragraph{Derivation of Eq.~\eqref{eq:emp_gap}.}
Starting from the Taylor expansion in
Eq.~\eqref{eq:taylor}:
\begin{equation}
  \Phi(\hat{x}_0+\delta)
  \;=\;
  \Phi(\hat{x}_0)
  + \nabla\Phi(\hat{x}_0)^\top \delta
  + \tfrac{1}{2}\,\delta^\top H_\Phi(\hat{x}_0)\,\delta
  + \mathcal{O}(\|\delta\|^3),
\end{equation}
where now $\delta = \sigma_t\xi$ with $\xi\sim\mathcal{N}(0,I)$.
Computing the variance over $\xi$ and using
$\mathbb{E}[\delta] = 0$,
$\mathbb{E}[\delta\delta^\top] = \sigma_t^2 I$, the vanishing of the odd Gaussian moments (which removes the cross term between the linear and the quadratic part), and
$\mathbb{E}[\|\delta\|^4] = \mathcal{O}(\sigma_t^4)$:
\begin{align}
  \mathrm{Var}_\xi[\Phi(\hat{x}_0+\delta)]
  &\;=\;
  \mathbb{E}\!\left[
    \bigl(\Phi(\hat{x}_0+\delta) - \mathbb{E}[\Phi(\hat{x}_0+\delta)]\bigr)^2\right]
  \notag\\
  &\;=\;
  \nabla\Phi(\hat{x}_0)^\top
  \mathbb{E}[\delta\delta^\top]\,
  \nabla\Phi(\hat{x}_0)
  + \mathcal{O}(\sigma_t^4)
  \notag\\
  &\;=\;
  \sigma_t^2\,\|\nabla\Phi(\hat{x}_0)\|^2
  + \mathcal{O}(\sigma_t^4).
\end{align}
This establishes Eq.~\eqref{eq:emp_gap}. \rev{For the exact posterior residual $\delta = x_0-\hat{x}_0$ the same steps give $\nabla\Phi(\hat{x}_0)^\top\Sigma_t\,\nabla\Phi(\hat{x}_0)$ plus the cross term $\mathbb{E}[(\nabla\Phi(\hat{x}_0)^\top\delta)(\delta^\top H_\Phi(\hat{x}_0)\delta)\mid x_t]$, which is $\mathcal{O}(\sigma_t^3)$ in general and vanishes for symmetric residuals; we therefore state and use the proxy for the Gaussian perturbation only.}
\rev{The $\mathcal{O}(\sigma_t^4)$ term cannot be dropped: at a stationary point of $\Phi$ the leading term vanishes while the variance does not (for $\Phi(x)=\|x\|^2$ at $\hat{x}_0=0$ the variance is $2d\sigma_t^4$). Away from such points, the upper bound $\tfrac{M_\Phi \sqrt{d}}{2}\sigma_t^2$ on the second-order Jensen term (Eq.~\eqref{eq:bias_bound}) and the leading term of the Gaussian variance share the same $\sigma_t^2$ dependence. The empirical variance is therefore a diagnostic of the $\sigma_t^2$-scaling of the Jensen-gap bound, not of its magnitude, and it is only indicative where $\|\nabla\Phi(\hat{x}_0)\|$ is not small.}

\paragraph{Verification procedure.}
The proxy in Eq.~\eqref{eq:emp_gap} can be measured by a single forward-only reverse-diffusion trajectory. We approximate the (intractable) posterior $p(x_0\mid x_t)$ by the Gaussian
$\mathcal{N}(\hat{x}_0(x_t),\,\sigma_t^2 I)$ around the Tweedie estimate, which is consistent with the $\Sigma_t \preceq \sigma_t^2 I$ bound used throughout this section.
Given a pretrained $\epsilon_\theta$, an objective $\Phi$, and a sample count $K$: (i)~run a single reverse-diffusion trajectory from $x_T\!\sim\!\mathcal{N}(0, I)$ down to $x_0$ via DDIM steps; (ii)~at each timestep~$t$, sample $K$ Gaussian Tweedie samples $\tilde{x}_0^{(k)}\!=\! \hat{x}_0(x_t) + \sigma_t\,\xi^{(k)}$ with $\xi^{(k)}\!\sim\! \mathcal{N}(0, I)$, and record the empirical variance $\widehat{V}(t)\!=\!\mathrm{Var}_k\bigl[ \Phi(\tilde{x}_0^{(k)})\bigr]$.
By Eq.~\eqref{eq:emp_gap}, $\widehat{V}(t)$ is an empirical estimate of
$\sigma_t^2\|\nabla\Phi(\hat{x}_0)\|^2 + \mathcal{O}(\sigma_t^4)$, which scales as $\sigma_t^2$ to leading order when $\|\nabla\Phi(\hat{x}_0)\|$ is bounded away from zero.
The trajectory requires $T$ reverse-diffusion steps and $KT$ additional forward evaluations of $\Phi$, with no backward passes through the PDE solver.
The output is the timestep-resolved variance profile $\{\widehat{V}(t)\}_{t=1}^{T}$, which we directly plot against the theoretical $\sigma_t^2$ scaling and the grid-search optimal $t_s/T$ in Figure~\ref{fig:jensen_verify_fwi}. We do not extract specific design parameters (\rev{$t_\varepsilon$, $t_s^*$,} or $N^*$) from $\widehat{V}(t)$, as such extraction would require choosing an additional tolerance threshold; the procedure serves as a visual diagnostic of the noise-scaling profile, not as an adaptive scheduling algorithm. 

\paragraph{Dataset-level scale of the proxy bias.}
Figure~\ref{fig:jensen_verify_fwi} shows the proxy bias on CurveFault and Style under an identical noise schedule and sample count $K$. Both curves exhibit the same qualitative profile---low bias at late stages, high bias at early stages---supporting the dataset-agnostic nature of the regime separation. The absolute magnitudes differ (CurveFault $>$ Style); since the noise-schedule factor is identical across datasets, this scale difference reflects the dataset-dependent factor $\|\nabla\Phi(\hat{x}_0)\|^2$ in Eq.~\eqref{eq:emp_gap}. CurveFault contains sharper geological discontinuities and stronger heterogeneity than the smoother Style velocity fields, which plausibly gives larger gradients of the wave-equation misfit; \rev{the proxy does not measure $M_\Phi$, so we do not infer an ordering of the curvature constants from it.}
 
\subsection{\rev{Operational definitions for Figure~\ref{fig:cor_verify}}}
\label{app:operational_verify}
 
\rev{To measure the dependence} of the optimal operating point on $\lambda$ (Figure~\ref{fig:cor_verify}), we adopt the following operational definitions. For each $\lambda$, we sweep $N$ at fixed $t_s/T$ and record the minimum RMSE; we then define
\begin{equation}
\label{eq:nstar_op}
N^*(\lambda) \;=\; \min\bigl\{\,N \,:\,
\mathrm{RMSE}(N;\lambda) \leq (1+\tau)\,\min_{N'} \mathrm{RMSE}(N';\lambda)\bigr\},
\end{equation}
and analogously for \rev{$t_s^*(\lambda)$}, with tolerance $\tau\!=\!5\%$ used in the main text. The $5\%$ choice provides a conservative ``operationally near-optimal'' configuration: it filters out residual sampling noise while remaining sensitive enough to expose \rev{monotonic} trends. We confirmed that the qualitative trends ($N^*\!\uparrow,\ \rev{t_s^*}\!\downarrow$ with $\lambda$) are preserved for $\tau\!\in\!\{3\%, 5\%, 10\%\}$, indicating that \rev{the trends are} not an artifact of the threshold choice. 

\section{Extended Related Works}
\subsection{Diffusion-based Inverse Solvers}
\label{diff_inv_solver}
The goal of solving an inverse problem is to determine the optimal solution $x\in \mathbb{R}^n$ from observed measurements or constraints $y \in \mathbb{R}^m$, where the relation is modeled as $y = \mathcal{A}(x) + n$. Here, $\mathcal{A} : \mathbb{R}^n \rightarrow \mathbb{R}^m$ represents the forward mapping from $x$ to $y$, and $n \in \mathbb{R}^m$ denotes additive noise. 
These inverse problems are typically ill-posed, where multiple possible solutions $x$ exist for a measurement $y$. 
Here, for simplicity, we assume $y$ is explicitly represented as a function of $x$, though the formulation can be extended to include a more general constraint, $\mathcal{L}(x;y) = 0$, which is compatible with our PDE-constrained inverse problems. 
Several types of inverse solvers based on diffusion models have been proposed \citep{diff_survey, inversebench}. These methods can be unified under the formulation of equations \eqref{eq:optimization} and \eqref{eq:backsample}, particularly when the objective function is implicitly defined.

\textbf{Guidance-based methods.}
Recall from the equation \eqref{eq:reverse_sde},
\begin{equation}
\label{reverse}
dx_t = \Bigr[ -\frac{\beta_t}{2} x_t - \beta_t \nabla_{x_t} \log p_t(x_t ) \Bigl] dt + \sqrt{\beta_t} d\bar{w},      %
\end{equation}
For the inverse problem, we aim to sample the solution $x$ from the posterior distribution $x \sim p(x|y)$. With diffusion models, the score function $\nabla_{x_t} \log p_t (x_t)$ should be replaced by posterior score $\nabla_{x_t} \log p_t(x_t |y)$ \citep{mcg, dps, pseudo_inverse},
\begin{equation}
\label{reverse_inverse}
dx_t = \Bigr[ -\frac{\beta_t}{2} x_t - \beta_t \nabla_{x_t} \log p_t(x_t | y ) \Bigl] dt + \sqrt{\beta_t} d\bar{w}.
\end{equation}
From Bayes' rule, the posterior can be decomposed as $p(x|y) \propto p(x) p(y|x)$, and the posterior score can be computed by
\begin{equation}
\label{bayes}
\nabla_{x_t} \log p_t( x_t | y) = \nabla_{x_t} \log p_t(x_t) + \nabla_{x_t} \log p_t(y | x_t ), 
\end{equation}
where it is required to compute both the prior term $\nabla_{x_t} \log p_t(x_t)$, and the likelihood term $\nabla_{x_t} \log p_t(y|x_t)$. 
While the score function $\nabla_{x_t} \log p_t(x_t)$ can be obtained from pre-trained score networks $s_\theta(x_t, t)$, the likelihood term $\nabla_{x_t} \log p_t(y|x_t)$ is usually intractable. 
The likelihood $p_t(y|x_t)$ involves the intractable integral:
\begin{align}
p_t(y|x_t) = \int p(y|x_0)\, p(x_0 | x_t)\, dx_0 \notag = \mathbb{E}_{x_0 \sim p(x_0 | x_t)}[p(y|x_0)] \approx p(y|\hat{x}_t)
\end{align}
where $\hat{x}_0(x_t):= \mathbb{E}[x_0 | x_t] = \mathbb{E}_{x_0 \sim p(x_0 | x_t)} [x_0]$. For notational simplicity, we write $\hat{x}_0(x_t)= \hat{x}_t$. The denoised estimate $\hat{x}_t$ can be estimated by Tweedie's formula \citep{tweedie}. 
\citep{dps} proposed diffusion posterior sampling (DPS), which employs a Gaussian approximation for the likelihood term. This results in a one-step gradient update:
\begin{equation}
\nabla_{x_t} \log p_t(y|x_t) \approx - \rho \nabla_{x_t} \| y - \mathcal{A}(\hat{x}_t) \|_2^2
\end{equation}
where $\rho$ is a step size. When the objective function $\mathcal{L}$ is defined, this approach generalizes to
\begin{equation}
x_{t-1} = \sqrt{\bar{\alpha}_{t-1}} (\hat{x}_t - \rho \nabla_{x_t} \mathcal{L}(\hat{x}_t)) + \sqrt{1-\bar{\alpha}_{t-1}} \hat{\epsilon}_t,
\end{equation}
which can be interpreted as a single gradient-based correction that enforces domain-specific constraints, followed by a reverse diffusion step to obtain $x_{t-1}$.

In \citep{diff_da4}, the author introduces DiffusionPDE, a framework that learns the joint distribution of coefficient functions and the solution function of PDEs. Their approach also exploits measurement alignment and inherent PDE constraints to guide the reconstruction of the complete field of functions obtained from sparse measurements. They apply DPS to compute the likelihood score as follows:
\begin{equation}
\nabla_{x_t} \log p(y|x_t) = - \zeta_{obs} \nabla_{x_t} \| y_{obs} - \mathcal{A} (\hat{x}_t) \|^2 - \zeta_{pde} \nabla_{x_t} \| \mathcal{C}(\hat{x}_t) \|^2,
\end{equation}
where $\| \mathcal{C}(\hat{x}_t) \|^2$ corresponds to PDE penalty terms. Notably, by setting $\zeta_{obs}\!=\!\rho$ and $\frac{\zeta_{pde}}{\zeta_{obs}}\!=\!\lambda_1$, this formulation becomes equivalent to the DPS baselines in our experiments. The key difference between DiffusionPDE and our DPS baseline lies in the choice of diffusion models: DiffusionPDE utilizes the EDM framework \citep{edm}, trained with denoising score matching to predict $x_0$ with a customized design noise schedule, whereas our DPS baseline is based on the DDPM framework \citep{ddpm}, trained to predict the noise.

Several variant methods differ in how they approximate the likelihood score $\nabla_{x_t} \log p_t(y | x_t)$.
\citep{diff_da3} proposed score-based data assimilation (SDA) and addressed the instability that arises when computing the likelihood score $\nabla_{x_t} \log p_t(y|x_t)$, especially when $\sigma_t$ is non-negligible. To mitigate this, they rescale the likelihood score with respect to $\| y - \mathcal{A}(\hat{x}_t) \|$ to stabilize the sampling process. They assume the observation process in under Gaussian $p(y|x) = \mathcal{N}(y|\mathcal{A}(x), \Sigma_y)$ and approximate the covariance of transition $p(x_0 |x_t)$ by $\frac{\sigma_t^2}{\mu_t^2} \Gamma$ where $\mu_t$ and $\sigma_t^2$ are mean and variance of perturbation kernel from $x_0$ to $x_t$, and $\Gamma$ that depends on the eignedecomposition of prior covariance $\Sigma_x$. 
Under this approximation, the likelihood score becomes:
\begin{equation}
\nabla_{x_t} \log p_t(y|x_t) \approx \nabla_{x_t} \log \mathcal{N} \left( y| \mathcal{A} (\hat{x}_t), \Sigma_y + \frac{\sigma_t^2}{\mu_t^2} \Gamma \right).
\end{equation}
To ensure stability during reverse-time SDE simulation with approximate scores, they adopt a predictor-corrector (PC) sampling scheme.
The predictor step uses the exponential integrator (EI) discretization:
\begin{equation}
x_{t-\Delta t} \leftarrow \frac{\mu_{t-\Delta t}}{\mu_t} x_t + \left( \frac{\mu_{t-\Delta t}}{\mu_t} - \frac{\sigma_{t-\Delta t}}{\sigma_t} \right) \sigma_t^2 s_{\phi} (x_t,t),
\end{equation}
which coincides with DDIM sampling when a variance-preserving SDE is used. The corrector step involves a few steps of Langevin Monte Carlo (LMC):
\begin{equation}
x_t \leftarrow x_t + \delta s_\phi (x_t,t) + \sqrt{2\delta} \epsilon,
\end{equation}
which refines the sample and prevents the accumulation of errors caused by score approximation. 

\textbf{Variational methods.}
\citep{reddiff} propose a variational approach by introducing a variational distribution $q \coloneqq \mathcal{N}(\mu, \sigma^2 I)$ to approximate the true posterior $p(x_0|y)$. This approximation is achieved by minimizing the Kullback-Leibler (KL) divergence $\mathcal{D}_{KL}$ between the two distributions:
\begin{equation}
\min_q \mathcal{D}_{KL} (q(x_0|y) \|p(x_0 | y)).
\end{equation}
Here, $\mathcal{D}_{KL} (q(x_0|y) \|p(x_0 | y))$ can be expanded as follows:
\begin{equation}
\begin{aligned}
\mathcal{D}_{KL}(q(x_0 | y) \| p(x_0 | y)) 
= -\mathbb{E}_{q(x_0|y)} [\log p(y|x_0 )] + \mathcal{D}_{KL}(q(x_0|y) \| p(x_0)) + \log p(y).
\end{aligned}
\end{equation}
The first term can be interpreted as a reconstruction loss, while the second term can be reformulated as a score-matching objective. This involves aligning the score function of the variational distribution with that of the true posterior denoisers at various timesteps:
\begin{equation}
\underset{\mu}{\min} \| y - \mathcal{A} (\mu) \|^2 + \mathbb{E}_{t, \epsilon} \left[ 2\omega(t) ( \sigma_v / \sigma_t )^2 \left\|\epsilon_\theta(x_t, t) - \epsilon \right\|^2 \right],
\end{equation}
where $x_t = \alpha_t \mu + \sigma_t \epsilon$, $\mu$ represents the mean of the variational distribution, $\sigma_v^2$ is the noise variance in the observation, and $\epsilon_\theta (x_t,t)$ denotes the score function of the diffusion model at timestep $t$. 

\textbf{Plug-and-play methods.}
\label{variable_splitting_methods}
Many inverse problems are formulated as optimization problems:
\begin{equation}
\label{optimization}
\min_x \mathcal{L}(x) + \lambda \mathcal{R}(x),
\end{equation}
where $\mathcal{L}$ is a data-fidelity and $\mathcal{R}$ is a regularization on $x$.
Variable splitting methods try to separate the data-fidelity and regularization. 
We draw inspiration from the classic variable splitting method, such as half quadratic splitting (HQS) and alternating direction method of multipliers (ADMM) \citep{hqs1, hqs2, hqs3, diffpir, hqs4}. This approach introduces an auxiliary variable $z$ in equation \eqref{optimization},
\begin{equation}
\label{vs_1}
\min_{x,z} \mathcal{L}(x) + \lambda \mathcal{R}(z), \quad \text{subject to} \quad z = x
\end{equation}
Then, the objective function to optimize can be reformulated as
\begin{equation}
\label{vs_2}
\mathcal{L}_\mu (x, z) = \mathcal{L}(x) + \lambda \mathcal{R}(z) + \frac{\mu}{2} \| z - x \|^2,
\end{equation}
where $\mu$ is a penalty coefficient. Equation \eqref{vs_2} can be solved by alternatively optimizing the following subproblems for $z$ and $x$, while keeping other variable fixed: 
\begin{align}
\label{prior}
x_{k+1} &= \underset{x}{\arg\min} \: \left[ \mathcal{L}(x) + \frac{\mu}{2} \| x - z_{k} \|^2 \right], \\
\label{likelihood}
z_{k+1} &= \underset{z}{\arg\min} \: \frac{1}{2(\sqrt{\lambda/\mu})^2} \| z - x_{k+1} \|^2 + \mathcal{R}(z).
\end{align}
This technique decouples the data-fidelity or likelihood term $\mathcal{L}(x)$ and the prior term $\mathcal{R}(x)$, separately. The regularization term $\mathcal{R}$ usually implemented by diffusion process:
\begin{align}
\label{hqs_2}
\hat{x}_t^* &= \underset{x}{\arg\min} \: \left[ \mathcal{L}(x) + \frac{\mu_t}{2} \| x - \hat{x}_t \|^2 \right], \\
\label{hqs_3}
x_{t-1} &= \sqrt{\bar{\alpha}_{t-1}} \hat{x}_t^* + \sqrt{1-\bar{\alpha}_{t-1}} \hat{\epsilon}_t
\end{align}
which has identical form with noticed in equation \eqref{eq:optimization} and \eqref{eq:backsample}, where $\hat{ x }_t = \frac{x_t - \sqrt{1 - \bar{\alpha}_t} \epsilon_\theta(x_t, t)}{\sqrt{\bar{\alpha}_t}}$ is denoised estimate of $x_t$ and $\hat{\epsilon}_t$ is a weighted sum of the deterministic $\epsilon_\theta(x_t,t)$ and stochastic $\epsilon \sim \mathcal{N}(0, I)$. \citep{diffpir} replace equation \eqref{hqs_2} using a first-order proximal operator method as follows:
\begin{equation}
\hat{x}_t^* = \hat{x}_t - \rho_t \left.\nabla_{x} \mathcal{L}(x)\right|_{x=\hat{x}_t},
\end{equation}
which can be interpreted as a single gradient descent step. Here, the weights of proximal term $\mu_t$ can be interpreted as the inverse of the step size of the optimization process $\rho_t = \frac{1}{\mu_t}$, controlling how strongly the solution stays near the previous denoised estimate $\hat{x}_t$ obtained from the previous reverse step. 
\citep{hqs4, daps, pnpdm} also adopt a variable splitting method to decouple the prior and likelihood steps. Its inference procedure includes: (1) reverse process to obtain denoised estimate $\hat{x}_0^{(t)}$, (2) multiple gradient updates for a likelihood step, and (3) perturbation with the forward diffusion process to the next noise level. While this approach is similar to ours, a key difference \rev{in DAPS and PnP-DM} lies in their use of the proximal loss term, $\| \hat{x}_0^{(j)} - \hat{x}_0 \|^2$, during the likelihood gradient update. This term encourages solutions near the previous denoised estimate. \rev{Without the noise that their sampling-based likelihood steps inject (e.g., Langevin dynamics), the update reads}
\begin{equation}
\hat{x}_0^{(j+1)} = \hat{x}_0^{(j)} - \alpha \nabla_{\hat{x}_0^{(j)}} \left[ \mathcal{L}(\hat{x}_0^{(j)};y) + \mu \| \hat{x}_0^{(j)} - \hat{x}_0 \|^2 \right],
\end{equation}
where $\hat{x}_0$ is denoised estimate of $x_t$ at time $t$, and $\alpha$ is the step size of the gradient updates. 
\rev{DCDP~\citep{hqs4} formulates the same proximal subproblem but, to avoid tuning $\mu$, solves it approximately with a fixed number of gradient steps on the data-fidelity term alone, initialized at the diffusion-purified estimate. Our correction step with $\mu=0$ follows this choice (Section~\ref{sec:design_choices}).}

\subsection{PDE Inverse Problems}
In recent years, machine learning has been emerging in solving inverse problems in scientific and engineering fields. 
Roughly speaking, its applications can be categorized into two main approaches. The first category is supervised end-to-end methods, which directly learn the inverse mapping from paired inputs and outputs \citep{fno, deeponet}.
These methods enable fast evaluations and rely solely on observational data without accessing the physical solvers. For these practical advantages, it has been widely used for inverse problems in seismic imaging \citep{no_seis1, no_seis2}, turbulence \citep{no_turbulence1, no_turbulence2}, multiphase flow \citep{no_multiphase}, and others \citep{no_inv3, mino, no_inv4, no_inv1, no_inv2, ipot}. 
However, due to operating in a supervised way, they typically require thousands of paired data generated by physics-based solvers in advance and are often limited in the zero-shot scenarios where the observation process differs from the training conditions. 
Additionally, since these methods do not explicitly enforce physical constraints during inference, they can produce unrealistic outputs that violate the underlying physics, resulting in physically inconsistent solutions.

The second category involves unsupervised (or semi-supervised) plug-and-play methods, which typically leverage deep generative models as learned priors \citep{image_prior, geo_prior, physical_prior1, physical_prior2, physical_prior3, physical_prior4}. 
Unlike supervised methods that require large amounts of paired data, these approaches learn the underlying distribution of plausible solutions in an unsupervised manner. Then, the pre-trained generative prior serves as a regularizer to generate plausible solutions when solving PDE-constrained optimization problems. 
By doing so, they allow for more flexible and data-efficient solutions to inverse problems, particularly in cases where collecting paired data is expensive. 

In recent years, diffusion models have demonstrated remarkable success in generative modeling, leading to the emergence of diffusion-based inverse solvers \citep{dps_song, pseudo_inverse, dps, reddiff, diffpir, pnpdm, daps, diff_survey}.
Due to their advance, diffusion-based inverse solvers have been emerging for inverse problems in scientific and engineering domains such as full waveform inversion \citep{diff_fwi1, diff_fwi2, diff_fwi3}, data assimilation \citep{diff_da1, diff_da2, diff_da3, diff_da4}, topology optimization \citep{beat_gan_topo, diff_topo1, pidm}, and general scientific domains \citep{inversebench}. 
While the methods offer flexibility and robustness in handling PDE-constrained inverse problems, their reliance on iterative solvers can lead to slower inference times than supervised end-to-end methods. Nevertheless, the combinations of learned priors and physical constraints hold great promise for addressing the limitations of pure data-driven approaches. We focus on leveraging promising generative models, such as diffusion models, and on improving the optimization process's efficiency to make this method practical. 

\begin{table}[htpb]
\caption{\textbf{Categorization of diffusion-based inverse-problem methods and the scope of our empirical study.}
We summarize whether each method (i) uses inner updates within a diffusion step (optimization or sampling), 
(ii) applies selective-timestep correction (skipping early reverse steps), and 
(iii) incorporates PDE residuals or penalties during inference.}
\centering
\small
\begin{tabular}{lccc}
\toprule
Method & Multiple inner updates & Selective timesteps & PDE residual / penalty \\
\midrule
Adam (w/o diffusion) & -- & -- & -- \\
\midrule
DPS \citep{dps} & \xmark & \xmark & \xmark \\
DiffPIR \citep{diffpir} & \xmark & \xmark & \xmark \\
RED-diff \citep{reddiff} & \xmark & \xmark & \xmark \\
DAPS \citep{daps} & \cmark & \xmark & \xmark \\
DreamSampler \citep{dreamsampler} & \cmark & \cmark & \xmark \\
\midrule
CoCoGen \citep{diff_da2} & \xmark & \xmark & \cmark \\
SDA \citep{diff_da3} & \xmark & \xmark & \xmark \\
DiffusionPDE \citep{diff_da4} & \xmark & \xmark & \cmark \\
FunDPS \citep{fundps} & \xmark & \xmark & \cmark \\
PIDM \citep{pidm} & \xmark & \xmark & During training \\
\midrule
\textbf{Our empirical study} & \cmark & \cmark & \cmark \\
\bottomrule
\end{tabular}
\label{table_features}
\end{table}

\section{Problem details}
\label{problem_details}

\subsection{Full Waveform Inversion}
\label{fwi_details}

\textbf{Problem setup.} Full-waveform inversion (FWI) aims to recover geophysical properties, such as the seismic velocity model $v$, by minimizing the discrepancy between observed seismic data $u_{\text{obs}}$ and simulated wavefields $u$. The problem is formulated:
\begin{equation}
\Phi(v;u_{obs}) = \frac{1}{2} \sum_{r=1}^{N_r} \int_{t_0}^{t_f} \| u(x_r, t) - u_{\text{obs}}(x_r, t) \|^2 \, dt,
\end{equation}
where the wavefield $u$ is governed by the wave equation,
\begin{equation}
\label{wave_eq}
\mathcal{C}(v,u) = \nabla^2u - \frac{1}{v^2} \frac{\partial^2 u}{\partial t^2} - s(x,t) = 0.
\end{equation}
Here, the observed data are sampled from the continuous wavefields $u(x,t)$ at specific receiver locations $x_r$ and time intervals $t\in[t_0,t_f]$, and the wave propagation through the medium is modeled by the acoustic wave equation, with $s(x,t)$ representing the source function. 

\textbf{Numerical setup for the wave equation.}
To compute the wavefield, we discretize the spatial domain $\Omega$ on a uniform grid with spacings $\Delta x$ and $\Delta z$. Let $(x_i,z_j)$ denote the grid points, where 
$x_i = i\Delta x$, $z_j = j \Delta z$, with $i$ and $j$ be the respective grid indices. The temporal domain is discretized with time step $\Delta t$ so that $t_k = k \Delta t$,
where $k$ is the time-step index. Consequently, the wavefield is represented as $u_{i,j}^k = u(x_i,z_j,t_k)$. 
The finite difference form of the wave equation is given by
\begin{equation}
\mathcal{C}(v,u) = \frac{u_{i,j}^{k+1} - 2 u_{i,j}^{k} + u_{i,j}^{k-1}}{\Delta t^2} - v_{i,j}^{2} \nabla^2 u_{i,j}^k - s_{i,j}^k = 0,
\end{equation}
where $v_{i,j}$ is the discretized velocity model, $s_{i,j}^k$ is the source term at grid point $(i,j)$ and time step $k$, and $\nabla^2 u_{i,j}^k$ denotes the discrete Laplacian:
\begin{equation}
\nabla^2 u_{i,j}^k = \frac{u_{i+1, j}^k - 2u_{i,j}^k + u_{i-1,j}^k}{\Delta x^2} + \frac{u_{i,j+1}^k - 2u_{i,j}^k + u_{i,j-1}^k}{\Delta z^2}.
\end{equation}

\textbf{Objective function.}
The simulated wavefields are sampled at discrete receiver locations $x_r \in \{x_1, x_2, ..., x_{N_r} \}$ and at discrete times $t \in \{t_0, t_1, ..., t_f \}$. 
We employed $l_2$ loss function for the objective function, which is expressed as:
\begin{equation}
\min_v \Phi(v;u) = \frac{1}{2} \sum_{r=1}^{N_r} \sum_{t_0}^{t_f}  \| u(x_r, t) - u_{\text{obs}}(x_r, t) \|_2^2.
\end{equation}

\textbf{Dataset and further details.}
We used CurveFault B and Style B datasets from the OpenFWI benchmarks \citep{openfwi}. The original velocity field spans $700\text{m}\times700\text{m}$, discretized on a $70\times70$ grid with $10\text{m}$ grid spacings. We cropped 3 pixels from each boundary, reducing the grid size to $64\times64$ ($640\text{m}\times640\text{m}$), which corresponds to $v$ in the wave equation. 
The acquisition setup includes 5 source locations distributed along $x\!=\!0\text{m}$ to $x\!=\!640\text{m}$ with spacing $x\!=\!160\text{m}$ at a depth of $z\!=\!10\text{m}$. 64 receivers are placed along $x\!=\!0\text{m}$ to $x\!=\!640\text{m}$ with spacing $\Delta x\!=\!10\text{m}$, also at a depth of $z\!=\!10\text{m}$. A Ricker wavelet with a central frequency of 15 Hz is used as the source function $s$. Simulations are conducted for 1s with times steps of 0.001s, resulting in observed data of size $5\times64\times1000$. Due to the computational complexity, we perform 5 steps of batch gradient descent per iteration of optimization, with 5 corresponding to the number of source locations.
We utilize the open-sourced Deepwave package \citep{deepwave}, which implements the discretized wave equation using PyTorch \citep{pytorch} via the finite difference method. A 4th-order finite difference scheme was employed, along with a perfectly matched layer (PML) of 120 grid points to prevent reflections from the edges of the model.
Due to the significant discrepancy in value ranges - where the true velocity fields $v$ typically span from $1500 \text{m/s}$ to $4500 \text{m/s}$, while random initialization of the diffusion models or optimization solvers usually follows a standard normal distribution $\mathcal{N}(0, 1)$ - we preprocess the training set of velocity fields with min-max normalization before pre-training the diffusion model. During the inference stage, at each iteration, the output of the previous diffusion reverse step is denormalized to compute the objective function of the optimization problem. 

\textbf{Evaluation metrics.} We use the same train/test split and evaluation metrics as described in \citet{openfwi} to compare the ground truth velocity with the predicted velocity. The evaluation metrics include $\Phi(v;u)$, the discrepancy between observed and estimated wavefields, the mean absolute error (MAE), the root mean squared error (RMSE), and the structural similarity index (SSIM). The evaluation metrics are normalized by the ground truth. 

\subsection{Data Assimilation}
\label{da_details}

\textbf{Problem setup.} Data assimilation (DA) aims to estimate the state of a dynamical system $u$ by integrating observation data $u_{obs}$ with a physical model governed by ODEs or PDEs. 
The problem is formulated as:
\begin{equation}
\min_u \frac{1}{2} \| \mathcal{H} u - u_{\text{obs}} \|^2 \, \quad \text{subject to} \quad \mathcal{C}(u) = 0,
\end{equation}
where the state variable $u$ is to be optimized, and the observation operator $\mathcal{H}$ is mapping the full state to partial observations.
We employ the penalty method \citep{penalty, pinn, da_pinn}, where the constraint is relaxed and incorporated directly into the objective function as a soft constraint: 
\begin{equation}
\Phi(u;u_{obs}) = \frac{1}{2} \| \mathcal{H} u - u_{\text{obs}} \|^2 + \lambda \| \mathcal{C}(u) \|^2,
\end{equation}
where $\lambda$ is a penalty parameter that controls the weight of the constraint term.
For the Lorenz-63 system, the state vector $u=[x,y,z]^T$ is governed by the following ODEs:
\begin{equation}
\label{data_assimilation_1}
\frac{dx}{dt} - \sigma(y - x) = \frac{dy}{dt} - x (\rho - z) + y = \frac{dz}{dt} - xy + \beta z = 0,
\end{equation}
where the system parameters $ (\sigma, \rho, \beta)$ are given, resulting in chaotic behavior. 
For the Kolmogorov flow, the state variable $u$ is governed by the Navier-Stokes equations:
\begin{equation}
\label{data_assimilation_2}
\frac{du}{dt} + u \cdot \nabla u - \frac{1}{\text{Re}} \nabla^2 u + \frac{1}{\rho} \nabla p - f = 0, \quad
\nabla \cdot u = 0. 
\end{equation}
where $u$ is the velocity field to be estimated, $\text{Re}$ is the Reynolds number, $\rho$ is the fluid density, $p$ is the pressure field, and $f$ represents external forcing, which are given. 

\textbf{Numerical setups for Lorenz-63.}
We used the 6th-order central finite difference method for computing the finite difference approximation of the time derivative. This approach ensures high accuracy enough, with truncation errors on the order of $\mathcal{O}(\Delta t^6)$, while maintaining computational efficiency compared to higher-order schemes. 
The finite difference formula used is:
\begin{equation}
\begin{aligned}
\frac{du}{dt} \bigg|_t 
&\approx \frac{1}{\Delta t}\bigg[
-\frac{1}{60} u_{t-3} + \frac{3}{20} u_{t-2} - \frac{3}{4} u_{t-1} + \frac{3}{4} u_{t+1} - \frac{3}{20} u_{t+2} + \frac{1}{60} u_{t+3} 
\bigg].
\end{aligned}
\end{equation}
where $\Delta t$ is the time step size, and $u_{t-k}$ represents the value of $u$ at $t - k\Delta t$.
The penalty of PDE constraints for the Lorenz-63 can be written as:
\begin{equation}
\label{lorenz}
\| \mathcal{C}(u) \|^2  = \left\| \frac{du}{dt} - 
\begin{bmatrix} \sigma(y - x) \\ x (\rho - z) - y \\  xy - \beta z \end{bmatrix} 
\right\|^2,
\end{equation}
where the residuals are computed using the mean squared error of the equation \eqref{lorenz}.

\textbf{Numerical setups for Kolmogorov flow.}
The vorticity $\omega$ is defined as:
\begin{equation}
\omega = \nabla \times u,
\end{equation}
where $u$ is the velocity field.
By taking the curl of the Navier-Stokes equations, the vorticity equation is obtained:
\begin{equation}
\frac{d\omega}{dt} + u \cdot \nabla  \omega - \frac{1}{\text{Re}} \nabla^2 \omega - \nabla \times f = 0.
\end{equation}
For the two-dimensional flow considered here, the vortex stretching term $(\omega \cdot \nabla)u$ vanishes identically because the vorticity vector is orthogonal to the flow plane.
The term $\nabla \times (\nabla \cdot u ) = 0$ simplifies the computations by ensuring the compressibility condition, $\nabla \cdot u = 0$.
The residual for the vorticity equation can be computed in Fourier space as:
\begin{equation}
\begin{aligned}
\| \mathcal{C}(\omega) \|^2 
&= \sum_k \left\| \frac{\partial \hat{\omega}}{\partial t} 
+ \widehat{(u \cdot \nabla \omega)}  
+ \frac{1}{\text{Re}} k^2 \hat{\omega} 
- \widehat{\nabla \times f} \right\|^2
\end{aligned}
\end{equation}
where $\hat{\omega}$ is the Fourier transform of the vorticity, $k$ is the wavenumber, and the residual loss is defined as the $L^2$-norm of the residuals across all wave numbers.

\textbf{Dataset and further details.}
Data generation and implementation for both datasets follow the methodology described in \citet{diff_da3}.
For the Lorenz-63 system, we generate 1024 independent trajectories, each of length 1024, starting from various initial states. The observation operator $\mathcal{H}$ applies 8x temporal coarsening to the original data, with added noise of $\sigma_n = 0.25$. The system parameters are set to $(\sigma, \rho, \beta) = (10, 28, \frac{8}{3})$, resulting in chaotic behavior. We set the $\lambda = 0.01$ for the PDE penalty coefficient in the objective function. 
For the Kolmogorov flow, 1024 independent trajectories with 128 time steps were generated from random initial conditions, and the last 64 states for each trajectory, sufficiently evolved from the initial conditions, were used to construct the dataset. Each state consists of 2-dimensional velocity fields $u$ of size 64$\times$64$\times$2 within the domain $[0, 2\pi]^2$ with periodic boundary conditions, initialized from randomly sampled states.
The observation operator $\mathcal{H}$ applies 8x spatial coarsening and 4x temporal coarsening to the original data, with added noise of $\sigma_n = 0.1$. As a result, each partial observation has a state represented as 8$\times$8$\times$2. The Reynolds number is set to $\text{Re}=1000$, fluid density $\rho = 1$, and external forcing $f$ follows Kolmogorov forcing with linear damping \citep{kolmogorov}. We set the $\lambda = 1$ for the PDE penalty coefficient in the objective function. 

\textbf{Evaluation metrics.}
The terms $\Phi(u;u_{obs})$, $\| \mathcal{C}(u) \|^2$, MAE, and RMSE represent the objective function, ODE/PDE penalty loss, mean absolute error, and root mean squared error. For both benchmarks, the evaluation samples for testing consist of $10\%$ of the total 1024 trajectories from the full dataset. Additionally, following \citet{spectra}, we analyze the energy spectrum of the vorticity fields to assess the predictions’ frequency components. Common evaluation metrics such as field error (MSE) \citep{panda} tend to be more sensitive to high-energy frequencies, while diminishing the contributions of non-dominant, low-energy (often high-frequency) components that are crucial for dynamics \citep{refiner}. To compute the energy spectrum of a vorticity field, we first compute its Fourier transform:
\begin{equation}
\hat{\omega}(k_x, k_y) = \int \omega(x, y) e^{-i(k_x x + k_y y)} dx dy,
\end{equation}
where $k_x$ and $k_y$ denote the wavenumber in the $x$ and $y$ directions, respectively. The energy spectrum of the vorticity field is then given by
\begin{equation}
P_w (k_x, k_y) = |\hat{w}(k_x, k_y)|^2.
\end{equation}
where the radial wavenumber is defined as $k=\sqrt{k_x^2 + k_y^2}$. To compute the energy spectrum with respect to discretized radial wavenumbers, we first calculate the mean power within the $i^{th}$ radial bin: $\bar{P}_\omega(\tilde{k}_i) = \frac{1}{N_i} \sum_{\tilde{k}_{i}\leq k < \tilde{k}_{i+1}} P_\omega (k_x, k_y)$, 
where $N_i$ is the number of grid points in the $i^{th}$ bin. Finally, the energy spectrum is obtained by scaling the mean power with the area of the corresponding annular bin in Fourier space, $P_\omega(\tilde{k}_i) = \bar{P}_\omega(\tilde{k}_i) \times \pi (\tilde{k}_{i+1}^2 - \tilde{k}_i^2)$. 

\subsection{Topology Optimization}
\label{to_details}

\textbf{Problem setup.} Topology optimization (TO) is an inverse design that seeks to optimize material distribution within a domain to achieve performance goals, such as minimizing compliance under applied forces. $\rho$ represents the material density, and $u$ represents the displacement field. Both $\rho$ and $u$ are optimized: 
\begin{equation}
\label{topology_optimization_compliance}
\min_{\rho,u} \int_\Omega f \cdot u d\Omega,
\end{equation}
subject to the following PDE and volume constraints:
\begin{equation}
\label{topology_optimization_constraints}
\mathcal{C}(\rho, u) = \nabla \cdot \left( \rho^p \mathbf{C} : \mathbf{\epsilon}(u) \right) + f = 0, \quad \int_\Omega \rho d \Omega \leq V_{\text{max}},
\end{equation}
where $\mathbf{\epsilon}=\frac{1}{2}(\nabla u + \nabla u^\top)$ is the strain, $\rho\in [0, 1]$ represents the material density, $p \geq 1$ is the penalization exponent, $\mathbf{C}$ is the elasticity tensor, $f$ denotes the applied forces, and $V_{\text{max}}$ specifies the maximum material volume. For this task, we also incorporate the PDE and volume constraints into the objective function as penalty terms, 
\begin{equation}
\begin{aligned}
\Phi(\rho, u;f,V_{max}) &=
\int_\Omega f \cdot u \, d\Omega 
+ \lambda_1 \|\mathcal{C}(\rho, u)\|^2 + \lambda_2 \,\text{ReLU}\left(\int_\Omega \rho \, d\Omega - V_{\text{max}}\right).
\end{aligned}
\end{equation}
where $\lambda_1$ and $\lambda_2$ are the penalty coefficients for the PDE and volume constraints, respectively. $\text{ReLU}$ is used to handle inequality constraints by penalizing violations of the volume limit \citep{pidm}.

\textbf{Numerical setups for topology optimization.} 
To compute compliance \eqref{topology_optimization_compliance} and constraints \eqref{topology_optimization_constraints}, the domain is often discretized, and these quantities are evaluated using the finite element method. We use a regular $n\!\times\!n$ grid of nodes, consisting of $(n-1)\!\times\!(n-1)$ elements. Here, $n=65$ with material properties set to  $E=1$ and $\nu=0.3$.
The design variables are represented as $\mathbf{x}=\{x_i\}_{i=1}^{N}$, where $N$ corresponds to the total number of elements.
The discretized PDE-constrained optimization problem is formulated as:
\begin{equation}
\label{topo_add1}
\begin{aligned}
\min_{\mathbf{x}} \mathcal{L}(\mathbf{x}) &= F^T U(\mathbf{x}), \qquad \text{subject to} \qquad K(\mathbf{x})U(\mathbf{x})=F,  \quad \frac{1}{N}\sum_i x_i \leq V_{\text{max}}.
\end{aligned}
\end{equation}
where the objective function $\mathcal{L}(\mathbf{x})$ represents compliance, $F \in \mathbb{R}^{2n^2}$ is applied loads, $U(\mathbf{x}) \in \mathbb{R}^{2n^2}$ is the global node displacement, and $K(\mathbf{x}) \in \mathbb{R}^{2n^2\times 2n^2}$ is the global stiffness matrix. 

\textbf{Objective function.} We employ the penalty method to handle constraints in topology optimization, incorporating the PDE and volume constraints into the objective function as penalty terms:
\begin{equation}
\begin{aligned}
\min_{\mathbf{x}} \mathcal{L}'(\mathbf{x}) 
=\ & F^T U(\mathbf{x}) 
+ \lambda_1 \| K(\mathbf{x}) U(\mathbf{x}) - F \|^2 + \lambda_2 \text{ReLU}\left( \frac{1}{N}\sum_i x_i - V_{\text{max}} \right).
\end{aligned}
\end{equation}
where $\lambda_1$ and $\lambda_2$ are the penalty coefficients for the PDE and volume constraints, respectively.

\textbf{Dataset and further details.} We used topology optimization benchmarks \citep{beat_gan_topo} which include 30,000 topologies for training, about 1,800 new topologies for the in-distribution test set, and 1,000 new topologies for the out-of-distribution test set. 
This problem is traditionally solved using the Solid Isotropic Material with Penalization (SIMP) method, which is based on the finite element method (FEM) \citep{to2}. We utilize a dataset composed of given constraints and their corresponding optimal topologies solved by the SIMP as our ground truth, described in \citet{beat_gan_topo}. The dataset includes 30,000 optimal topologies with various boundary conditions and two levels of test sets with in-distribution and out-of-distribution boundary conditions. 

\textbf{Evaluation metrics.}
The evaluation metrics include: (1) the mean absolute PDE penalty loss of the predicted solution ($\| \mathcal{C}(\rho, u) \|$), which quantifies the extent of violation of the elastic equilibrium equation; (2) the median compliance error (MDN $\%$ CE), computed relative to the ground truth as $\text{CE} = \left( \mathcal{C} ( x ) - \mathcal{C}( x_{\text{SIMP}} ) \right) / \mathcal{C} (x_{\text{SIMP}})$; and (3) the mean volume fraction error ($\%$ VFE), relative to the input volume fraction, given by $\text{VFE} = \| V(x) - V(x_{\text{SIMP}}) \| / V(x_{\text{SIMP}})$. 

\begin{table*}[t]
\caption{\textbf{Details of architectures and training.}}
\scriptsize
\centering
\begin{tabular}{c cc cc cc}
\toprule
\multirow{2}{*}{\textsc{Category}} & \multicolumn{2}{c}{Full Waveform Inversion} & \multicolumn{2}{c}{Data Assimilation} & \multicolumn{2}{c}{Topology Optimization} \\
\cmidrule(lr){2-3} \cmidrule(lr){4-5} \cmidrule(lr){6-7} 
& CurveFault B & Style B & Lorenz-63 & Kolmogorov Flow & In-Distribution & Out-of-Distribution \\
\midrule
\multicolumn{7}{c}{Architecture} \\
\midrule
Model & U-Net & U-Net & MLP & U-Net & U-Net & U-Net \\
Target resolutions & $64{\times}64$ & $64{\times}64$ & $3$ & $64{\times}64{\times}2$ & $64{\times}64{\times}3$ & $64{\times}64{\times}3$ \\
Latent channels & $128$ & $128$ & $64$ & $[96, 192, 384]$ & $[128, 256, 512]$ & $[128, 256, 512]$ \\
Attention resolution & $16$ & $16$ & - & - & $32$ & $32$ \\
Residual blocks & $2$ & $2$ & $3$ & $3$ & $2$ & $2$ \\
Activation & SiLU & SiLU & SiLU & SiLU & SiLU & SiLU \\
Normalization & LayerNorm & LayerNorm & LayerNorm & LayerNorm & LayerNorm & LayerNorm \\
\midrule
\multicolumn{7}{c}{Training} \\
\midrule
Optimizer & Adam & Adam & Adam & Adam & Adam & Adam \\
Batch Size & $128$ & $128$ & $64$ & $64$ & $8$ & $8$ \\
Timesteps, $T$ & $1000$ & $1000$ & $200$ & $200$ & $100$ & $100$ \\
$\beta$ Schedule & Linear & Linear & Cosine & Cosine & Cosine & Cosine \\
Epochs & $1000$ & $1000$ & $500$ & $1000$ & $1000$ & $1000$ \\
Learning Rate & $1e{-4}$ & $1e{-4}$ & $1e{-3}$ & $2e{-4}$ & $1e{-4}$ & $1e{-4}$ \\ 
Weight Decay & $0.5$ & $0.5$ & $1e{-3}$ & $1e{-3}$ & - & - \\
\bottomrule
\end{tabular}
\label{implementation_table_training}
\end{table*}

\section{Implementation Details}
\label{implementation_details}
\begin{figure}[t]
\centering
\includegraphics[width=0.7\textwidth]{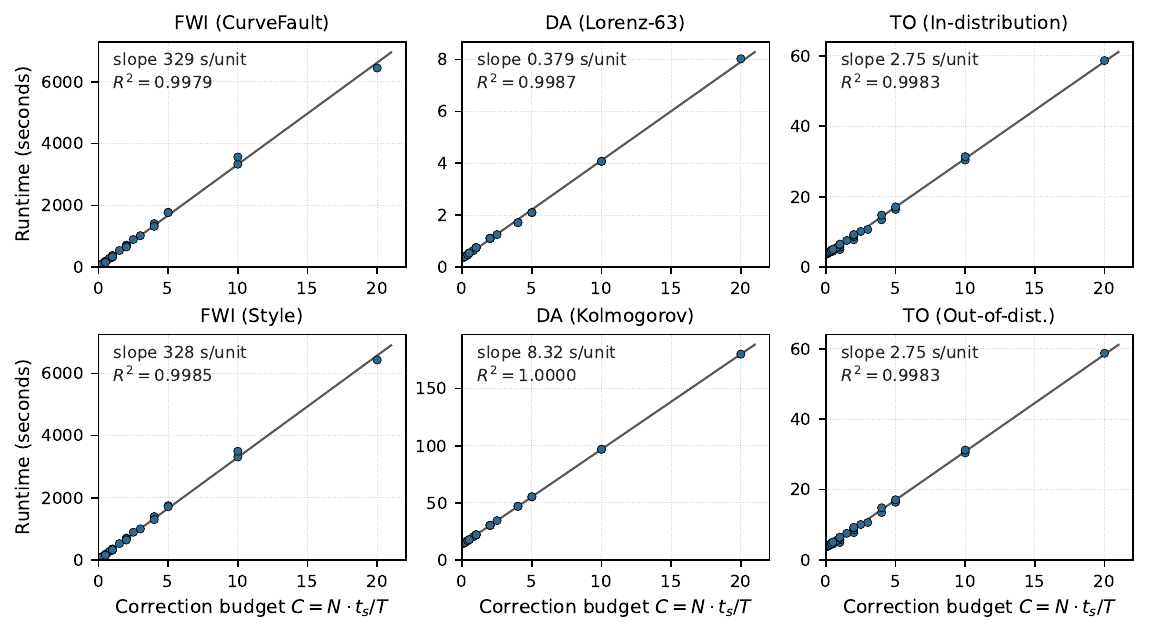}
\caption{\textbf{Runtime is affine in the correction budget.} Measured runtime against
$C=N\cdot t_s/T$ over all swept configurations of each benchmark, with the least-squares
affine fit. The slope is the cost of one unit of correction budget on that task;
$R^2\ge0.997$ throughout, so comparisons at equal $C$ are comparisons at equal cost up to
a benchmark-specific constant.}
\label{fig:cost_fit}
\end{figure}

\begin{table}[t]
\centering
\small
\caption{\textbf{Matched-budget comparisons per benchmark.} Each comparison is a
pair of configurations with the same budget $C=N\cdot t_s/T$; we count how often
the member with the smaller $t_s/T$ attains the lower error. Limit is the
task-dependent limit of Table~\ref{tab:window}. Median and maximum error
reduction are over the comparisons above the limit.}
\label{tab:matched_counts}
\begin{tabular}{llcccc}
\toprule
& & \multicolumn{2}{c}{Concentrated is better} & \multicolumn{2}{c}{Error reduction} \\
\cmidrule(lr){3-4}\cmidrule(lr){5-6}
Benchmark & Limit & all pairs & above limit & median & max \\
\midrule
FWI (CurveFault)     & 0.10 & 24 / 27 & 18 / 18 & 35.1\% & 68.1\% \\
FWI (Style)          & 0.10 & 24 / 27 & 18 / 18 & 34.3\% & 56.1\% \\
DA (Lorenz-63)       & 0.20 &  9 / 18 &  9 / 9  & 14.1\% & 37.8\% \\
DA (Kolmogorov)      & 0.20 &  8 / 18 &  8 / 9  & 20.2\% & 46.8\% \\
TO (In-distribution) & 0.10 & 18 / 18 & 18 / 18 & 10.0\% & 24.7\% \\
TO (Out-of-dist.)    & 0.10 & 18 / 18 & 18 / 18 & 16.2\% & 32.2\% \\
\midrule
Total                &      & \textbf{101 / 126} & \textbf{89 / 90} & & \\
\bottomrule
\end{tabular}
\end{table}
\subsection{Architecture and Training}
The implemented details of the architectures and training for each problem are summarized in Table~\ref{implementation_table_training}, respectively. We adopt the architectures for full-waveform inversion, data assimilation, and topology optimization from \citet{beat_gan}, \citep{diff_da3}, and \citep{pidm}, respectively. 
With the forward process defined as \eqref{eq:forward_sde}, we utilize $\epsilon$-matching loss for training the diffusion model. Specifically, training minimizes the expected squared error between the true noise $\epsilon\sim \mathcal{N}(0, I)$ and the model's prediction:
\begin{equation}
    \mathcal{L}(\theta)
    = \mathbb{E}_{x_0\sim p(x),t\sim \mathrm{Uniform}\{1,\dots,T\},\epsilon\sim \mathcal{N}(0,I)}
    \bigl\|\epsilon - \epsilon_\theta(x_t,t)\bigr\|_2^2,
\end{equation}
where the noise input $x_t$ is generated by the forward process,
\begin{equation}
    x_t = \sqrt{\bar{\alpha}_t}x_0 + \sqrt{1-\bar{\alpha}_t}\epsilon.
\end{equation}
and $\bar{\alpha}_t\!=\!\prod_{s=1}^t (1-\beta_s)$
is the cumulative product of the noise factors up to step \(t\), representing the fraction of the original signal preserved after \(t\) noising steps. Here \(\beta_t\) denotes the variance schedule at step \(t\), and one typically chooses a linear (or cosine) schedule such that \(\beta_1\!<\!\cdots\!<\!\beta_T\). The diffusion models are trained exclusively on solution fields \(x_0\); the full training loop is detailed in Algorithm~\ref{alg:pcdm}.
Across all benchmarks, the time costs are measured on a single A100 GPU.

\subsection{Hyperparameter Settings for the Empirical Study}
\label{Hyperparameter_Settings}
For full waveform inversion problems, we use $T=1000$ reverse timesteps with a step size of corrections $\alpha=0.005$. 
For data assimilation benchmarks, we use $T=200$ reverse timesteps with a step size of corrections $\alpha=0.05$.
For topology optimization, we use $T=100$ reverse timesteps with a step size of corrections $\alpha=0.001$.
We set $\mu=0$ for all benchmarks\rev{ (Appendix~\ref{app:mu_ablation} ablates $\mu$ on Kolmogorov flow)}. Rather than computing the proximal terms with manually tuned $\mu$, we initialize the correction steps with a denoised estimate $\hat{x}_0(x_t)$, as observed in prior works \citep{dps_hard1, hqs4, sitcom}.

For the sampling step to the next timestep in Eqs.~\ref{eq:backsample}, we use
\begin{equation}
\hat{\epsilon}_t = \sqrt{1-\eta^2}\,\epsilon_\theta(x_t,t) + \eta\,\epsilon,
\quad \epsilon \sim \mathcal{N}(0,I),
\end{equation}
where $\eta \in [0,1]$ controls the stochasticity of the sampling process, with $\eta=0$ recovering deterministic DDIM sampling \citep{ddim} and $\eta=1$ re-noising the corrected estimate $\hat{x}_0^*(x_t)$ with Gaussian noise.
We set $\eta=0.1$ for all benchmarks.

\section{Matched-Budget Details}
\label{app:cost}

Figure~\ref{fig:cost_fit} validates the cost surrogate used in
Section~\ref{sec:main_results}: on every benchmark, measured runtime is an
affine function of the correction budget $C=N\cdot t_s/T$, so comparisons at
equal $C$ are comparisons at equal cost up to a benchmark-specific constant.
The affine form follows from the cost structure: the $T$ denoising evaluations
contribute the intercept, while each of the $C\cdot T$ inner updates
contributes a near-constant per-update cost, giving the slope. Dividing the
slope by $T$ recovers this per-update cost: ${\sim}0.33$\,s on FWI, where each
update requires a wave-equation solve, versus tens of milliseconds on DA and
TO, where the PDE-constrained gradient is comparable in cost to a denoising
network evaluation.
Table~\ref{tab:matched_counts} breaks the matched-budget count of
Section~\ref{sec:main_results} down by benchmark. Over the unrestricted grid
the count is $101$ of $126$; $24$ of the $25$ comparisons favoring uniform allocation
involve a window below the limit of Table~\ref{tab:window}, and the single exception above
the limit is on Kolmogorov flow ($8$ of $9$). The single-update
configuration $(N{=}1,\,t_s/T{=}1.0)$ is dominated on every benchmark, by
factors of $3.1\times$ and $2.2\times$ in error on the two FWI benchmarks,
$1.6$--$1.9\times$ on DA, and $1.2\times$ on TO, at equal or lower runtime in
each case.

\clearpage %
\begin{revblock}
\section{Ablation over the Proximal Weight $\mu$}
\label{app:mu_ablation}
\begin{figure}[H] %
    \centering
    \includegraphics[width=0.6\textwidth]{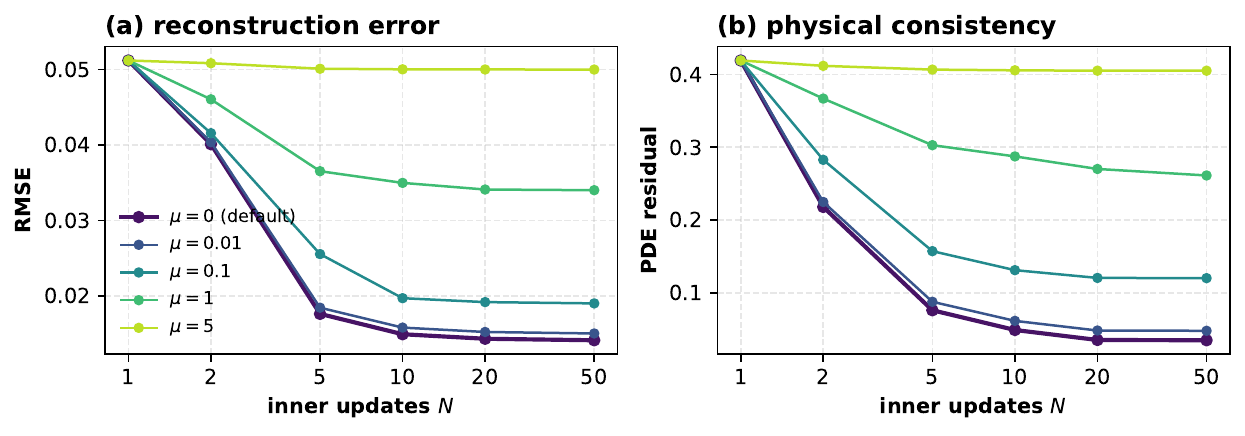}
    \caption{\ifshowrev\color{blue}\fi
    \textbf{Ablation over the proximal weight $\mu$ on DA (Kolmogorov flow).}
    (a) Reconstruction RMSE and (b) PDE residual against the number of inner updates
    $N$ at the window limit $t_s/T=0.2$ and PDE penalty weight of $\lambda=1$. $\mu=0$ is the
    setting used throughout the main text.
    Explicit anchoring with $\mu\ge0.1$ degrades both metrics beyond the first update, and the
    gap widens with $N$.}
    \label{fig:mu_ablation}
\end{figure}
The correction step in Eq.~\eqref{eq:inner-update} is formulated with a proximal
weight $\mu$, while all experiments in the main text use $\mu=0$: the inner updates
are $N$ gradient steps on $\Phi(x;y)$ initialized at the Tweedie estimate
$\hat{x}_0(x_t)$, and the anchoring to that estimate is implicit. Initialization is
not equivalent to a proximal penalty, and the difference between the two grows with
$N$. We therefore test whether an explicit penalty changes the performance, on the
data assimilation benchmark on Kolmogorov flow with the settings of
Appendix~\ref{Hyperparameter_Settings} ($T=200$, $\lambda=1$) at the window
limit $t_s/T=0.2$ of Table~\ref{tab:window}, sweeping $\mu\in\{0,0.01,0.1,1,5\}$
and $N\in\{1,2,5,10,20,50\}$ and reporting the reconstruction RMSE and the PDE
residual (Figure~\ref{fig:mu_ablation}).
At $N=1$, all values of $\mu$ coincide, since the proximal gradient $2\mu(x-\hat{x}_0)$ is zero
at the initialization $x^{(0)}=\hat{x}_0$ and the penalty acts only from the second update on.
For $N\ge2$, $\mu=0$ attains the lowest RMSE and PDE residual, and $\mu=0.01$ stays close to it. Larger $\mu$ degrades both metrics monotonically, and the gap
widens with $N$. With $\mu=5$, the iterates stay close to the Tweedie estimate, and further updates improve either metric only marginally. The $\mu=0$ curves saturate beyond $N=10$ as in Section~\ref{sec:main_results}, so extending $N$ without a penalty does not destabilize the correction. On this benchmark, an explicit penalty therefore does not improve the trade-off, and we keep $\mu=0$ throughout.
\end{revblock}

\begin{revblock}
\section{Sensitivity to the Inner Optimizer and Step Size}
\label{app:opt_sensitivity}
\begin{figure}[htpb]
\centering
\includegraphics[width=0.6\textwidth]{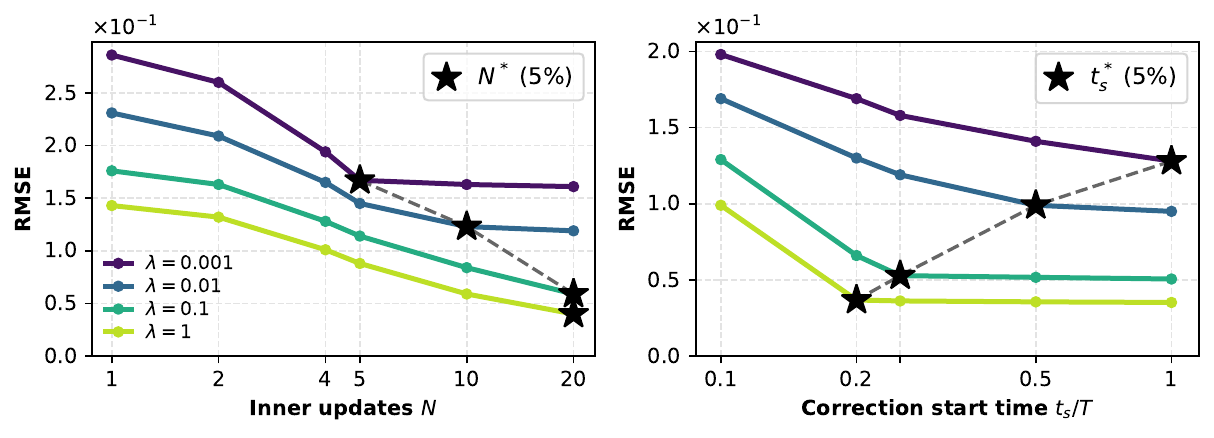}%
\caption{\ifshowrev\color{blue}\fi
\textbf{Penalty-coupled trends under plain gradient descent.} Figure~\ref{fig:cor_verify} repeated with the inner Adam updates replaced by gradient descent at its default step size (row ``GD $\times1$'' of Table~\ref{tab:opt_sensitivity}). Stars mark $N^*(\lambda)$ and $t_s^*(\lambda)$, the smallest $N$ (resp.\ $t_s/T$) at which RMSE enters within $5\%$ of the curve minimum. \textbf{Left:} $N^*$ increases with $\lambda$. \textbf{Right:} $t_s^*/T$ shrinks with $\lambda$. The RMSE level is higher than with Adam at every grid point, but the stars show the same trends.}
\label{fig:opt_sensitivity}
\end{figure}
\begin{table}[htbp]
\centering
\caption{\ifshowrev\color{blue}\fi
\textbf{Thresholds for every optimizer and step size.} $N^*(\lambda)$ and $t_s^*(\lambda)/T$ on DA (Kolmogorov flow) under Adam and gradient descent (GD) with the step size scaled by $\{0.3,1,3\}$ from the default. Each entry is the smallest $N$ (resp.\ $t_s/T$) at which RMSE enters within $5\%$ of the curve minimum, as in Figure~\ref{fig:cor_verify}. A dash marks a diverging inner loop.}
\label{tab:opt_sensitivity}
\begin{tabular}{llcccc@{\hskip 1.2em}cccc}
\toprule
 & & \multicolumn{4}{c}{$N^*(\lambda)$} & \multicolumn{4}{c}{$t_s^*(\lambda)/T$} \\
\cmidrule(lr){3-6}\cmidrule(lr){7-10}
Optimizer & Step size & $10^{-3}$ & $10^{-2}$ & $10^{-1}$ & $1$ & $10^{-3}$ & $10^{-2}$ & $10^{-1}$ & $1$ \\
\midrule
Adam & $\times 0.3$                                    & 5  & 10 & 20 & 20 & 1.0 & 0.5 & 0.5  & 0.25 \\
Adam & $\times 1$ (Figure~\ref{fig:cor_verify})        & 4  & 5  & 10 & 20 & 1.0 & 0.5 & 0.25 & 0.2  \\
Adam & $\times 3$                                      & 2  & 4  & 5  & 10 & 1.0 & 0.5 & 0.25 & 0.2  \\
\midrule
GD   & $\times 0.3$                                    & 10 & 20 & 20 & 20 & 1.0 & 1.0 & 0.5  & 0.25 \\
GD   & $\times 1$ (Figure~\ref{fig:opt_sensitivity})   & 5  & 10 & 20 & 20 & 1.0 & 0.5 & 0.25 & 0.2  \\
GD   & $\times 3$                                      & 4  & 5  & 10 & -- & 1.0 & 0.5 & 0.25 & --   \\
\bottomrule
\end{tabular}
\end{table}
The thresholds $N^*(\lambda)$ and $t_s^*(\lambda)$ of Figure~\ref{fig:cor_verify} are read
from the RMSE curves of one inner optimizer, Adam at the step size of
Appendix~\ref{Hyperparameter_Settings}, whereas Proposition~\ref{prop:grad} is stated for the
gradient-descent direction. We therefore test whether their shift with $\lambda$ depends on the
optimizer or on the step size, repeating the two sweeps of Figure~\ref{fig:cor_verify} on
Kolmogorov flow ($N\in\{1,2,4,5,10,20\}$ at $t_s/T=0.2$ and $t_s/T\in\{0.1,0.2,0.25,0.5,1\}$ at
$N=20$) with the inner optimizer replaced by plain gradient descent and with the step size of
either optimizer scaled by $\{0.3,1,3\}$. The thresholds are read with the $5\%$ rule of Eq.~\eqref{eq:nstar_op}. In every row of
Table~\ref{tab:opt_sensitivity}, $N^*$ is non-decreasing and $t_s^*/T$ non-increasing in
$\lambda$, so the coupling of Section~\ref{sec:theory_emp} is not specific to Adam or to its step
size. The step size moves the thresholds in the expected direction, a smaller step needing more
updates and an earlier start and a larger step fewer, and gradient descent at three times its
default step diverges at $\lambda=1$. At the default step size, gradient descent reaches a higher RMSE than Adam at
every grid point (Figure~\ref{fig:opt_sensitivity}), but the curves keep the order of
Figure~\ref{fig:cor_verify}, with larger $\lambda$ attaining lower RMSE at every $N$ and $t_s/T$,
so the benefit of a stronger penalty also holds under gradient descent. Its
curves at $\lambda\ge0.1$ are still decreasing at $N=20$, so those $N^*$ entries are lower bounds. Adam remains our default for the
inner loop, and what is robust to the optimizer is the direction in which the thresholds move
with $\lambda$, which is all that the main text relies on (Remark~\ref{rem:N}).
\end{revblock}

\section{Limitations}
\label{sec:limitations}
\rev{The theoretical analysis rests on idealized assumptions: an exact denoiser and the covariance bound $\Sigma_t\preceq\sigma_t^2 I$ (Assumption~\ref{asm:smooth}), neither of which we verify for the learned models, and a local Lipschitz-Hessian condition for the gradient-level result. The gradient-level result is pointwise and is stated for gradient descent, whereas our experiments use Adam.}
The empirical verification (Appendix~\ref{app:emp_proxy}) uses a low-cost
proxy that confirms the qualitative shape of the bias profile but not its
absolute magnitude. The bound itself depends on a curvature constant whose
exact evaluation requires expensive Hessian computations through the PDE
solver, and recomputing it at every reverse step to drive a fully adaptive
schedule would defeat the efficiency that selective correction aims to
provide. We therefore use the bound only as a qualitative guide and
instantiate it via a grid search over $(N,\,t_s/T)$; measured against the
per-inversion saving at matched accuracy, the cost of this sweep is amortized
after $5.5$--$19.2$ inversions of the same problem. Because $N$ saturates
(Section~\ref{sec:main_results}) and the limit on $t_s/T$ estimated at
$N{=}10$ is never more permissive than at $N{=}20$, a single one-dimensional
scan over $t_s/T$ at fixed $N{=}10$ locates the limit at $20$--$22\%$ of the
full sweep cost. The scan reduces the calibration but does not remove it: we
do not provide a way to predict the limit without measuring it, and where PDE
evaluations are more expensive than in our benchmarks, the calibration cost
may dominate the saving it secures; adaptive strategies that estimate the
curvature cheaply remain an open direction. Finally, our study uses diffusion
models trained from scratch for each task, and generalization to more
strongly nonlinear physics or out-of-distribution shifts beyond those tested
in topology optimization may require additional considerations;
hyperparameter selection beyond the three studied controls is task-dependent
and identified empirically.

\newpage

\section{Algorithm Overview}
The pseudocode for our framework is described in Algorithm~\ref{alg:pcdm}.

\begin{algorithm}[hpbt]
    \caption{Algorithmic description}
    \label{alg:pcdm}
\begin{algorithmic} %
    \STATE {\bfseries \textsc{Training Procedure:}}
    \STATE {\bfseries Input:} Training data $x_0 \sim p(x)$, noise schedule $\{\beta_t\}_{t=0}^T$, timesteps $t\in[0,T]$
    \STATE {\bfseries Precompute:} $\alpha_t \gets 1 - \beta_t$, \quad $\bar{\alpha}_t \gets \prod_{i=1}^t \alpha_i$
    \STATE {\bfseries Output:} learned diffusion model $\epsilon_{\theta}$
    \FOR{each training iteration}
      \STATE Sample $x_0 \sim p(x)$, $t \sim \mathrm{Uniform}\{1,\dots,T\}$, and noise $\epsilon \sim \mathcal{N}(0,I)$
      \STATE Compute $x_t \gets \sqrt{\bar{\alpha}_t}x_0+\sqrt{1-\bar{\alpha}_t}\epsilon $
      \STATE Update $\min_{\theta} \bigl[ \|\epsilon - \epsilon_\theta(x_t, t) \|_2^2 \bigr]$
    \ENDFOR
    \STATE {\bfseries return} $\epsilon_\theta$
    
    \STATE { }
    
    \STATE {\bfseries \textsc{Inference Procedure:}}
    \STATE {\bfseries Input:} Pre-trained diffusion model $\epsilon_{\theta}$, PDE-constrained objective function $\Phi(x;y)$ with observations or boundary conditions $y$, time steps $[0, T]$
    \STATE {\bfseries Hyperparameters:} number of gradient updates $N$, starting timestep $t_s$, sampling noise level $\eta$
    \STATE {\bfseries Output:} Solution $x_0$
    \STATE Sample $x_t \sim \mathcal{N}(0, I)$  
    \FOR{$t = T, ..., 1$}
    \STATE Sample noise $\epsilon \sim \mathcal{N}(0, I)$
    \STATE Compute $\hat{x}_0^{(0)} \gets \hat{x}^{(0)}(x_t) = (x_t - \sqrt{1 - \bar{\alpha}}_{t} \epsilon_\theta (x_t, t) ) / \sqrt{\bar{\alpha}_{t}}$
    \IF{$t \leq t_s$}
        \FOR{$n = 0, ..., N - 1$}
        \STATE Compute $\Phi(x;y) \gets \mathcal{L}(x;y) \; s.t. \; \mathcal{C}(x) = 0$
        \STATE Update $\hat{x}_0^{(n+1)} = \hat{x}_0^{(n)} - \alpha \nabla_{\hat{x}_0^{(n)}} \left[
\Phi(\hat{x}_0^{(n)};y) + \mu \bigl\|\hat{x}_0^{(n)} - \hat{x}_0(x_t)\bigr\|_2^2
\right]$
        \ENDFOR
    \STATE Update $\hat{x}_{0}^*(x_t) \gets \hat{x}_{0}^{(N)}$
    \ELSE
        \STATE Update $\hat{x}_{0}^*(x_t) \gets \hat{x}_{0}^{(0)}$
    \ENDIF 
    \STATE Compute $\hat{ \epsilon }_t \gets \sqrt{1-\eta^2}\,\epsilon_\theta(x_t, t) + \eta\,\epsilon$
    \STATE Compute $x_{t-1} \gets \sqrt{\bar{\alpha}_{t-1}} \hat{x}_{0}^*(x_t) + \sqrt{1-\bar{\alpha}_{t-1}} \hat{\epsilon}_{t}$
    \ENDFOR
\STATE {\bfseries return} $x_0$
\end{algorithmic}
\end{algorithm}

\newpage
\section{Additional Results}
\label{additional_results}

\begin{figure*}[htbp]
    \centering
    \includegraphics[width=0.38\textwidth]{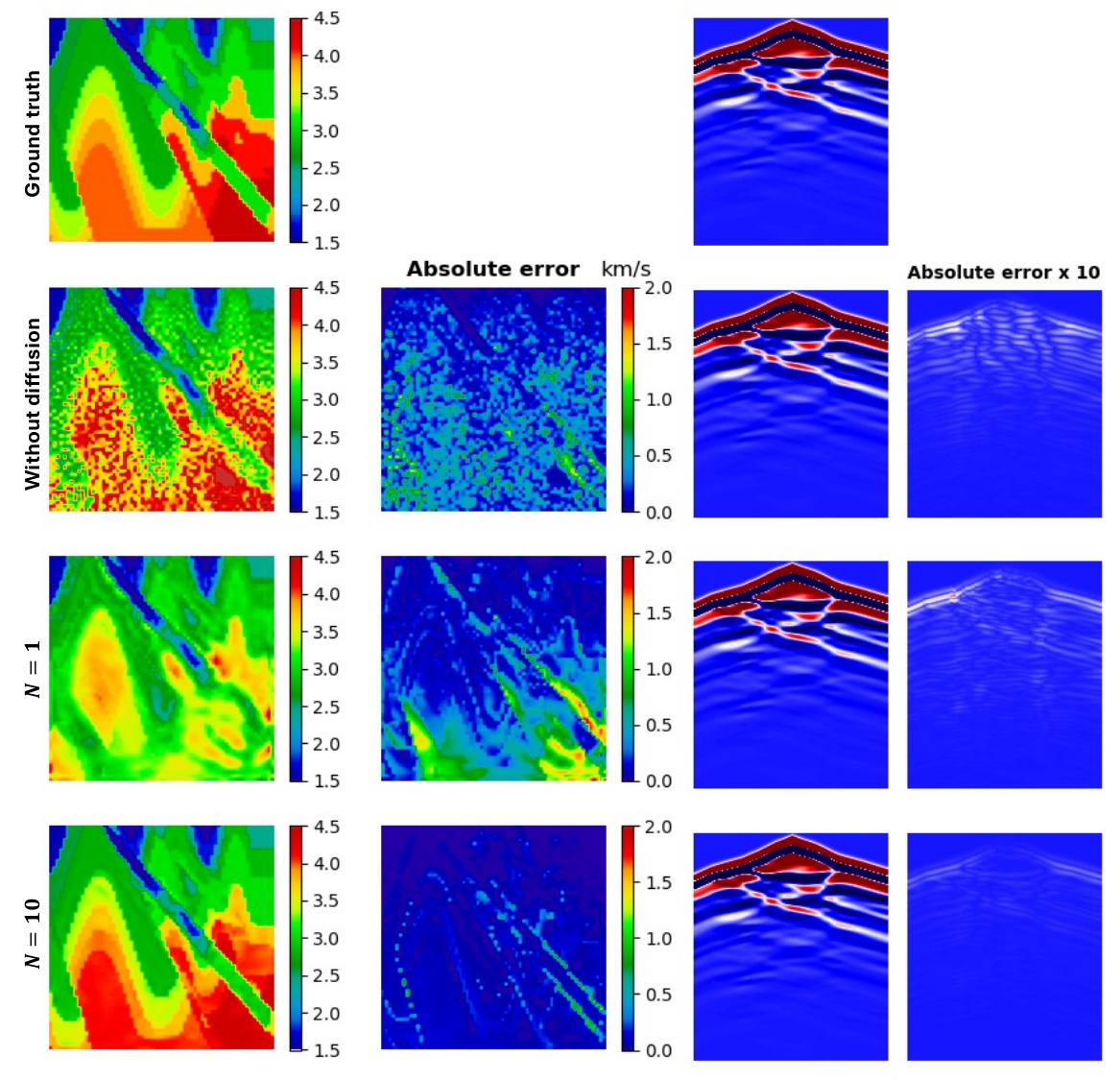}
    \hspace{0.000\textwidth}   %
    \includegraphics[width=0.38\textwidth]{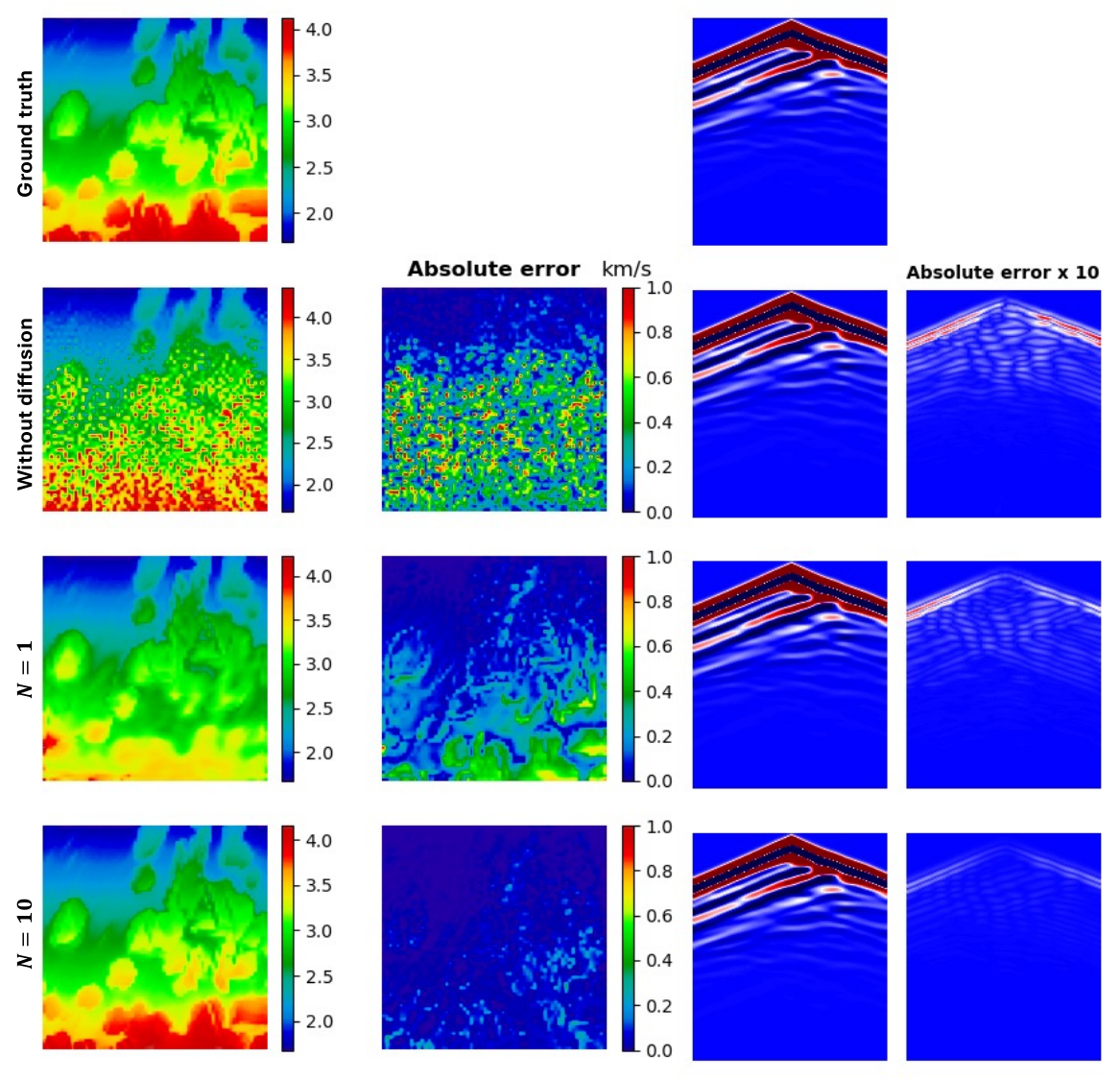}
    \begin{minipage}[t]{0.38\textwidth}
        \centering
        (a) CurveFault
    \end{minipage}
    \hspace{0.005\textwidth}  %
    \begin{minipage}[t]{0.38\textwidth}
        \centering
        (b) Style
    \end{minipage}
    \vspace{-2mm}
    \caption{\textbf{Effect of incorporating diffusion priors and the number of inner updates.} Additional qualitative results for (a) CurveFault and (b) Style.
    Each figure includes: (i) the ground truth and predicted velocity fields $v$ with the corresponding absolute errors (first and second columns) and (ii) the observed wavefields $u_{obs}$, the estimated wavefields $u$, and their errors at a source location of $x{=}320 \, \text{m}$ and $z{=}10 \, \text{m}$ (third and fourth columns). 
    The second row shows optimization without diffusion priors, where all 1000 gradient updates are applied directly; the third row applies a single gradient update ($N{=}1$) at each reverse diffusion step; and the fourth row applies $N{=}10$ gradient updates during the reverse diffusion process.
    }
    \label{figure_fwi}
\vspace{-5mm}
\end{figure*}

\begin{figure*}[htpb]
    \centering
    \includegraphics[width=0.82\textwidth]{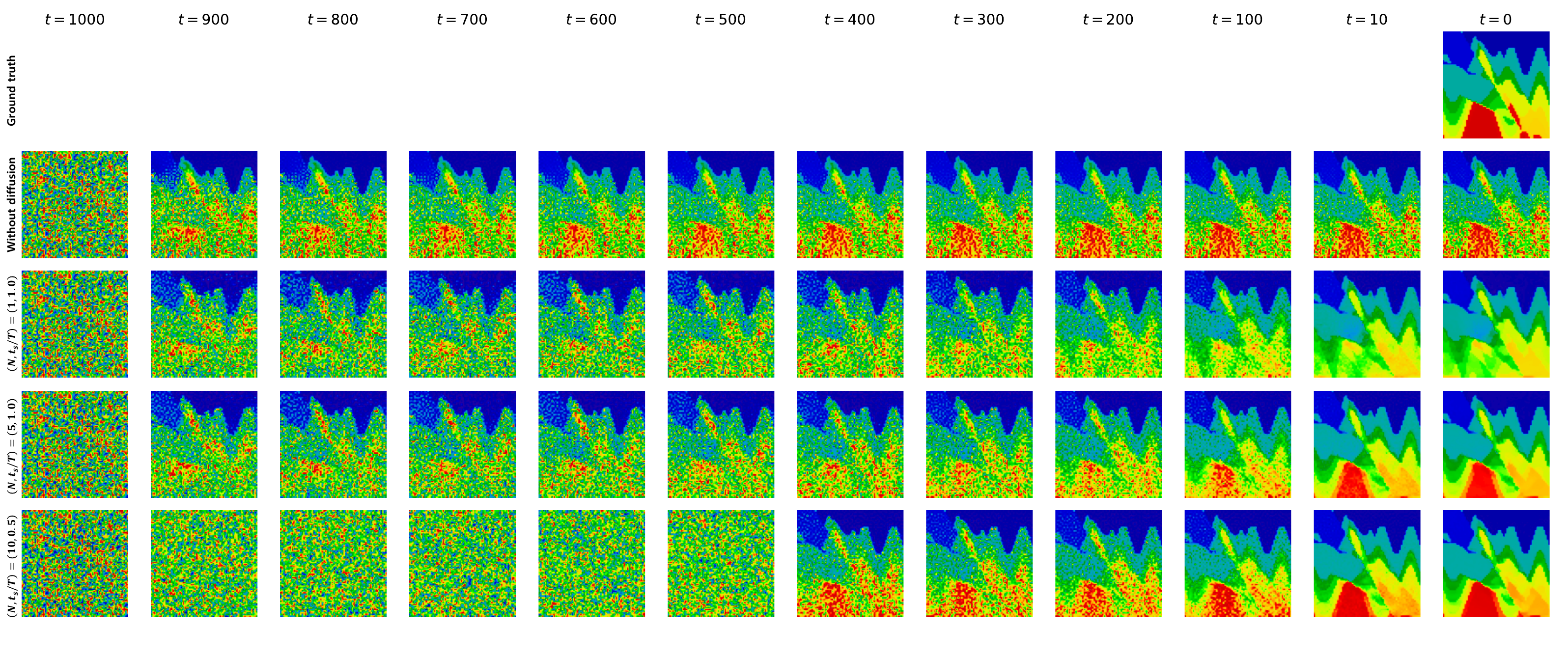}
    \includegraphics[width=0.82\textwidth]{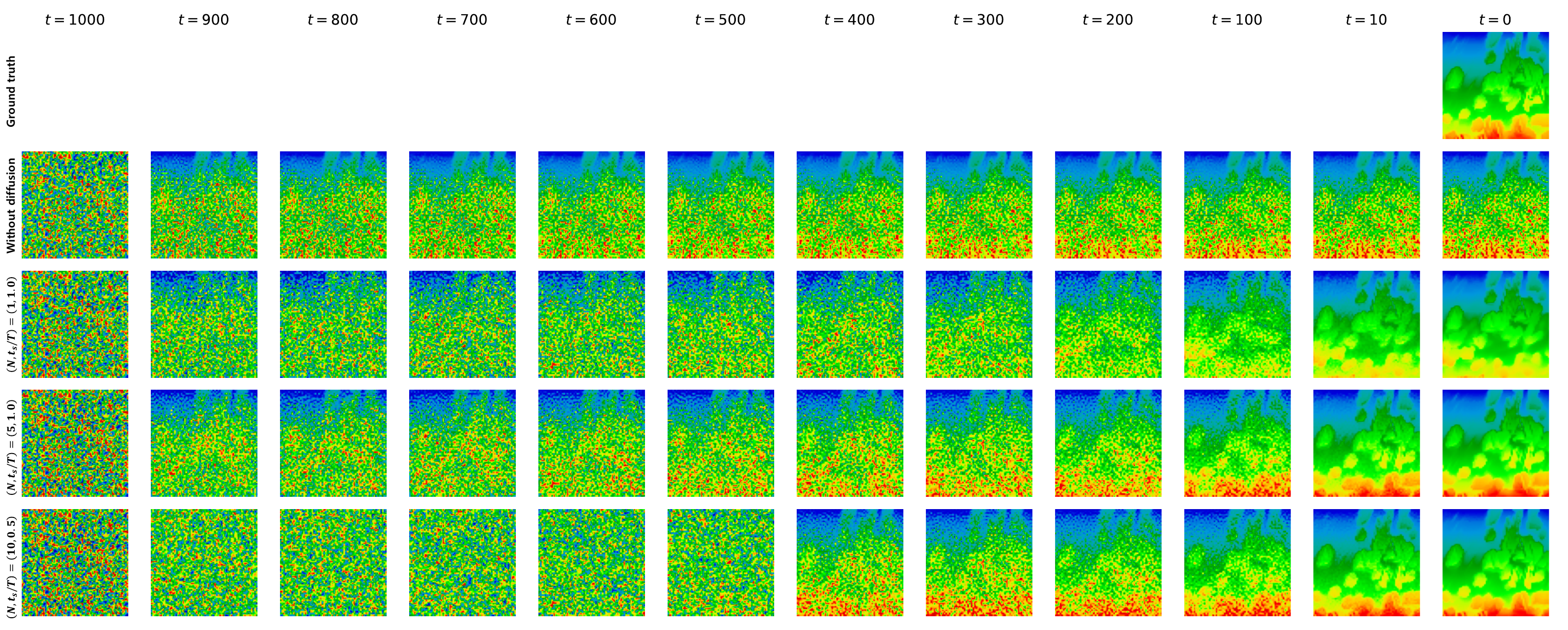}
    \vspace{-2mm}
    \caption{\textbf{Visualization of progressive states across reverse diffusion steps.}
    Shown are intermediate reconstructions at selected reverse timesteps from $t{=}1000$ to $t{=}0$.
    Top: CurveFault. Bottom: Style.
    Rows correspond to different inference configurations, including optimization without diffusion priors and plug-and-play diffusion with varying numbers of inner updates $N$ and selective correction schedules $t_s$.
    }
    \label{figure_fwi_curvefault_add}

\end{figure*}

Figure~\ref{figure_fwi} illustrates that the Adam optimizer without a diffusion prior with $1000$ optimization steps struggles with local minima due to a lack of proper regularization. At $N\!=\!1$, on the other hand, it is suboptimal because its single-step gradient update at each correction step causes the effective number of gradient updates to be insufficient to fully optimize the PDE-constrained inverse problem. In contrast, $N\!=\!10$ provides plausible solutions by effectively integrating diffusion models and physics constraints, resulting in efficient navigation toward the global minimum. Figure~\ref{figure_fwi_curvefault_add} presents progressive states at each reverse timestep for CurveFault and Style benchmarks, respectively. 

\begin{figure*}[htbp]
    \centering

    \begin{subfigure}[t]{0.325\textwidth}
        \centering
        \includegraphics[width=\linewidth]{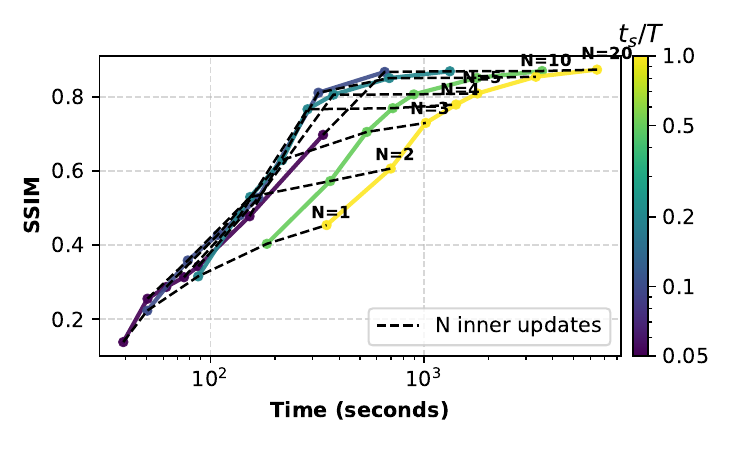}
        \caption{FWI (CurveFault)}
    \end{subfigure}
    \hfill
    \begin{subfigure}[t]{0.325\textwidth}
        \centering
        \includegraphics[width=\linewidth]{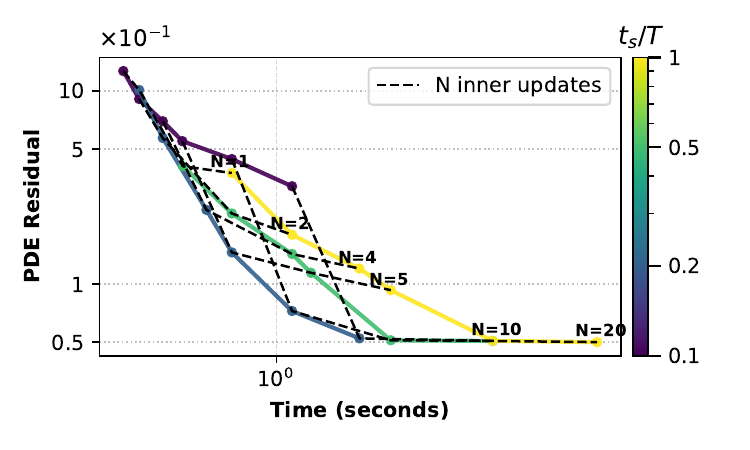}
        \caption{DA (Lorenz-63)}
    \end{subfigure}
    \hfill
    \begin{subfigure}[t]{0.325\textwidth}
        \centering
        \includegraphics[width=\linewidth]{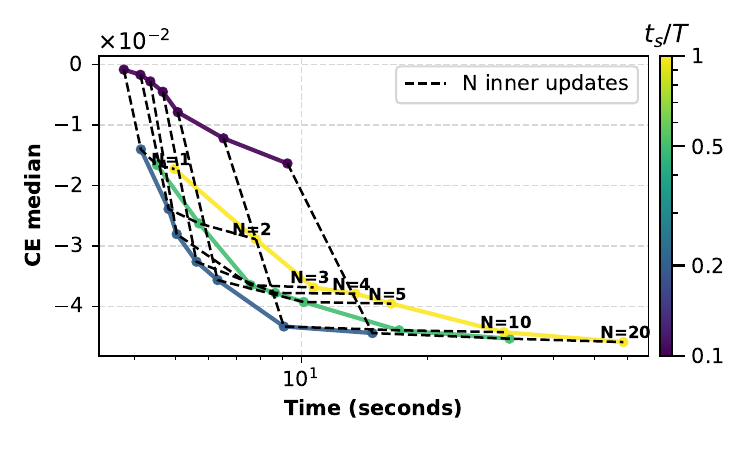}
        \caption{TO (In-distribution)}
    \end{subfigure}

    \begin{subfigure}[t]{0.325\textwidth}
        \centering
        \includegraphics[width=\linewidth]{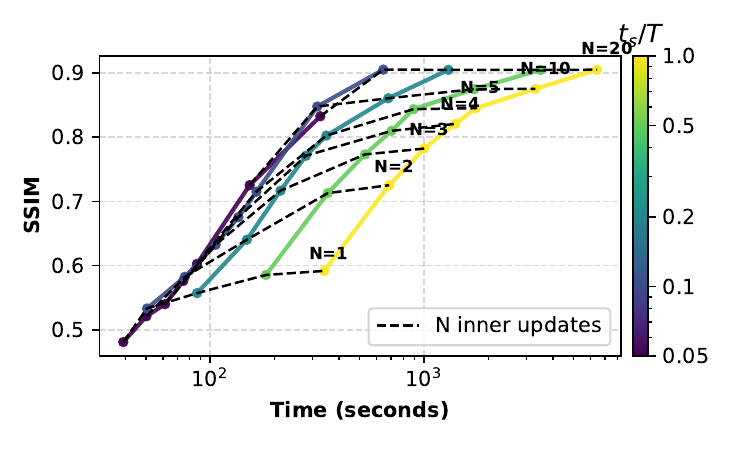}
        \caption{FWI (Style)}
    \end{subfigure}
    \hfill
    \begin{subfigure}[t]{0.325\textwidth}
        \centering
        \includegraphics[width=\linewidth]{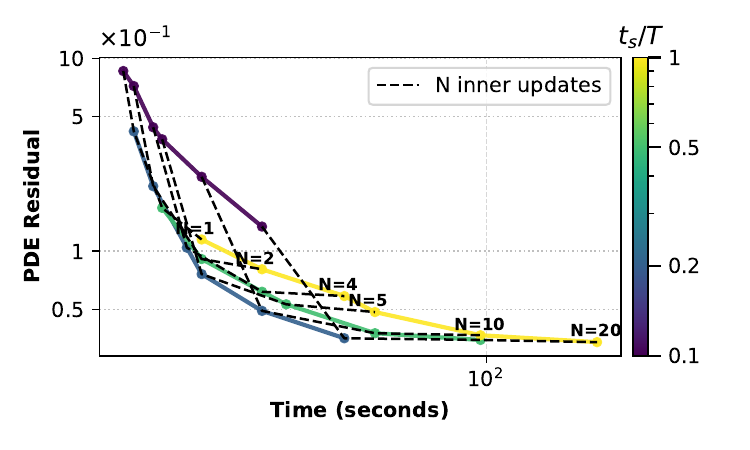}
        \caption{DA (Kolmogorov Flow)}
    \end{subfigure}
    \hfill
    \begin{subfigure}[t]{0.325\textwidth}
        \centering
        \includegraphics[width=\linewidth]{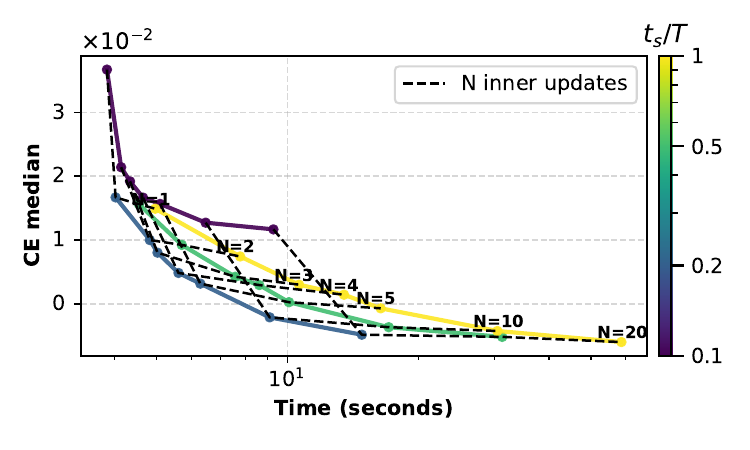}
        \caption{TO (Out-of-distribution)}
    \end{subfigure}
    \caption{\textbf{Additional performance--efficiency tradeoffs in plug-and-play diffusion for PDE inverse problems.} For FWI (a, d), reconstruction quality is evaluated by SSIM, for DA (b, e), performance is quantified by the RMSE of the PDE residual, and for TO (c, f), performance is measured by the median compliance error relative to the reference design. 
    Colors indicate $\frac{t_s}{T}$, where $T$ is the total diffusion steps, and corrections are applied only during reverse diffusion steps $t_s, t_s-1, \ldots, 1$, while dashed curves correspond to the number of inner updates $N$. Across all tasks, increasing $N$ improves performance but exhibits saturation, whereas a smaller $\frac{t_s}{T}$ substantially reduces computational cost. 
    For comparable total correction budgets, concentrating correction in later diffusion steps consistently yields better performance, revealing a Pareto frontier between performance and runtime. Across tasks, configurations with $N \in [10, 20]$ combined with $\frac{t_s}{T} \in [0.2, 0.5]$, consistently lie near this frontier, achieving high accuracy while maintaining feasible computational cost.
    }
    \label{fig:rmse_2x3_comparison_2}
    \vspace{-3mm}
\end{figure*}

\begin{figure*}[htbp]
    \centering

    \includegraphics[width=0.49\textwidth]{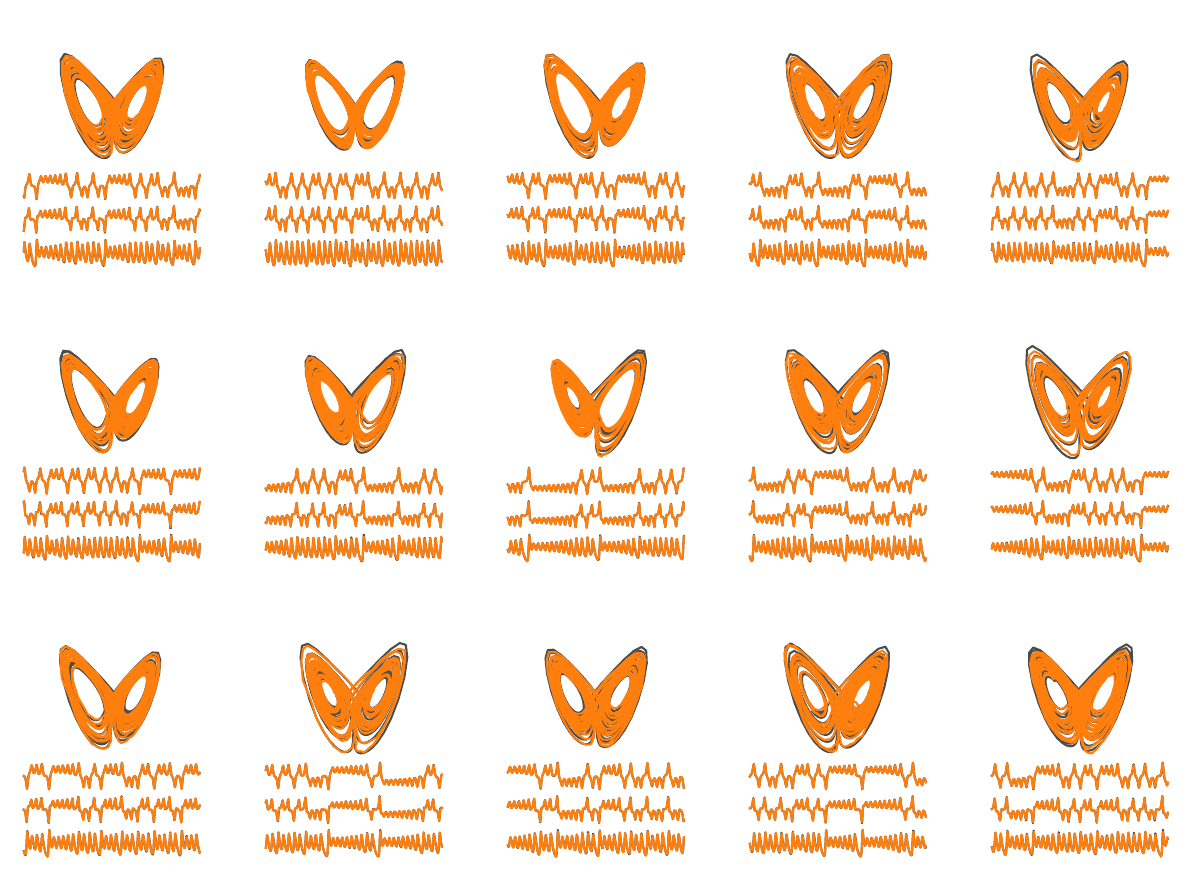}
    \includegraphics[width=0.49\textwidth]{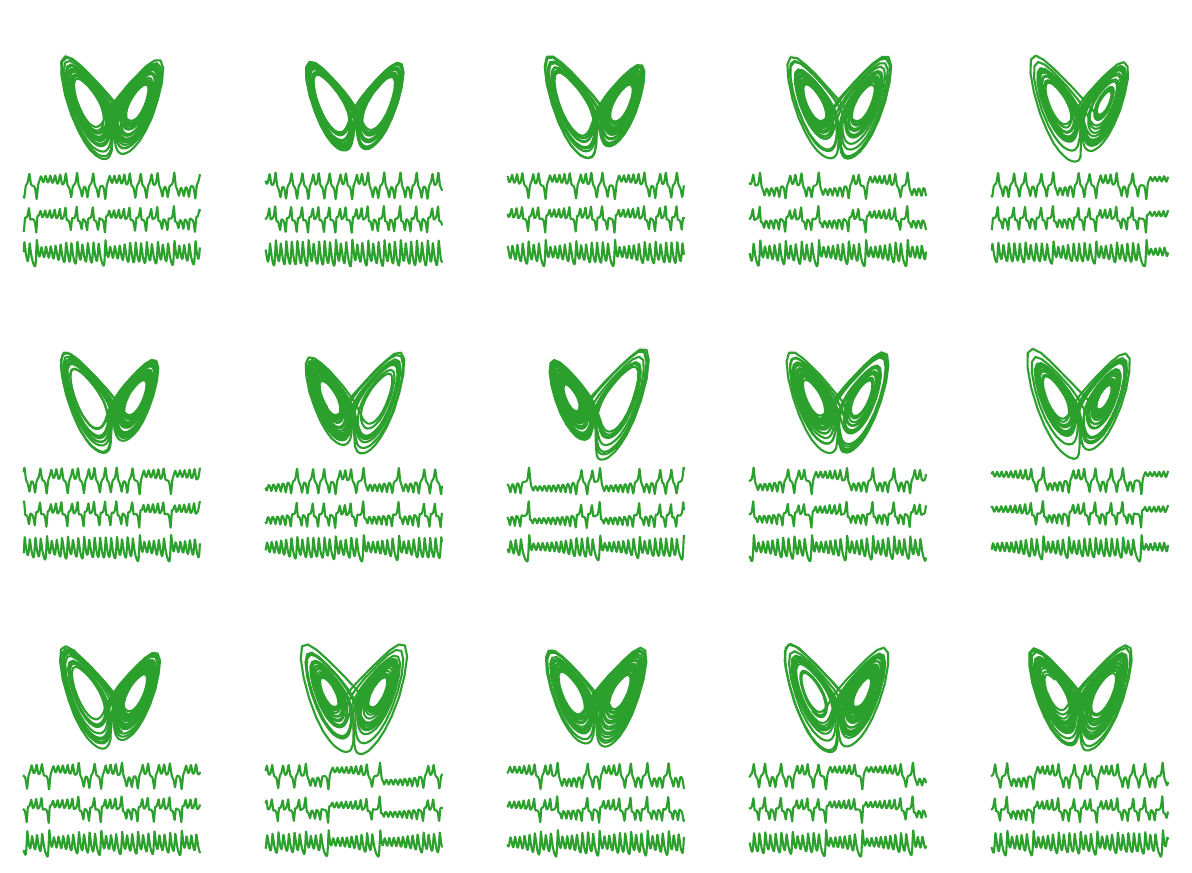}
    \caption{\textbf{Effect of PDE penalty in DA on the Lorenz--63 system.}
    Left: reconstruction without PDE penalty ($\lambda=0$), where the solution is inferred solely from sparse observations (orange).
    Right: reconstruction with PDE penalty ($\lambda=0.01$), where PDE-constrained objectives are incorporated during the correction step (green).
    Even without the PDE penalty, the reconstruction can follow the observations.
    However, incorporating a PDE penalty provides a way to exactly satisfy the underlying dynamics, enabling the method to reconstruct trajectories that closely match the true system evolution and achieve near-perfect recovery of the dynamical behavior. 
    }
    \label{figure_lorenz_lambda01}
\end{figure*}

\begin{figure}[htpb]
    \centering
    \includegraphics[width=0.67\textwidth]{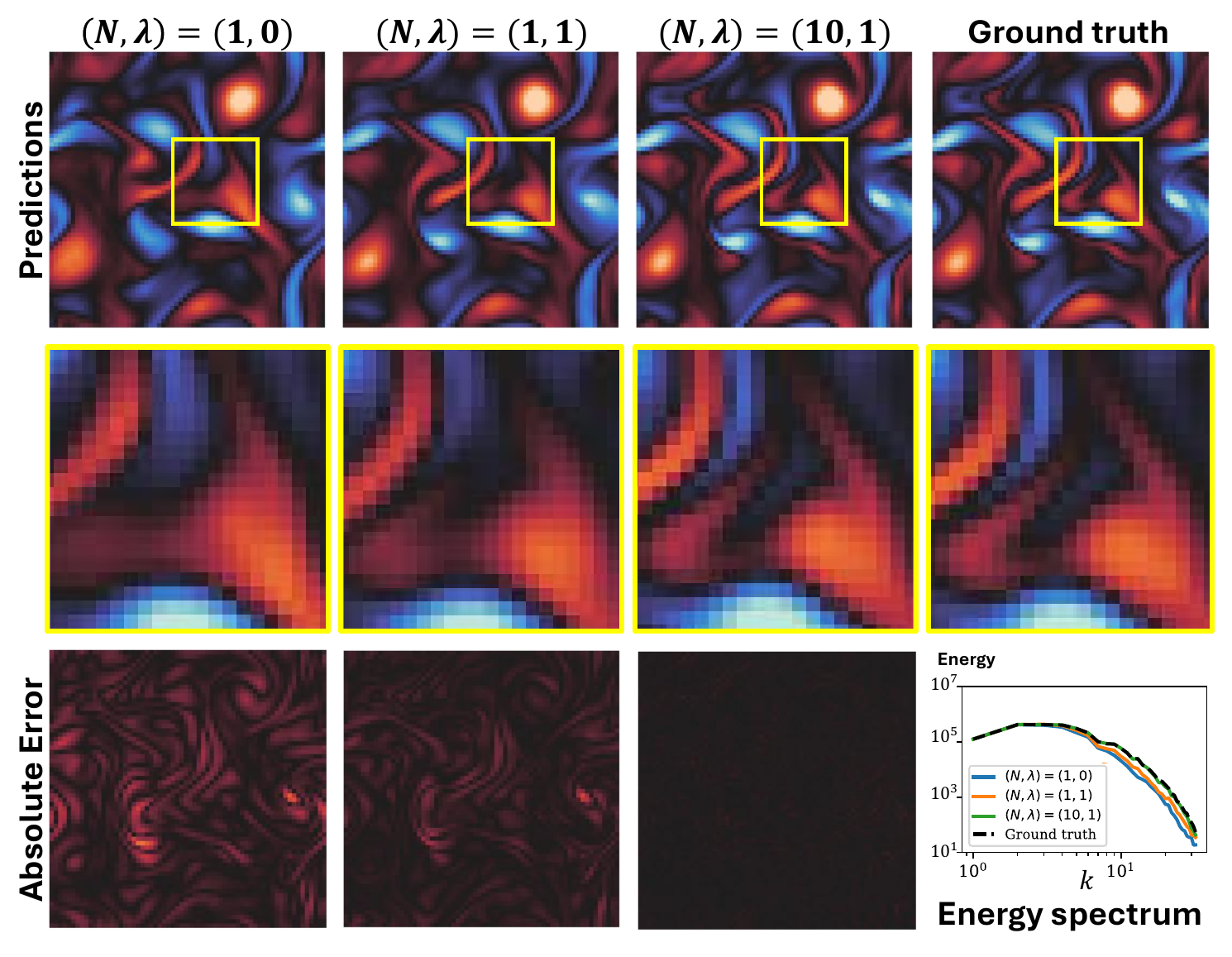}
    \caption{\textbf{Effect of $\lambda$ with $N$.}
    Predicted fields (top), zoomed regions (middle), and absolute errors (bottom) are shown.
    $(N,\lambda)\!=\!(1,0)$ relies only on sparse observations and exhibits noticeable errors.
    $(N,\lambda)\!=\!(1,1)$ incorporates PDE constraints with a single inner update, yielding partial improvement.
    In contrast, $(N,\lambda)\!=\!(10,1)$ applies multiple inner updates with PDE constraints, notably reducing errors and energy spectra that closely match the ground truth, indicating more effective enforcement.}
    \label{fig:sensi}
\end{figure}

\begin{figure*}[hpbt]
    \centering

    \includegraphics[width=0.49\textwidth]{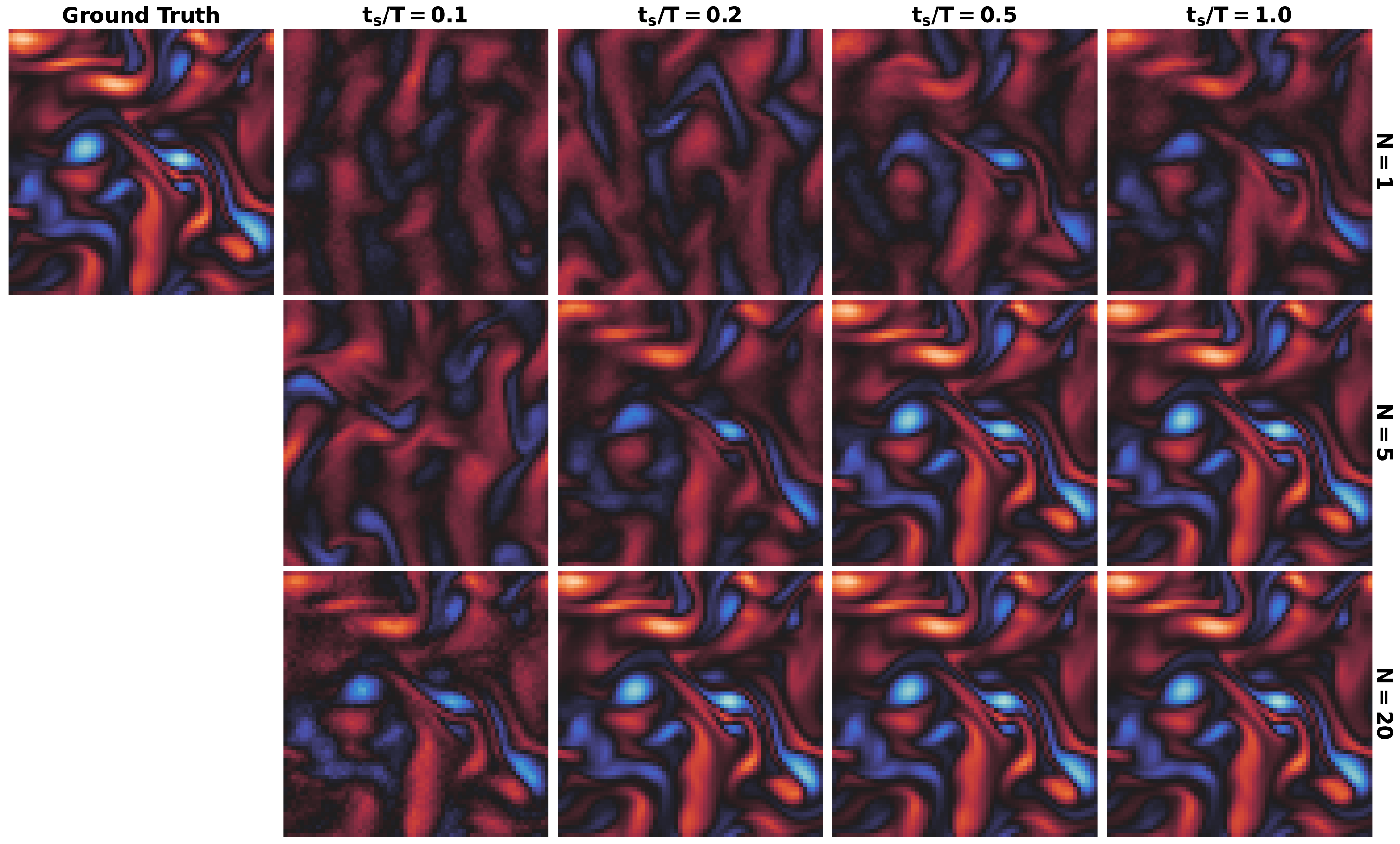}
    \includegraphics[width=0.49\textwidth]{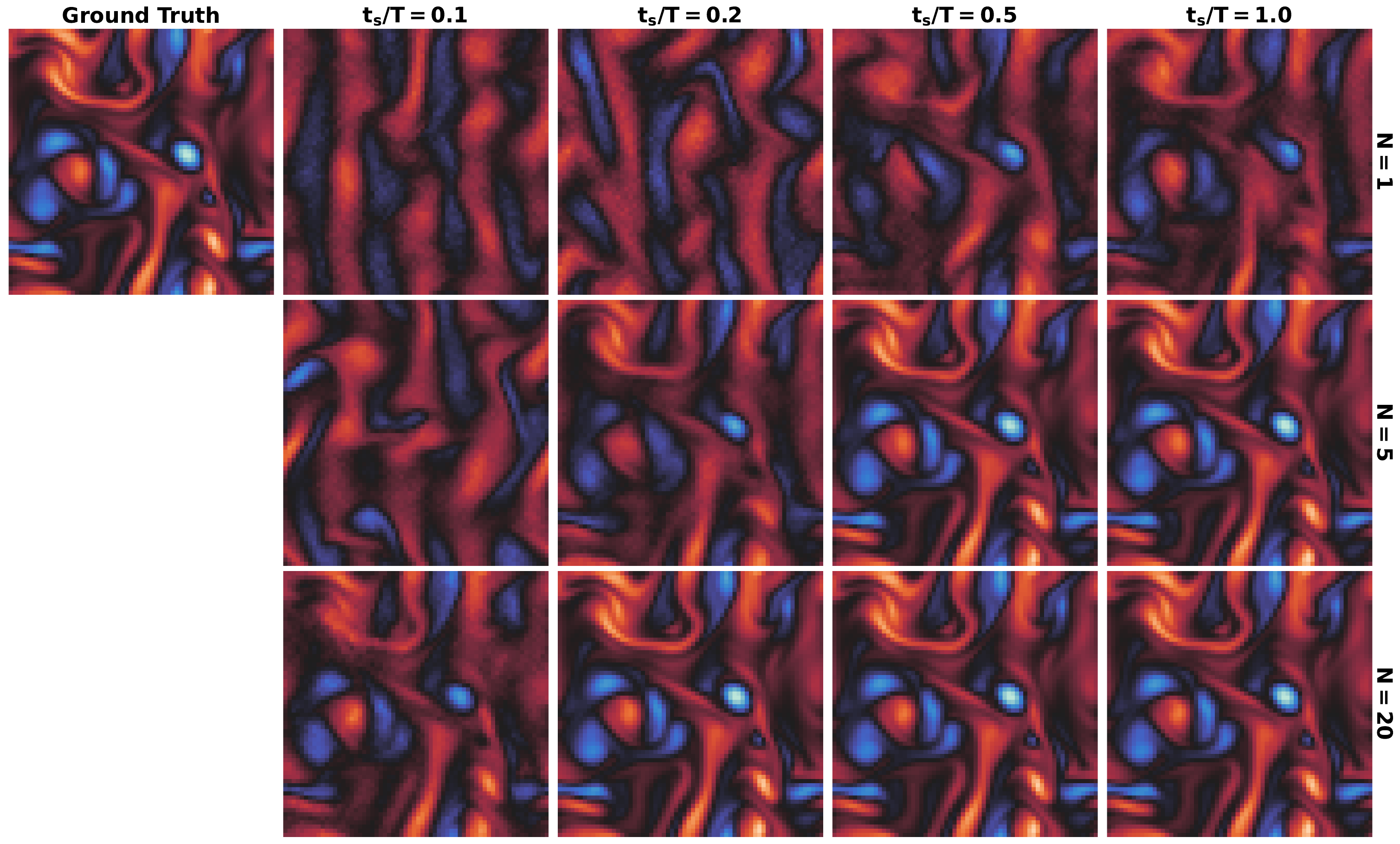}
    \includegraphics[width=0.49\textwidth]{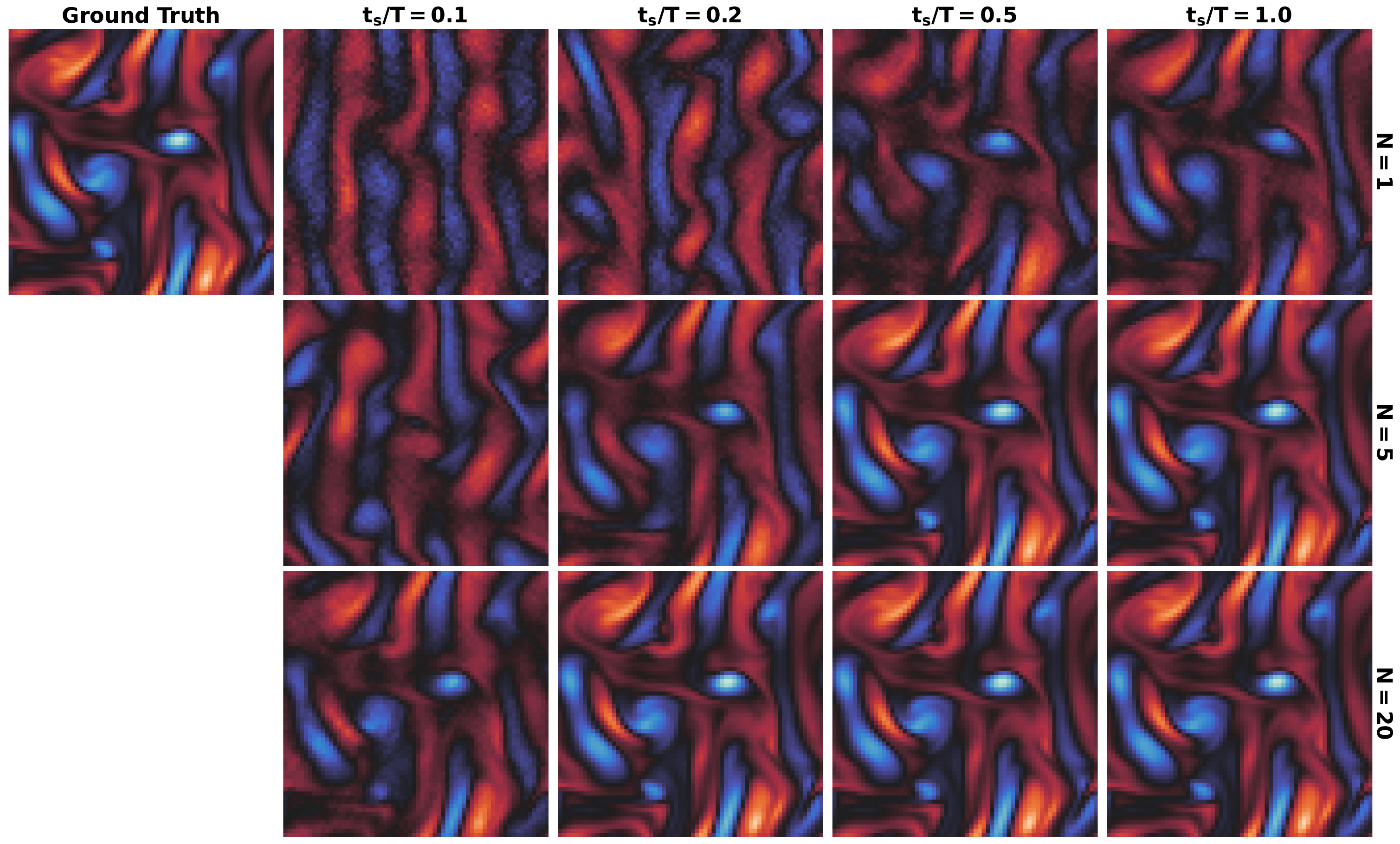}
    \includegraphics[width=0.49\textwidth]{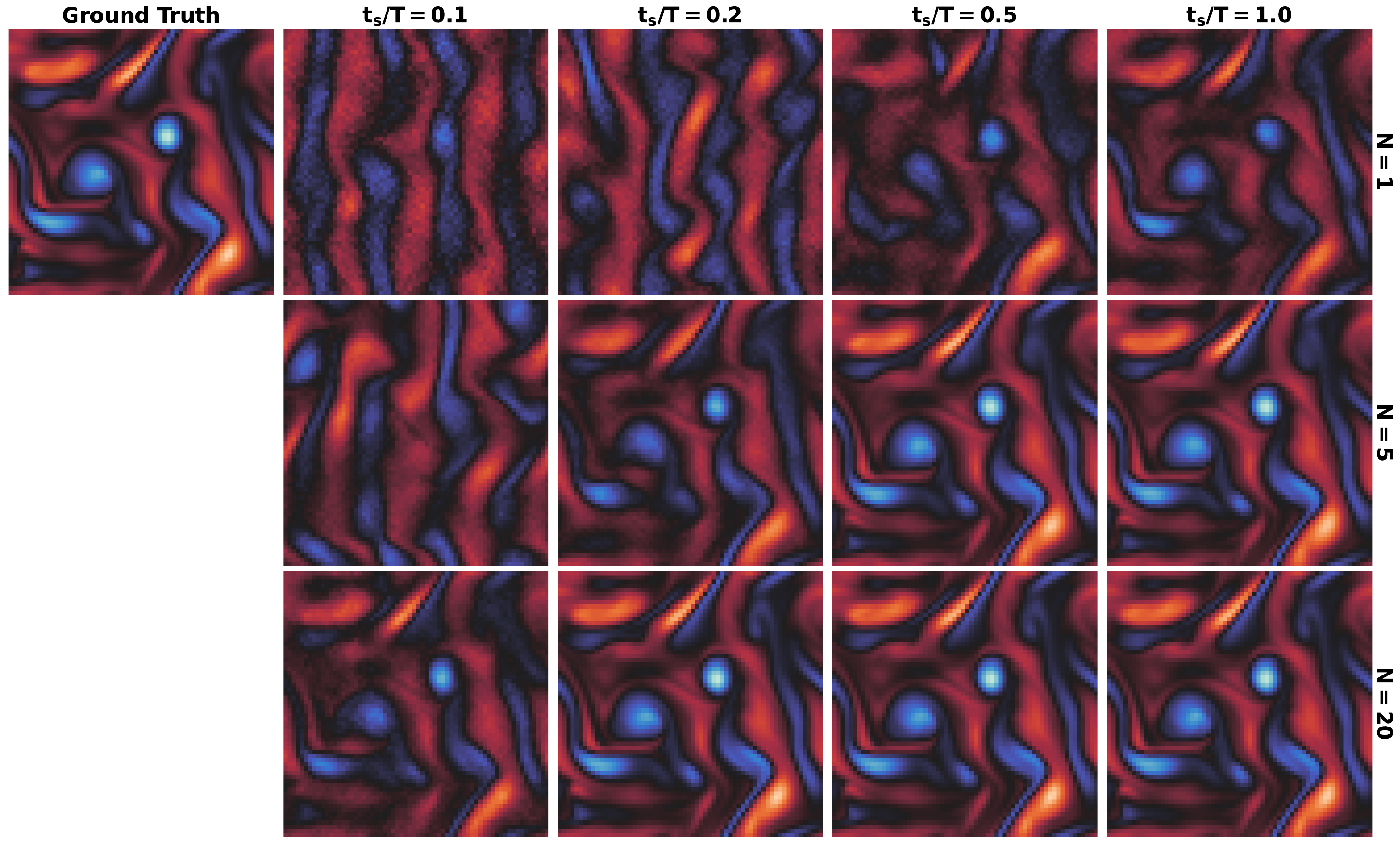}

    \caption{\textbf{Qualitative results for Kolmogorov Flows.}
    Snapshots of the vorticity fields, $\omega = \nabla \times u$, are shown at different time instances, illustrating the temporal evolution of the Kolmogorov flow dynamics under different reconstruction configurations. With a sufficiently large number of inner updates $N$ with an appropriate $t_s$, the reconstructed fields closely match the ground truth.
    In contrast, configurations with insufficient $N$ or $t_s$ deviate noticeably from the true vorticity fields.}
    \label{figure_da_add}
\end{figure*}

\begin{figure*}[hpbt]
    \vspace{-0mm}
    \centering

    \includegraphics[width=0.49\textwidth]{figures/TO_Indist_grid_sample3.pdf}
    \includegraphics[width=0.49\textwidth]{figures/TO_Outdist_grid_sample4.pdf}
    \includegraphics[width=0.49\textwidth]{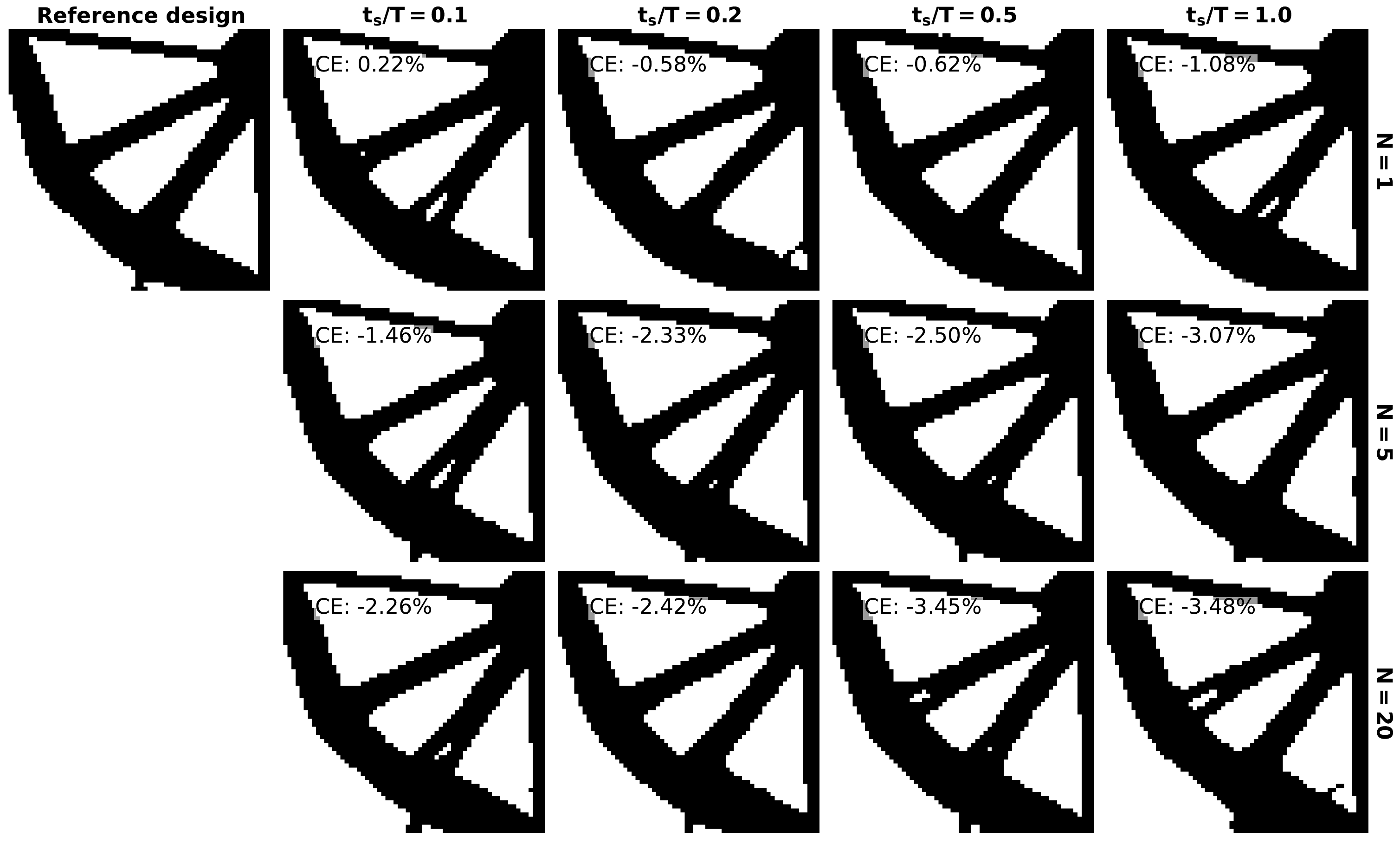}
    \includegraphics[width=0.49\textwidth]{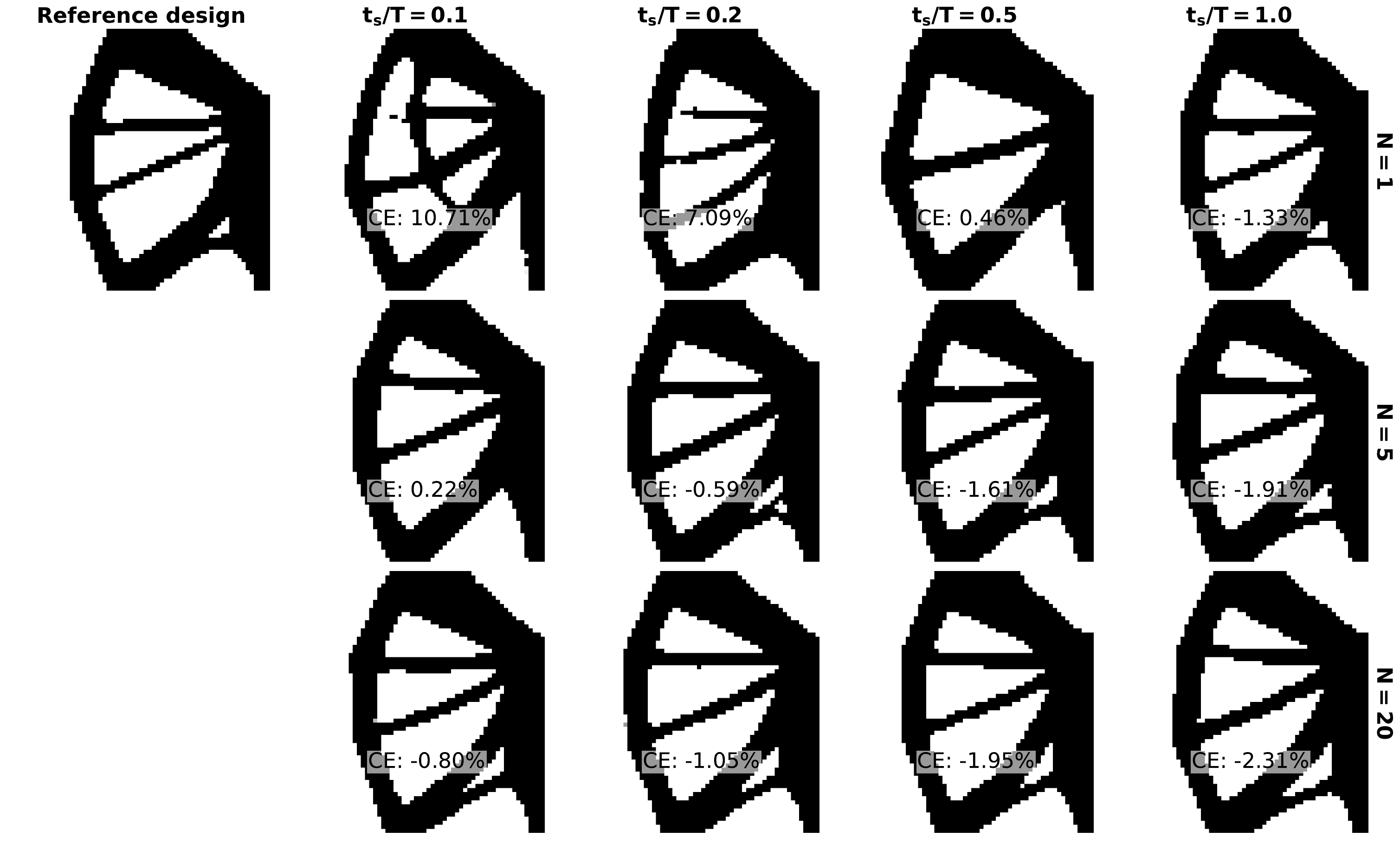}

    \caption{\textbf{Qualitative results for topology optimization benchmarks.}
    Reference designs (obtained via the traditional SIMP method~\citep{to2}) and generated designs are shown for two samples each from (left) in-distribution and (right) out-of-distribution test cases.
    Performance for each topology is measured by the median compliance error relative to the reference design; negative compliance errors indicate that the generated designs are more structurally stable under the given boundary conditions than the SIMP reference.
    With a sufficiently large number of inner updates $N$ and an appropriate $t_s$, the predicted structures closely match the reference designs and achieve low compliance error.
    In contrast, configurations with insufficient $N$ or overly aggressive early correction yield suboptimal or unstable structures, resulting in larger compliance errors.
    $N\!=\!5$ with $\frac{t_s}{T}\!=\!0.2$ produces higher-quality designs than $N\!=\!1$ with $\frac{t_s}{T}\!=\!1$ despite the same total correction count.}
    \label{fig:to_qualitative_appx}
    \vspace{-3mm}
\end{figure*}

\begin{figure*}[hpbt]
    \centering

    \includegraphics[width=0.99\textwidth]{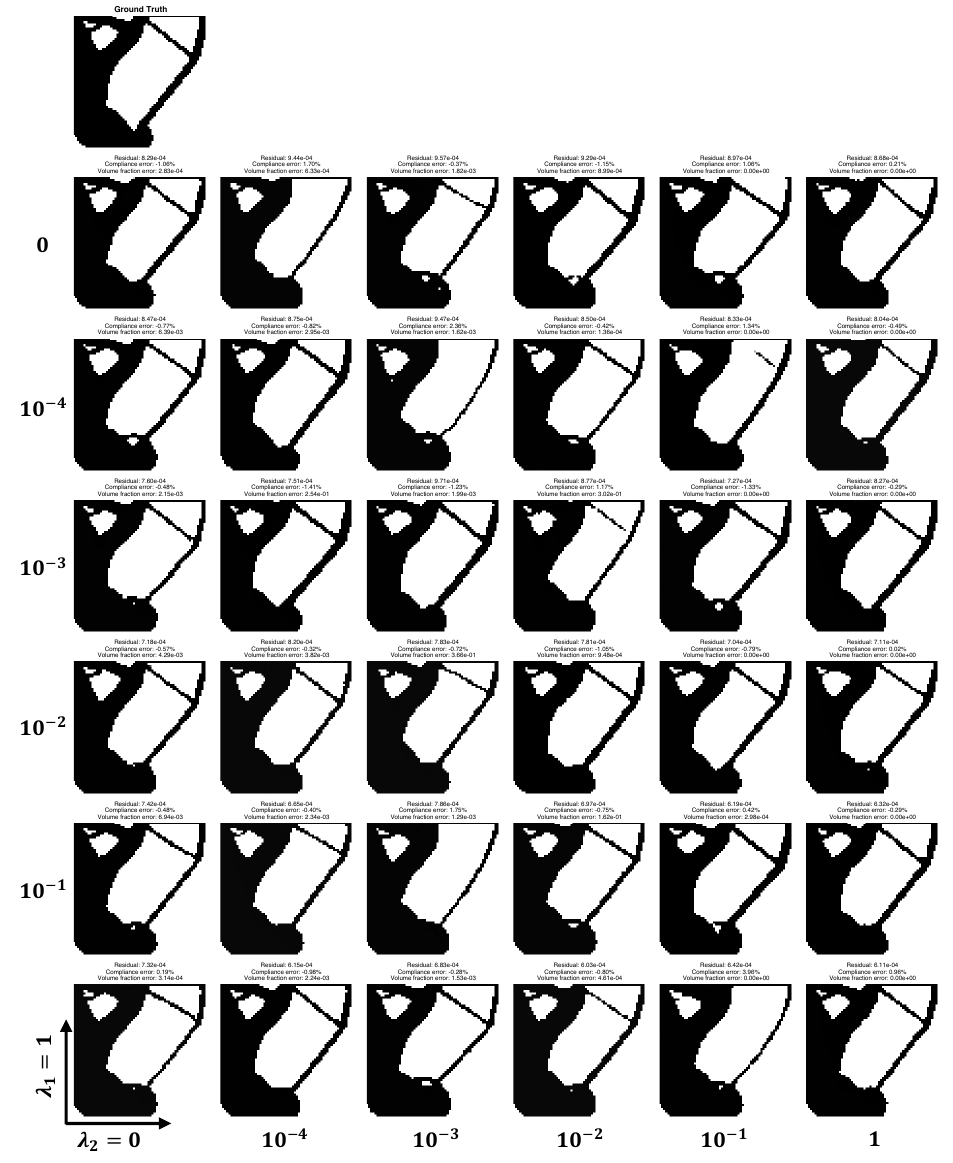}

    \caption{
    \textbf{Sensitivity analysis on penalty coefficients $\lambda_1$ (PDE constraint) and $\lambda_2$ (volume constraint) in TO.} Increasing $\lambda_1$ reduces PDE residuals and enforces mechanical equilibrium, while low values lead to floating or disconnected structures. Small $\lambda_2$ values (e.g., $\lambda_2 \leq 10^{-2}$) often result in violations of the maximum volume limit. However, excessively large values for both penalties may overly constrain the solution space, reducing residuals and volume fraction errors but hindering compliance optimization (i.e., the original objective function), potentially leading to unstable or suboptimal structures.
    }
    \label{figure_topo_sensitivity}
\end{figure*}

\begin{table*}[t]
\caption{\textbf{Quantitative results for full-waveform inversion benchmarks.} Results on the CurveFault and Style datasets are reported for different numbers of inner updates $N$ and selective correction start times $\frac{t_s}{T}$. We report RMSE, SSIM, and runtime (seconds), where lower values indicate better performance for RMSE and runtime, while higher values indicate better performance for SSIM.}
\label{tab:fwi_curvefault_style}
\vskip 0.15in
\small
\centering
\begin{tabular}{c c ccc ccc}
\toprule
\multirow{2}{*}{$N$} & \multirow{2}{*}{$t_s/T$} & \multicolumn{3}{c}{CurveFault} & \multicolumn{3}{c}{Style} \\
\cmidrule(lr){3-5} \cmidrule(lr){6-8}
& & RMSE $\downarrow$ & SSIM $\uparrow$ & Time (s) $\downarrow$ & RMSE $\downarrow$ & SSIM $\uparrow$ & Time (s) $\downarrow$ \\
\midrule
\multirow{5}{*}{$1$} & $0.05$ & $5.28e{-1}$ & $0.138$ & $39.031$ & $1.51e{-1}$ & $0.481$ & $39.173$ \\
 & $0.10$ & $4.38e{-1}$ & $0.223$ & $50.515$ & $1.34e{-1}$ & $0.533$ & $50.606$ \\
 & $0.20$ & $3.71e{-1}$ & $0.315$ & $87.478$ & $1.27e{-1}$ & $0.557$ & $86.733$ \\
 & $0.50$ & $3.42e{-1}$ & $0.403$ & $183.411$ & $1.23e{-1}$ & $0.586$ & $182.144$ \\
 & $1.00$ & $3.26e{-1}$ & $0.454$ & $349.187$ & $1.21e{-1}$ & $0.592$ & $340.524$ \\
\midrule
\multirow{5}{*}{$2$} & $0.05$ & $4.25e{-1}$ & $0.255$ & $50.676$ & $1.35e{-1}$ & $0.521$ & $50.245$ \\
 & $0.10$ & $3.41e{-1}$ & $0.358$ & $78.244$ & $1.17e{-1}$ & $0.583$ & $76.011$ \\
 & $0.20$ & $2.80e{-1}$ & $0.530$ & $153.257$ & $1.02e{-1}$ & $0.640$ & $148.134$ \\
 & $0.50$ & $2.40e{-1}$ & $0.573$ & $363.230$ & $9.33e{-2}$ & $0.713$ & $354.161$ \\
 & $1.00$ & $2.38e{-1}$ & $0.607$ & $697.457$ & $9.20e{-2}$ & $0.725$ & $686.223$ \\
\midrule
\multirow{5}{*}{$3$} & $0.05$ & $3.70e{-1}$ & $0.287$ & $62.047$ & $1.28e{-1}$ & $0.540$ & $61.454$ \\
 & $0.10$ & $2.97e{-1}$ & $0.427$ & $107.954$ & $1.02e{-1}$ & $0.632$ & $105.884$ \\
 & $0.20$ & $2.11e{-1}$ & $0.630$ & $216.539$ & $8.32e{-2}$ & $0.717$ & $212.849$ \\
 & $0.50$ & $1.81e{-1}$ & $0.706$ & $538.838$ & $8.07e{-2}$ & $0.773$ & $528.252$ \\
 & $1.00$ & $1.78e{-1}$ & $0.730$ & $1017.614$ & $8.06e{-2}$ & $0.782$ & $1000.376$ \\
\midrule
\multirow{5}{*}{$4$} & $0.05$ & $3.33e{-1}$ & $0.313$ & $75.086$ & $1.17e{-1}$ & $0.576$ & $74.797$ \\
 & $0.10$ & $2.55e{-1}$ & $0.480$ & $137.222$ & $9.19e{-2}$ & $0.675$ & $135.335$ \\
 & $0.20$ & $1.51e{-1}$ & $0.767$ & $284.494$ & $7.18e{-2}$ & $0.771$ & $280.050$ \\
 & $0.50$ & $1.44e{-1}$ & $0.770$ & $712.837$ & $7.14e{-2}$ & $0.810$ & $704.082$ \\
 & $1.00$ & $1.39e{-1}$ & $0.779$ & $1408.796$ & $7.10e{-2}$ & $0.821$ & $1397.293$ \\
\midrule
\multirow{5}{*}{$5$} & $0.05$ & $3.06e{-1}$ & $0.343$ & $87.555$ & $1.10e{-1}$ & $0.603$ & $86.540$ \\
 & $0.10$ & $2.26e{-1}$ & $0.528$ & $167.506$ & $8.31e{-2}$ & $0.715$ & $164.193$ \\
 & $0.20$ & $1.05e{-1}$ & $0.806$ & $376.111$ & $5.96e{-2}$ & $0.802$ & $348.986$ \\
 & $0.50$ & $1.04e{-1}$ & $0.807$ & $894.312$ & $5.89e{-2}$ & $0.843$ & $892.809$ \\
 & $1.00$ & $1.04e{-1}$ & $0.809$ & $1775.086$ & $5.93e{-2}$ & $0.845$ & $1745.984$ \\
\midrule
\multirow{5}{*}{$10$} & $0.05$ & $2.36e{-1}$ & $0.478$ & $152.264$ & $8.24e{-2}$ & $0.725$ & $152.749$ \\
 & $0.10$ & $1.04e{-1}$ & $0.812$ & $319.791$ & $5.44e{-2}$ & $0.848$ & $316.371$ \\
 & $0.20$ & $9.53e{-2}$ & $0.851$ & $686.256$ & $4.42e{-2}$ & $0.860$ & $679.618$ \\
 & $0.50$ & $9.53e{-2}$ & $0.852$ & $1764.952$ & $4.42e{-2}$ & $0.875$ & $1714.663$ \\
 & $1.00$ & $9.53e{-2}$ & $0.855$ & $3332.843$ & $4.40e{-2}$ & $0.875$ & $3315.238$ \\
\midrule
\multirow{5}{*}{$20$} & $0.05$ & $1.49e{-1}$ & $0.698$ & $336.232$ & $5.80e{-2}$ & $0.832$ & $326.862$ \\
 & $0.10$ & $9.00e{-2}$ & $0.868$ & $653.157$ & $4.04e{-2}$ & $0.905$ & $643.703$ \\
 & $0.20$ & $8.87e{-2}$ & $0.869$ & $1319.398$ & $4.05e{-2}$ & $0.905$ & $1299.083$ \\
 & $0.50$ & $8.86e{-2}$ & $0.870$ & $3564.350$ & $4.05e{-2}$ & $0.904$ & $3499.195$ \\
 & $1.00$ & $8.83e{-2}$ & $0.874$ & $6445.930$ & $4.01e{-2}$ & $0.905$ & $6435.395$ \\
\bottomrule
\end{tabular}
\vskip -0.1in
\end{table*}

\begin{table*}[t]
\caption{\textbf{Quantitative results for data assimilation benchmarks.}
Results on the Lorenz--63 and Kolmogorov flow datasets are reported for different numbers of inner updates $N$ and selective correction start times $\tfrac{t_s}{T}$.
We report RMSE, PDE residuals, and runtime (seconds), where lower values indicate better performance for all metrics.}
\label{tab:da_l63_kf}
\vskip 0.15in
\small
\centering
\begin{tabular}{c c ccc ccc}
\toprule
\multirow{2}{*}{$N$} & \multirow{2}{*}{$t_s/T$} & \multicolumn{3}{c}{Lorenz-63} & \multicolumn{3}{c}{Kolmogorov Flow} \\
\cmidrule(lr){3-5} \cmidrule(lr){6-8}
& & RMSE $\downarrow$ & Residual $\downarrow$ & Time (s) $\downarrow$ & RMSE $\downarrow$ & Residual $\downarrow$ & Time (s) $\downarrow$ \\
\midrule
\multirow{4}{*}{$1$} & $0.10$ & $6.69e{-2}$ & $1.269$ & $0.370$ & $6.81e{-2}$ & $8.62e{-1}$ & $14.492$ \\
 & $0.20$ & $5.12e{-2}$ & $1.012$ & $0.410$ & $5.12e{-2}$ & $4.19e{-1}$ & $15.325$ \\
 & $0.50$ & $4.07e{-2}$ & $4.08e{-1}$ & $0.545$ & $4.21e{-2}$ & $1.68e{-1}$ & $17.823$ \\
 & $1.00$ & $3.76e{-2}$ & $3.76e{-1}$ & $0.751$ & $3.31e{-2}$ & $1.15e{-1}$ & $22.031$ \\
\midrule
\multirow{4}{*}{$2$} & $0.10$ & $5.93e{-2}$ & $9.09e{-1}$ & $0.410$ & $6.20e{-2}$ & $7.20e{-1}$ & $15.325$ \\
 & $0.20$ & $4.01e{-2}$ & $5.71e{-1}$ & $0.478$ & $4.01e{-2}$ & $2.18e{-1}$ & $16.993$ \\
 & $0.50$ & $3.23e{-2}$ & $2.32e{-1}$ & $0.749$ & $2.44e{-2}$ & $9.12e{-2}$ & $21.985$ \\
 & $1.00$ & $3.02e{-2}$ & $1.80e{-1}$ & $1.107$ & $2.13e{-2}$ & $8.07e{-2}$ & $30.311$ \\
\midrule
\multirow{4}{*}{$4$} & $0.10$ & $5.24e{-2}$ & $6.97e{-1}$ & $0.478$ & $5.40e{-2}$ & $4.40e{-1}$ & $16.990$ \\
 & $0.20$ & $2.97e{-2}$ & $2.42e{-1}$ & $0.635$ & $2.34e{-2}$ & $1.04e{-1}$ & $20.321$ \\
 & $0.50$ & $2.68e{-2}$ & $1.43e{-1}$ & $1.107$ & $1.70e{-2}$ & $6.17e{-2}$ & $30.313$ \\
 & $1.00$ & $2.59e{-2}$ & $1.20e{-1}$ & $1.715$ & $1.61e{-2}$ & $5.86e{-2}$ & $46.964$ \\
\midrule
\multirow{4}{*}{$5$} & $0.10$ & $5.02e{-2}$ & $5.50e{-1}$ & $0.543$ & $5.01e{-2}$ & $3.81e{-1}$ & $17.823$ \\
 & $0.20$ & $2.34e{-2}$ & $1.46e{-1}$ & $0.747$ & $1.76e{-2}$ & $7.62e{-2}$ & $21.952$ \\
 & $0.50$ & $2.45e{-2}$ & $1.15e{-1}$ & $1.252$ & $1.56e{-2}$ & $5.31e{-2}$ & $34.472$ \\
 & $1.00$ & $2.41e{-2}$ & $9.31e{-2}$ & $2.102$ & $1.49e{-2}$ & $4.84e{-2}$ & $55.285$ \\
\midrule
\multirow{4}{*}{$10$} & $0.10$ & $4.43e{-2}$ & $4.44e{-1}$ & $0.752$ & $4.23e{-2}$ & $2.44e{-1}$ & $22.108$ \\
 & $0.20$ & $2.24e{-2}$ & $7.26e{-2}$ & $1.107$ & $1.49e{-2}$ & $4.91e{-2}$ & $30.311$ \\
 & $0.50$ & $2.23e{-2}$ & $5.12e{-2}$ & $2.103$ & $1.42e{-2}$ & $3.76e{-2}$ & $55.285$ \\
 & $1.00$ & $2.22e{-2}$ & $5.09e{-2}$ & $4.075$ & $1.38e{-2}$ & $3.67e{-2}$ & $96.911$ \\
\midrule
\multirow{4}{*}{$20$} & $0.10$ & $4.04e{-2}$ & $3.21e{-1}$ & $1.107$ & $3.44e{-2}$ & $1.34e{-1}$ & $30.311$ \\
 & $0.20$ & $2.23e{-2}$ & $5.24e{-2}$ & $1.715$ & $1.41e{-2}$ & $3.54e{-2}$ & $46.962$ \\
 & $0.50$ & $2.21e{-2}$ & $5.08e{-2}$ & $4.075$ & $1.39e{-2}$ & $3.47e{-2}$ & $96.912$ \\
 & $1.00$ & $2.20e{-2}$ & $5.01e{-2}$ & $8.025$ & $1.38e{-2}$ & $3.38e{-2}$ & $180.163$ \\
\bottomrule
\end{tabular}
\vskip -0.1in
\end{table*}

\begin{table*}[t]
\caption{\textbf{Quantitative results for topology optimization benchmarks.}
Results on in-distribution and out-of-distribution tasks are reported for different numbers of inner updates $N$ and selective correction start times $\tfrac{t_s}{T}$.
We report median compliance error (MDN $\%$ CE), PDE residuals, and runtime (seconds), where lower values indicate better performance for all metrics.}

\label{tab:inout_mdn_res_time}
\vskip 0.15in
\small
\centering
\begin{tabular}{c c ccc ccc}
\toprule
\multirow{2}{*}{$N$} & \multirow{2}{*}{$t_s/T$} & \multicolumn{3}{c}{In-distribution} & \multicolumn{3}{c}{Out-of-distribution} \\
\cmidrule(lr){3-5} \cmidrule(lr){6-8}
& & MDN $\%$ CE $\downarrow$ & Residual $\downarrow$ & Time (s) $\downarrow$ & MDN $\%$ CE $\downarrow$ & Residual $\downarrow$ & Time (s) $\downarrow$ \\
\midrule
\multirow{4}{*}{$1$} & $0.10$ & $-0.08$ & $4.43e{-2}$ & $3.770$ & $3.67$ & $5.91e{-2}$ & $3.840$ \\
 & $0.20$ & $-1.40$ & $4.43e{-2}$ & $4.140$ & $1.67$ & $5.68e{-2}$ & $4.020$ \\
 & $0.50$ & $-1.66$ & $4.38e{-2}$ & $4.520$ & $1.56$ & $5.62e{-2}$ & $4.550$ \\
 & $1.00$ & $-1.73$ & $4.38e{-2}$ & $4.980$ & $1.49$ & $5.54e{-2}$ & $4.960$ \\
\midrule
\multirow{4}{*}{$2$} & $0.10$ & $-0.17$ & $4.08e{-2}$ & $4.130$ & $2.14$ & $5.30e{-2}$ & $4.140$ \\
 & $0.20$ & $-2.39$ & $3.99e{-2}$ & $4.820$ & $1.00$ & $5.06e{-2}$ & $4.820$ \\
 & $0.50$ & $-2.63$ & $3.93e{-2}$ & $5.700$ & $0.92$ & $5.00e{-2}$ & $5.710$ \\
 & $1.00$ & $-2.89$ & $3.93e{-2}$ & $7.780$ & $0.74$ & $4.87e{-2}$ & $7.780$ \\
\midrule
\multirow{4}{*}{$3$} & $0.10$ & $-0.28$ & $3.84e{-2}$ & $4.360$ & $1.92$ & $5.04e{-2}$ & $4.340$ \\
 & $0.20$ & $-2.80$ & $3.78e{-2}$ & $5.040$ & $0.80$ & $4.76e{-2}$ & $5.020$ \\
 & $0.50$ & $-3.65$ & $3.73e{-2}$ & $7.570$ & $0.42$ & $4.47e{-2}$ & $7.580$ \\
 & $1.00$ & $-3.69$ & $3.71e{-2}$ & $10.690$ & $0.30$ & $4.39e{-2}$ & $10.630$ \\
\midrule
\multirow{4}{*}{$4$} & $0.10$ & $-0.45$ & $3.67e{-2}$ & $4.670$ & $1.66$ & $4.79e{-2}$ & $4.650$ \\
 & $0.20$ & $-3.26$ & $3.63e{-2}$ & $5.620$ & $0.48$ & $4.40e{-2}$ & $5.610$ \\
 & $0.50$ & $-3.78$ & $3.61e{-2}$ & $8.660$ & $0.29$ & $4.17e{-2}$ & $8.610$ \\
 & $1.00$ & $-3.79$ & $3.57e{-2}$ & $13.450$ & $0.14$ & $4.07e{-2}$ & $13.490$ \\
\midrule
\multirow{4}{*}{$5$} & $0.10$ & $-0.79$ & $3.59e{-2}$ & $5.070$ & $1.57$ & $4.47e{-2}$ & $5.090$ \\
 & $0.20$ & $-3.56$ & $3.56e{-2}$ & $6.310$ & $0.32$ & $4.10e{-2}$ & $6.300$ \\
 & $0.50$ & $-3.93$ & $3.52e{-2}$ & $10.130$ & $0.03$ & $4.03e{-2}$ & $10.080$ \\
 & $1.00$ & $-3.95$ & $3.46e{-2}$ & $16.390$ & $-0.07$ & $3.87e{-2}$ & $16.390$ \\
\midrule
\multirow{4}{*}{$10$} & $0.10$ & $-1.22$ & $3.30e{-2}$ & $6.520$ & $1.27$ & $3.77e{-2}$ & $6.480$ \\
 & $0.20$ & $-4.33$ & $3.26e{-2}$ & $9.080$ & $-0.21$ & $3.71e{-2}$ & $9.100$ \\
 & $0.50$ & $-4.39$ & $3.23e{-2}$ & $17.110$ & $-0.37$ & $3.48e{-2}$ & $17.100$ \\
 & $1.00$ & $-4.43$ & $3.20e{-2}$ & $30.420$ & $-0.43$ & $3.44e{-2}$ & $30.430$ \\
\midrule
\multirow{4}{*}{$20$} & $0.10$ & $-1.64$ & $3.15e{-2}$ & $9.260$ & $1.17$ & $3.30e{-2}$ & $9.280$ \\
 & $0.20$ & $-4.44$ & $3.10e{-2}$ & $14.780$ & $-0.48$ & $3.18e{-2}$ & $14.830$ \\
 & $0.50$ & $-4.53$ & $3.10e{-2}$ & $31.380$ & $-0.52$ & $3.16e{-2}$ & $31.210$ \\
 & $1.00$ & $-4.59$ & $3.06e{-2}$ & $58.670$ & $-0.60$ & $3.13e{-2}$ & $58.710$ \\
\bottomrule
\end{tabular}
\vskip -0.1in
\end{table*}

\end{document}